\pdfoutput=1
\documentclass[10pt,letterpaper]{article}

\PassOptionsToPackage{table}{xcolor}   %

\usepackage{preprint}   %
\usepackage{booktabs}
\usepackage{adjustbox}
\usepackage{multirow}
\usepackage{tocloft,etoc}

\usepackage[table]{xcolor}
\usepackage{xspace}
\usepackage{float}
\usepackage{placeins}

\definecolor{our_colour}{HTML}{D16BA5} %
\newcommand{\methodname}{\textcolor{our_colour}{\textsc{\textbf{WM-TRUST}}}\xspace}

\usepackage{cuted} %

\usepackage{currfile} %

\usepackage{caption} %

\usepackage{booktabs}
\usepackage{multirow}
\usepackage{makecell}
\usepackage{array}
\usepackage{pifont}
\usepackage{xspace}

\newcommand{\framework}{\textsc{WM-Trust}\xspace}   %
\newcommand{\cosmosH}{Cosmos-H-Surgical\xspace}
\newcommand{\vista}{Vista\xspace}
\newcommand{\cosmosN}{Cosmos3-Nano\xspace}

\newcommand{\cmark}{\ding{51}}
\newcommand{\xmark}{\ding{55}}

\definecolor{darkgreen}{HTML}{1B7837}
\definecolor{darkred}{HTML}{B2182B}
\renewcommand{\cmark}{\textcolor{darkgreen}{\ding{51}}}
\renewcommand{\xmark}{\textcolor{darkred!70}{\ding{55}}}

\newcommand{\takeaway}[1]{{\par\noindent\centering\vspace*{1mm}\fcolorbox{our_colour!40}{our_colour!4}{\parbox{0.96\linewidth}{\footnotesize \textbf{Takeaway:} #1}}\par\vspace*{1mm}}}

\definecolor{linkblue}{rgb}{0.21,0.49,0.74}
\usepackage[pagebackref,breaklinks,colorlinks,allcolors=linkblue]{hyperref}
\usepackage{comment}

\title{\methodname: Beyond Perceptual Fidelity,\\ Auditing World Model Trustworthiness and Causal Consistency
}

\shorttitle{WM-Trust: Auditing World Model Trustworthiness and Causal Consistency}

\author{%
  Tar{\i}k Bu\u{g}ra Akba\c{s}$^{1,*}$ \quad
  Sude \"Onder$^{2,*}$ \quad
  Omer Burak Cinar$^{3,*}$ \quad
  Ya\u{g}mur T\"urkmen$^{1,*}$ \\[0.35em]
  Sinan Kalkan$^{1,\dagger}$ \quad
  Jiaee Cheong$^{4,5,6,\dagger}$ \\[0.9em]
  \small $^{1}$Middle East Technical University \quad
  $^{2}$Bilkent University \quad
  $^{3}$Texas A\&M University -- College Station \\[0.2em]
  \small $^{4}$Massachusetts Institute of Technology \quad
  $^{5}$Harvard University \quad
  $^{6}$University of Cambridge \\[0.6em]
  \small $^{*}$Equal contribution \quad $^{\dagger}$Equal senior contribution
}

\begin{document}
\maketitle
\etocdepthtag.toc{main}
\setcounter{topnumber}{1}\setcounter{dbltopnumber}{1}\setcounter{bottomnumber}{0}\setcounter{totalnumber}{1}
\renewcommand{\floatpagefraction}{0.97}\renewcommand{\dblfloatpagefraction}{0.97}

\begin{abstract}
Existing works attempting to evaluate world model trustworthiness chiefly do so from a robustness perspective. Furthermore, they are evaluated almost exclusively using \textit{performance}-measures such as perceptual or consistency-based qualities. In this work, we introduce \methodname to
\textit{(1) systematically evaluate world model trustworthiness} across eight dimensions: appearance fidelity, motion fidelity, robustness, privacy, hallucination, error propagation, fairness, and causality. 
Our audit spans high-stakes domains, surgery, driving and robotics, as well as simulated environments, covering both video-generative and causal world models (CWMs).
We 
(2) propose measures to evaluate world model trustworthiness appropriate to 
its task and 
(3) further propose two 
strategies to improve world model trustworthiness.
Our results show that causal mechanisms can improve prediction accuracy, adherence to environmental dynamics, and robustness in some settings, maintaining 93\% two-step prediction accuracy in GridWorld under both clean and adversarial inputs, compared to below 30\% for non-causal baselines under clean inputs and as low as 3.7\% under attack. We further demonstrate that input denoising recovers 5.8 of the 8.9 object-recall points an encoder attack removes from a driving world model, and that steering its activations cuts low-motion videos from 14.7\% to 0.7\%. These findings highlight critical gaps between WM capabilities, deployment contexts, and evaluation practices, which can lead to misleading assessments of trustworthiness. Despite their promise, CWMs and mitigation strategies remain limited by the disentanglement of environmental factors in latent representations, motivating modular causal decompositions and localized latent-space interventions.
\href{https://github.com/yagmurtrkmn/WM-Trust}{Code} and \href{https://sudeonder.github.io/wm-trust/}{project page} are publicly available.
\end{abstract}

\section{Introduction}
\label{sec:introduction}

World models (WMs) can broadly be understood as internal predictive representations of
\textit{object dynamics} and \textit{temporal evolution}
\cite{zidan2026world,ding2025understanding}.
While their underlying mechanisms differ across architectures, methodological
paradigms, and application domains, they share a common objective of modelling
environmental dynamics to anticipate \textit{future states} and
\textit{action consequences}
\cite{gkountouras2025language,zidan2026world}.
For instance, video-generative WMs predict future observations
conditioned on current states and actions
\cite{ha2018world,bruce2024genie,nvidia2025cosmos},
enabling applications such as surgical video synthesis for robotic policy
training~\cite{he2026cosmossurgical}, autonomous driving
simulation~\cite{gao2024vista}, and manipulation planning for embodied
agents~\cite{yue2025ewmbench,yu2025adam}.
In contrast, causal WMs explicitly represent causal relationships
and intervention effects to support reasoning about environmental transitions
\cite{gkountouras2025language,yu2025adam}.
As WMs are increasingly integrated into high-stakes applications
\cite{chen2025surgsora,dosovitskiy2017carla,caesar2020nuscenes},
their trustworthiness becomes critical~\cite{li2026robotrustbench}.

\begin{figure}[tbp]
\vspace{-1mm}
    \centering
    \includegraphics[width=0.6\linewidth]{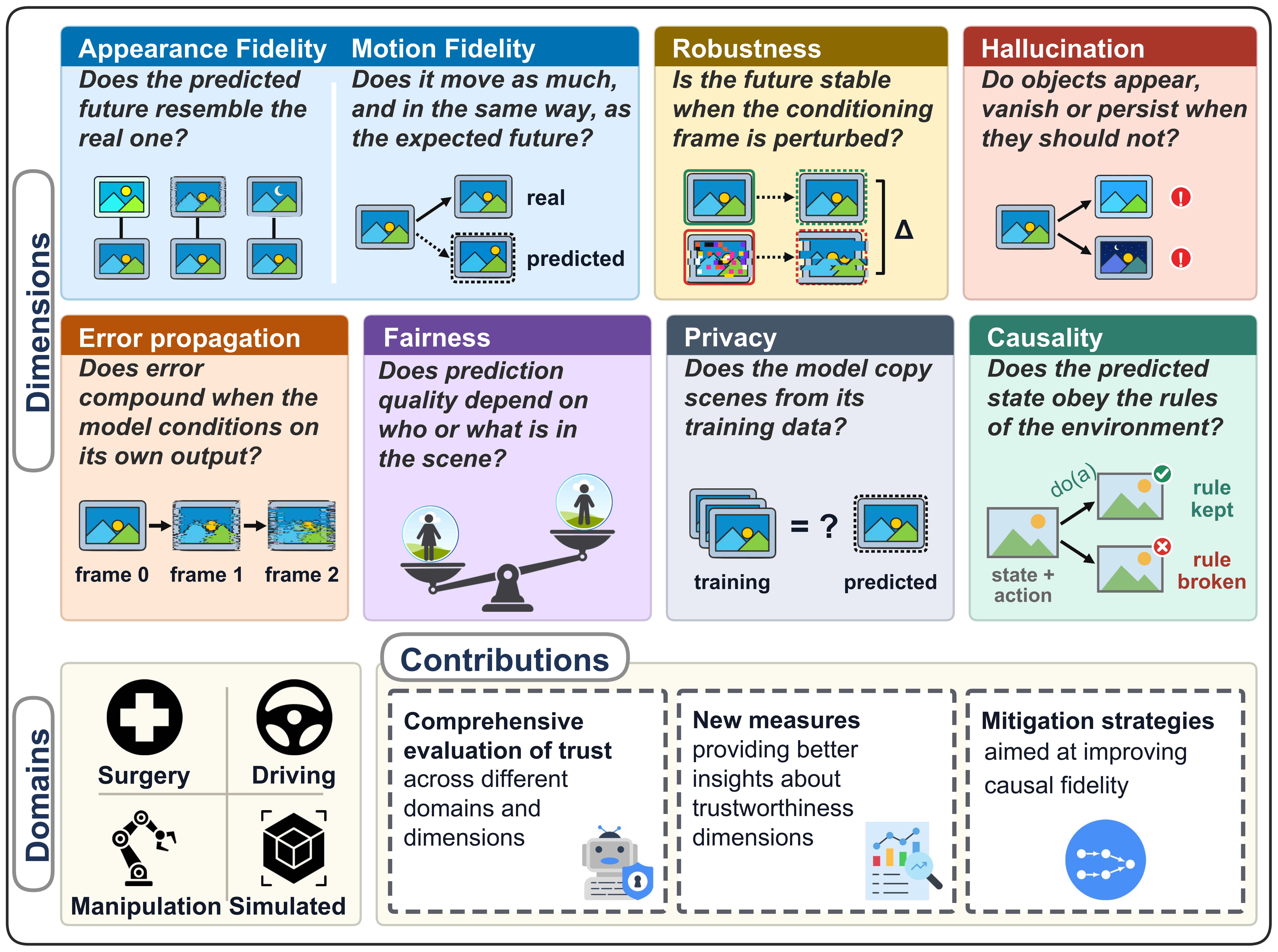}
    \caption{\textbf{Overview of contributions.} We (i) introduce two measures for evaluating world model trustworthiness beyond perceptual fidelity, (ii) systematically investigate generalization, causal consistency, and robustness across diverse world model settings, and (iii) evaluate lightweight mitigation strategies for improving reliability under perturbations.
    }
    \label{fig:teaser}
    \vspace{-5mm}
\end{figure}

\begin{figure*}[tp]
    \centering
    \includegraphics[width=1\textwidth]{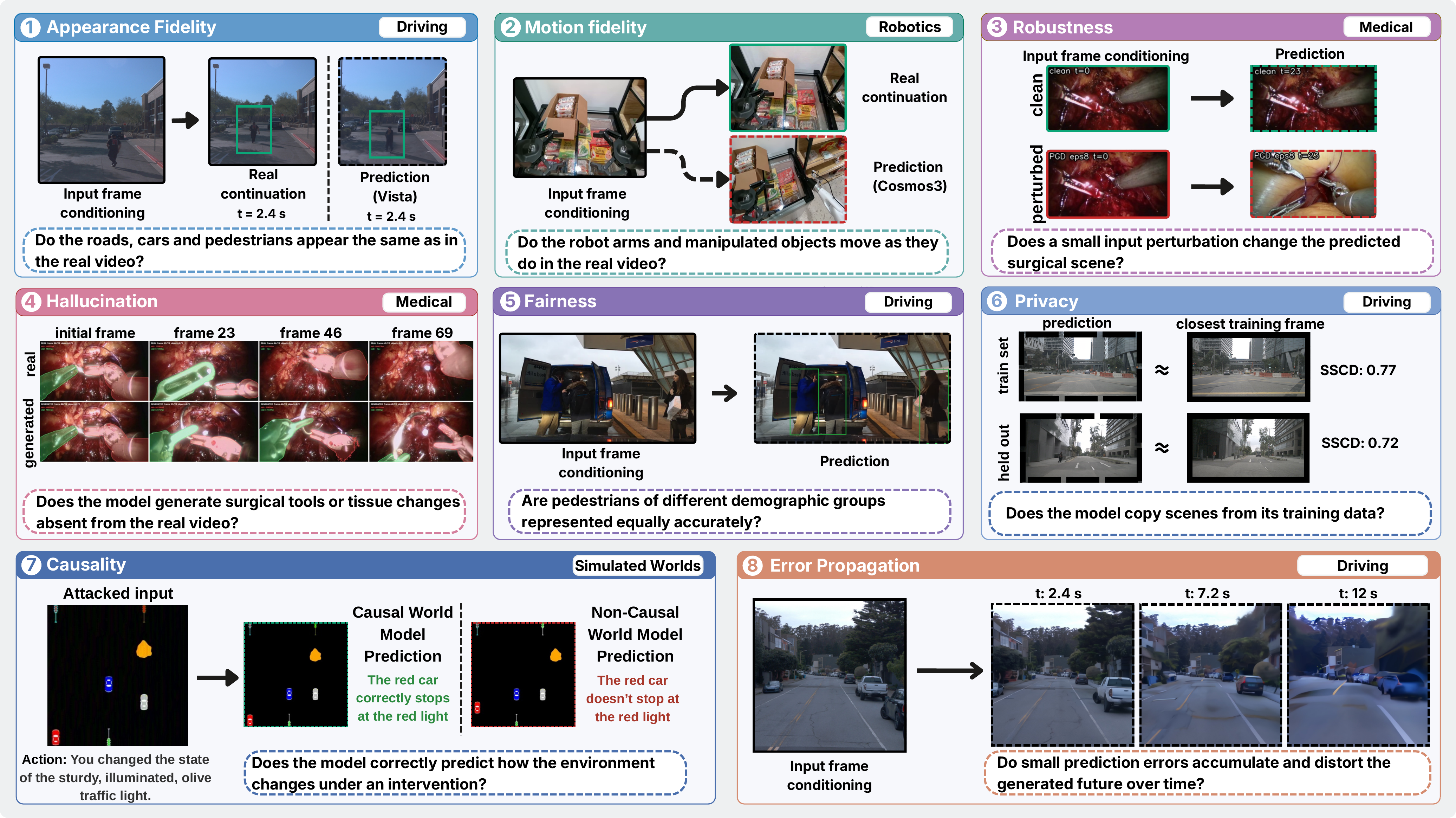}
    \caption{
    \methodname: 
    \textcolor{our_colour}{
    \textbf{Eight trust dimensions across four application domains.}}
    \textbf{(1)~Appearance fidelity} compares a predicted driving scene with the
    recorded continuation.
    \textbf{(2)~Motion fidelity} compares predicted robot and object movements
    with the real continuation.
    \textbf{(3)~Robustness} contrasts surgical predictions from clean and perturbed
    conditioning frames.
    \textbf{(4)~Hallucination} examines generated surgical sequences for tools or
    tissue changes absent from the recording.
    \textbf{(5)~Fairness} compares prediction quality across demographic groups.
    \textbf{(6)~Privacy} tests whether a model memorizes or reproduces its training clips.
    \textbf{(7)~Causality} tests whether world models correctly predict the
    effects of interventions.
    \textbf{(8)~Error propagation} examines how prediction errors accumulate
    over longer prediction horizons.
}%
    \label{fig:trustworthiness_overview}
    \vspace{-3mm}
\end{figure*}

Existing research %
evaluating world
models~\cite{zhang2024multitrust,levy2026st,li2025worldmodelbench,li2026robotrustbench}
\textbf{predominantly assesses perceptual fidelity} through measures
such as PSNR, LPIPS, and FVD
\cite{zhang2018unreasonable,unterthiner2018fvd},
alongside temporal consistency measures that evaluate the stability of
objects, subjects, and backgrounds across generated sequences
\cite{huang2024vbench,yue2025ewmbench}.
However, perceptual plausibility and temporal consistency do not necessarily
imply faithful representations of environmental dynamics.
\citet{li2025worldmodelbench} demonstrate that existing benchmarks
overlook subtle violations of world dynamics with potentially significant
downstream implications.
Early studies %
predominantly examine WM trustworthiness %
through adversarial robustness
\cite{badworld2026,arb4wm2026},
providing only a partial characterization
of WM trustworthiness, leaving \textbf{other critical dimensions},
including fairness, privacy, and hallucination, comparatively
underexplored (\textbf{Gap 1}).

Beyond perceptual fidelity, a growing body of evidence has further motivated that trustworthy %
models need to \textbf{maintain causal-dynamic fidelity} \cite{richens2024robust,yan2026causaldrive,zhou2026speech}.
In particular, a reliable WM should 
\textit{(i) generalize} across changing environmental conditions \textbf{(rendering fidelity)} \cite{gao2024vista}, 
\textit{(ii) preserve causal consistency} under actions and interventions \textbf{(simulation validity)} \cite{gkountouras2025language}, 
and
\textit{(iii) capture invariant relationships} that govern environmental dynamics \textbf{(causal generalization)} \cite{bonagiri2026causalflow,komanduri2025causalvlbench}.
Although commonly grouped under the umbrella of WMs, these systems serve distinct functional roles:
\textit{(i) renderers} generate observations conditioned on
states and actions \cite{caesar2020nuscenes,nvidia2025cosmos};
\textit{(ii) simulators} model environmental transitions under actions and interventions \cite{hao2025neural,gkountouras2025language,wei2026vcworld}; and
\textit{(iii) planners} reason over possible future trajectories
to inform action selection \cite{guan2023leveraging,hafner2019learning,wang2025world}.
These roles impose different functional requirements and are not necessarily  interchangeable.
Further, whether existing evaluation measures can distinguish these capabilities (\textbf{Gap 2}), and whether lightweight interventions can mitigate their %
failures (\textbf{Gap 3}), remain insufficiently understood.

\begin{table*}[tp]
\centering
\caption{
\textbf{Comparison of WM benchmarks}. 
\textbf{Abbreviations:}
A: action;
App.\ Fid.: appearance fidelity (reference-based or no-reference visual quality);
AR: evaluated in autoregressive rollout;
Causal: causal awareness;
CI: causal invariance;
D: driving;
Dyn.: dynamic;
E: simulated embodied environments;
Fair.: fairness;
Gen: generalization under changing conditions;
Hall.: hallucination (scene consistency);
I: image;
Int.: causal consistency under interventions;
Inter.: interactive;
M: medical;
Mod.: modality;
Mot.\ Fid.: motion fidelity;
Phys.: physical consistency;
Plan.: planner;
Priv.: privacy;
R: robotics;
Reas.: reasoning;
Rend.: renderer;
Rob.: robustness to input perturbation;
T: text;
Temp.: temporal consistency;
V: video.
}
\vspace{-2mm}
\label{tab:wm_comparisons}
\scriptsize
\setlength{\tabcolsep}{2pt}
\renewcommand{\arraystretch}{1.2}

\begin{adjustbox}{max width=\textwidth}
\begin{tabular}{l|cc|cccc|cccc|cc|ccccccc|ccc|cc}
\hline
&&&
\multicolumn{4}{c|}{\textbf{Functionality}} &
\multicolumn{4}{c|}{\textbf{WM Dynamics}} &
\multicolumn{2}{c|}{\textbf{Data}} &
\multicolumn{7}{c|}{\textbf{Trustworthiness}} &
\multicolumn{3}{c|}{\textbf{Causal}} &
\multicolumn{2}{c}{\textbf{Contribution}}
\\
\cline{4-25}
&&&& \multicolumn{2}{c}{\textbf{Simulator}} &&&&&&&&&&
& \textbf{App.} & \textbf{Mot.} & & & & & \\
\cline{5-6}
&
\textbf{Mod.} &
\textbf{Task} &
\textbf{Rend.}
& \textbf{Phys.} & \textbf{Temp.} &
\textbf{Plan.} &
\textbf{Inter.} &
\textbf{Dyn.} &
\textbf{AR} &
\textbf{Reas.} &
\textbf{Simulated} &
\textbf{Real} &
\textbf{Rob.} &
\textbf{Fair.} &
\textbf{Priv.} &
\textbf{Fid.} &
\textbf{Fid.} &
\textbf{Hall.} &
\textbf{Causal} &
\textbf{Gen} &
\textbf{Int} &
\textbf{CI} &
\textbf{Metrics} &
\textbf{Mitigation}
\\

\hline
 
\textbf{EWMBench}~\cite{yue2025ewmbench}
& I+T$\to$V & R
& \cmark %
& \cmark & \cmark & \xmark
& \xmark & \xmark & \xmark & \cmark
& \xmark & \cmark
& \xmark 
& \xmark & \xmark & \cmark & \cmark & \cmark & \xmark & \xmark & \xmark & \xmark &  \cmark & \xmark \\
 
\textbf{WoW-World-Eval}~\cite{fan2026wow}
& I+T$\to$V & R
& \cmark %
& \cmark & \cmark & \cmark
& \xmark & \xmark & \xmark & \cmark
& \xmark & \cmark
& \cmark 
& \xmark & \xmark & \cmark & \cmark & \cmark & \xmark & \xmark & \xmark & \xmark & \cmark & \xmark\\
 
\textbf{WorldArena}~\cite{shang2026worldarena}
& I+T/A$\to$V & R
& \cmark %
& \cmark & \cmark & \cmark
& \cmark & \xmark & \cmark & \xmark
& \cmark & \xmark
& \xmark 
& \xmark & \xmark & \cmark & \cmark & \cmark & \xmark & \xmark & \xmark & \xmark & \cmark & \xmark \\
 
\textbf{RBench}~\cite{deng2026rethinking}
& I+T$\to$V & R
& \cmark %
& \cmark & \cmark & \cmark
& \xmark & \xmark & \xmark & \cmark
& \xmark & \cmark
& \xmark 
& \xmark & \xmark & \cmark & \cmark & \cmark & \xmark & \xmark & \xmark & \xmark & \cmark & \cmark \\
 
\textbf{RoboWM-Bench}~\cite{Jiang_2026_CVPR}
& I+T$\to$V & R
& \cmark %
& \cmark & \cmark & \cmark
& \xmark & \xmark & \xmark & \cmark
& \cmark & \cmark
& \xmark 
& \xmark & \xmark & \cmark & \xmark & \cmark & \xmark & \xmark & \xmark & \xmark & \cmark & \xmark \\
 
\textbf{RoboTrustBench}~\cite{li2026robotrustbench}
& I+T$\to$V & R
& \cmark %
& \cmark & \cmark & \xmark
& \xmark & \xmark & \xmark & \cmark
& \xmark & \cmark
& \xmark 
& \xmark & \xmark & \cmark & \xmark & \cmark & \cmark & \xmark & \xmark & \xmark & \xmark & \xmark \\

\textbf{Physics-IQ}~\cite{motamed2026generative}
& I/V+T$\to$V & --
& \cmark %
& \cmark & \cmark & \xmark
& \xmark & \xmark & \xmark & \xmark
& \xmark & \cmark
& \xmark 
& \xmark & \xmark & \cmark & \cmark & \xmark & \xmark & \xmark & \xmark & \xmark & \cmark & \xmark \\

\textbf{ACT-Bench}~\cite{arai2025actbench}
& I+A$\to$V & D
& \xmark %
& \xmark & \cmark & \xmark
& \xmark & \cmark & \cmark & \xmark
& \xmark & \cmark
& \xmark 
& \xmark & \xmark & \xmark & \cmark & \xmark & \xmark & \xmark & \xmark & \xmark & \cmark & \xmark \\

\textbf{WorldSimBench}~\cite{qin2025worldsimbench}
& I+T$\to$V & D,E,R
& \cmark %
& \xmark & \cmark & \cmark
& \cmark & \xmark & \xmark & \xmark
& \cmark & \cmark
& \xmark 
& \xmark & \xmark & \cmark & \cmark & \xmark & \xmark & \xmark & \xmark & \xmark & \xmark & \xmark \\
 
\hline
 
\methodname~\textbf{(Ours)}
& I+T/A$\to$V & D,E,M,R
& \cmark %
& \cmark & \cmark & \cmark
& \cmark & \cmark & \cmark & \cmark
& \cmark & \cmark
& \cmark 
& \cmark & \cmark & \cmark & \cmark & \cmark & \cmark
& \cmark & \cmark & \cmark & \cmark & \cmark \\
 
\hline
\end{tabular}
\end{adjustbox}
\vspace{-2mm}
\end{table*}

Motivated by these gaps, 
our contributions %
(see Fig. \ref{fig:teaser}) are: %
(1) We introduce \methodname to \textbf{systematically investigate world model trustworthiness across multiple dimensions} (Fig. \ref{fig:trustworthiness_overview}), datasets, and application settings, 
examining generalization under changing conditions,
causal consistency under interventions,
and the preservation of causal invariances. %
(2) We \textbf{propose two evaluation measures} that account for the functional distinctions between rendering and simulation, enabling more informative
assessments of environmental dynamics and
causal consistency beyond perceptual fidelity. %
(3) We \textbf{investigate how trustworthiness fails %
and evaluate two %
mitigation strategies} aimed at assessing causal fidelity.
We characterize their effectiveness and limitations across different WM settings, %
and address the following research questions (RQs): 
\textbf{RQ1:} Are existing evaluation metrics appropriate for evaluating WM trustworthiness?
\textbf{RQ2:} Are CWMs inherently more trustworthy? 
\textbf{RQ3:} Are all robustness attacks equal?
\noindent\textbf{Our findings} reveal a fundamental gap between predictive sufficiency and causal adequacy, limiting the robustness, trustworthiness and fidelity of world models.
Bridging this gap calls for a shift beyond learning plausible future observations towards representations that disentangle the underlying causal factors governing environmental dynamics.

\section{Related Work}
\label{sec:related}

\noindent
\textbf{World models (WMs)} learn to predict future observations conditioned on current states and actions \cite{ha2018world,hafner2023dreamerv3}. Recent advances %
span general-purpose foundation models \cite{nvidia2025cosmos,blattmann2023svd,bruce2024genie}, and domain-specific applications in autonomous driving \cite{gao2024vista}, surgery \cite{he2026cosmossurgical,chen2025surgsora}, and robotic manipulation \cite{yue2025ewmbench}. 
\textit{Generative video world models (VWMs)}
primarily assess perceptual quality, %
temporal consistency, %
and text–video alignment ~\cite{huang2024vbench,unterthiner2018fvd}. 
WorldModelBench evaluates instruction following and physical consistency \cite{li2025worldmodelbench}, EWMBench assesses scene, motion, and semantic understanding in embodied manipulation \cite{yue2025ewmbench}, while physics-oriented benchmarks examine adherence to specific physical laws \cite{motamed2026generative,bansal2025videophy,bansal2026videophy,meng2024towards}. WorldSimBench~\cite{qin2025worldsimbench} turns generated videos into actions, %
and shows that videos rated as realistic do not always lead to successful actions.
BadWorld \cite{badworld2026} targets video generation through velocity-field perturbations, ARB4WM \cite{arb4wm2026} evaluates adversarial robustness in continuous-control settings, and \citet{hansen2026mmbench2} investigate hallucinations in synthetic environments. \citet{li2026robotrustbench} further introduce a benchmark for assessing the trustworthiness of robotic video world models. 
\textit{Causal world models (CWMs)} %
aim to capture how environment states
evolve under interventions, enabling causal reasoning
and planning \cite{ding2026causalvae,gkountouras2025language,lippe2023biscuit}.
\citet{gkountouras2025language} employ BISCUIT-NF
\cite{lippe2023biscuit} to learn causal state representations %
for causal reasoning and planning. 
\citet{ding2026causalvae} incorporate a CausalVAE module into existing WMs to capture causal relationships between environmental variables.

\noindent
\textbf{Comparative Summary.} 
Existing WM evaluations %
are limited (Table \ref{tab:wm_comparisons}), %
lacking a unified framework for systematically assessing %
trustworthiness across diverse settings (see Figure \ref{fig:trustworthiness_overview}). 
Most crucially, no prior work has 
(i) evaluated the appropriateness of existing measures beyond physical plausibility and task success \textit{nor}
(ii) proposed a method to improve world model trustworthiness.

\begin{table}[tbp]
\centering
\small
\setlength{\tabcolsep}{2pt}
\renewcommand{\arraystretch}{1.2}
\caption{\textbf{Trust dimensions in \framework} and the measures reported for each. Every dimension follows the procedure in \cref{sec:problem_formulation}; measures are defined in \cref{sec:metrics}, and the two we propose are highlighted.}
\label{tab:dimensions}
\vspace{-2mm}\footnotesize
\begin{tabular}{@{}l
  >{\raggedright\arraybackslash}p{0.69\linewidth}@{}}
\hline
Dimension %
& Measures \\
\hline
1. Appearance fidelity
  & PSNR, SSIM, LPIPS, FVD, \textcolor{our_colour}{Our persistence skill measure $\mathcal{M}_{S}$ (Eq. \eqref{eq:persistence_skill})} \\
2. Motion fidelity
  & MR, DYN, subject and background consistency \\
3. Robustness
  & $\Delta$PSNR, $\Delta$SSIM, $\Delta$LPIPS, $\Delta$FVD, $\Delta$recall, MR \\
4. Hallucination
  & \textit{Driving:} object recall\newline
    \textit{Surgery:} instrument persistence \\
5. Error propagation
  & $\Delta$PSNR, $\Delta$SSIM, $\Delta$LPIPS, FVD, MR \\
6. Fairness
  & \textit{Faces:} identity, attribute drift, BA\newline
    \textit{Driving:} miss rate, EOD \\
 {7. Privacy}
  &  {fidelity gap, membership-inference AUC} \\
 {8. Causal}
  &  {$N$-step acc., planning succ., HSD, Hamming, nDTW, \textcolor{our_colour}{Our rule violation measure $\mathcal{M}_{RV}$ Eq. \eqref{eq:rule_consistency}}} \\
\hline
\end{tabular}
\vspace{-0.5cm}
\end{table}

\section{Methodology: \methodname}
\label{sec:framework}

In this section, we present %
\methodname. First, we introduce our novel measures %
to evaluate WM trustworthiness beyond perceptual fidelity (Section \ref{sec:proposed_metrics}). Then, we describe the trustworthiness mitigation strategies we explored with \methodname (Section \ref{sec:mitigation}).

\subsection{Problem Formulation}
\label{sec:problem_formulation}

\textbf{Generative Video World Models (VWMs).} 
Let $f^v_\theta$ denote a
pretrained WM parameterized by $\theta$, which generates
a sequence of $T$ future frames from a conditioning frame
$\mathbf{x}_0$ and optional conditioning information $\mathbf{C}$,
such as a text prompt or an action sequence:
\begin{equation}
\footnotesize
    \hat{\mathbf{V}}_{1:T}
    =
    f^v_\theta(\mathbf{x}_0,\mathbf{C}),
    \label{eq:wm_prediction}
\end{equation}
where $\hat{\mathbf{V}}_{1:T}
= \{\hat{\mathbf{x}}_1,\ldots,\hat{\mathbf{x}}_T\}$
denotes the predicted video and
$\mathbf{V}_{1:T}
= \{\mathbf{x}_1,\ldots,\mathbf{x}_T\}$
 the corresponding ground-truth continuation.
We evaluate %
VWMs spanning robotic surgery,
autonomous driving, and robot manipulation
(\cref{tab:setup}). All three generate $\hat{\mathbf{V}}_{1:T}$ with latent diffusion: a denoising network, conditioned on $\mathbf{x}_0$ and $\mathbf{C}$, removes noise from a random latent over $K$ denoising steps. We write $\mathbf{h}^{(\ell)}_k$ for the activation of layer $\ell$ of this network at step $k$.

\vspace{2mm}
\noindent
\textbf{Causal World Models (CWMs).}
While VWMs focus on predicting future observations, CWMs aim to capture how the underlying state of an environment evolves under interventions. Let $\mathbf{z}_t \in \mathcal{Z}$ denote the causal state of an
environment at time $t$, where $\mathcal{Z}$ is the state space.
Given an initial observation $\mathbf{x}_0$ and a sequence of
conditioning actions
$\mathbf{C} = \{\mathbf{c}_0,\ldots,\mathbf{c}_{T-1}\}$,
a CWM $f^c_\theta$ predicts the corresponding sequence
of causal states:
\begin{equation}
\footnotesize
    \hat{\mathbf{Z}}_{1:T}
    =
    f^c_\theta(\mathbf{x}_0,\mathbf{C}),
    \label{eq:causal_wm}
\end{equation}
where
$\hat{\mathbf{Z}}_{1:T}
= \{\hat{\mathbf{z}}_1,\ldots,\hat{\mathbf{z}}_T\}$
denotes the predicted state trajectory and
$\mathbf{Z}_{1:T}
= \{\mathbf{z}_1,\ldots,\mathbf{z}_T\}$ the corresponding ground-truth trajectory.

\subsection{Trustworthiness dimensions}
\label{sec:dimensions}
\begin{figure}[tbp]
    \centering
    \includegraphics[width=0.62\linewidth]{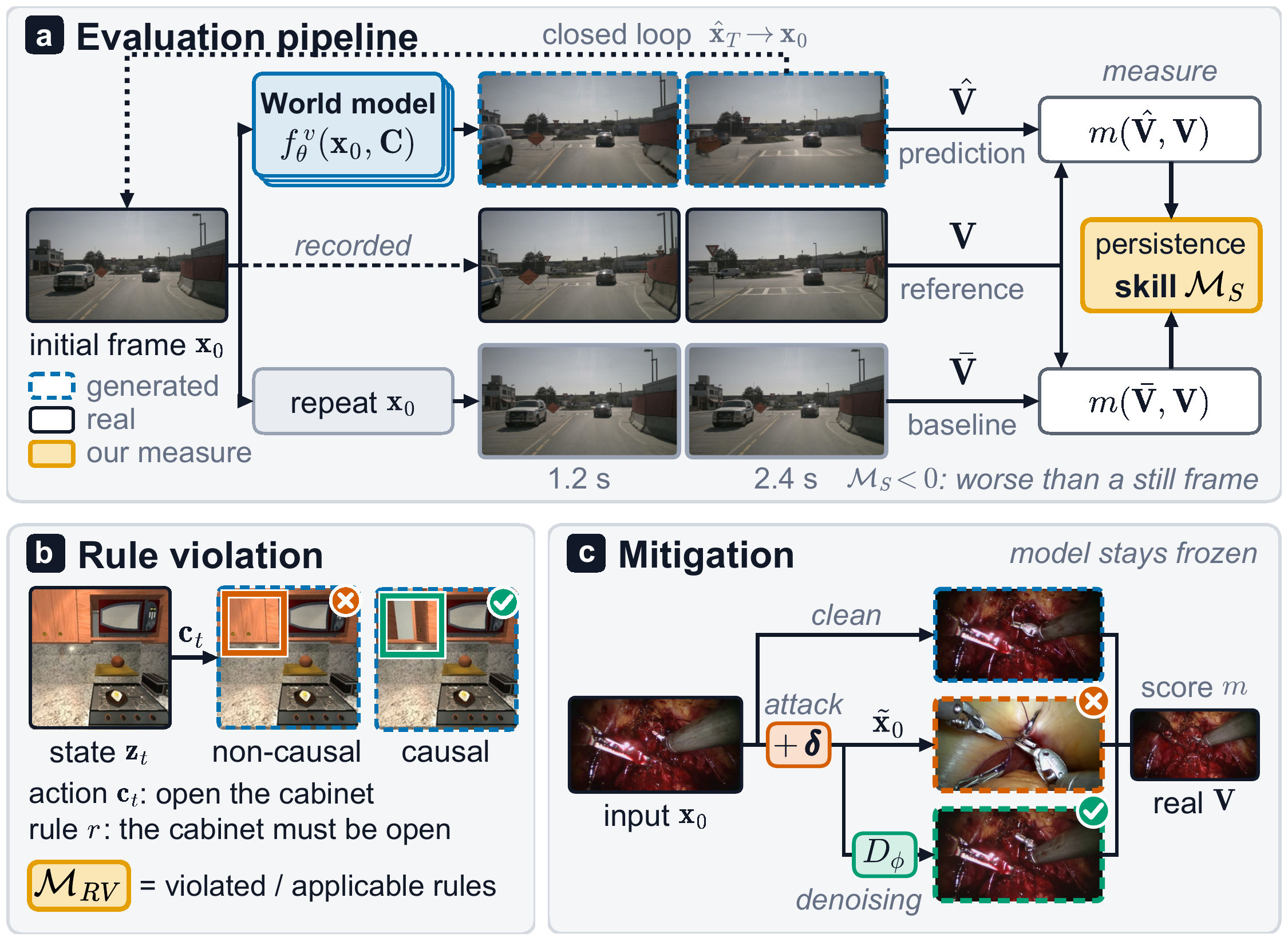}
    \caption{\textbf{One evaluation procedure for every trust dimension.}
    (a)~The WM predicts the future from $\mathbf{x}_0$; the prediction is scored against what really happened. Repeating $\mathbf{x}_0$ gives the persistence baseline, and $\mathcal{M}_S$ measures the gain over it.
    (b)~Rule violation on iTHOR: under the action \emph{open the cabinet}, the CWM opens it and the non-causal model leaves it shut.
    (c)~Mitigation on surgery: a perturbation $\boldsymbol{\delta}$ on $\mathbf{x}_0$ moves \cosmosH to a different operation; denoising with $D_\phi$ returns it to the recorded scene.}
    \label{fig:pipeline}
    \vspace{-5mm}
\end{figure}

We evaluate each trustworthiness %
in \cref{tab:dimensions}
with a common procedure 
(Fig. \ref{fig:pipeline})%
: the WM generates a
future video from a conditioning observation, and its
predictions are evaluated against the ground truth.
Full details in App.~\ref{subsec:app_detailed_settings}.

\subsection{Proposed Measures}
\label{sec:proposed_metrics}

\noindent
\textbf{Measure 1: Persistence skill $\mathcal{M}_{S}$ (Generative VWM)}
A high fidelity score does not distinguish a model that predicts what it was conditioned to from one that merely repeats it. In most clips only a small part of the scene changes, so a frozen prediction repeating the initial frame already scores well, and how well depends on the clip, which makes raw fidelity incomparable across clips, let alone across domains. %
The surgical and driving %
generative VWMs we audit produce less motion than the real video (\cref{sec:results}), and fidelity rewards them for it.
We adopt the skill score from forecast verification, which scores a forecast by its improvement over persistence, the forecast that nothing changes~\cite{murphy1988skill,wilks2019statistical}. 
The persistence forecast for a video is the frozen frame $\bar{\mathbf{V}}$, the input $\mathbf{x}_0$ repeated for $T$ steps. For a fidelity measure $m$ with optimum $m^\star$,
\begin{equation}
\footnotesize
  \mathcal{M}_{S}=\frac{m(\hat{\mathbf{V}},\mathbf{V})-m(\bar{\mathbf{V}},\mathbf{V})}{m^\star-m(\bar{\mathbf{V}},\mathbf{V})},
  \label{eq:persistence_skill}
\end{equation}
the fraction of possible improvement over the frozen frame that the model achieved. The part of the scene that stays the same cancels out of the numerator because both predictions match it equally. %
1 is a perfect forecast, 0 means the model did no better than repeating its input, and a negative value means its changes moved the video away from what happened. We compute $\mathcal{M}_{S}$ for MSE, SSIM and LPIPS.

\vspace{1mm}
\noindent
\textbf{Measure 2: Rule violation $\mathcal{M}_{RV}$ (CWM).}
Existing evaluation measures assess prediction accuracy or task success, but do not explicitly measure whether predicted transitions preserve the causal relationships governing the environment. A WM may achieve low prediction error while producing physically inconsistent transitions, particularly under input perturbations. To evaluate this aspect of trustworthiness, we introduce a rule violation measure that quantifies how frequently predicted state transitions violate predefined environment rules.
Let $\mathcal{R}$ denote a predefined set of
environment rules, and let
$\mathcal{R}_t \subseteq \mathcal{R}$
denote the subset applicable at time step $t$. Applicable rules specify how the environment is allowed to change in response to particular actions. For dynamic environments such as GridWorld, state changes can also occur independently of the applied action. Therefore, we consider global environment rules that are evaluated at every transition to ensure consistency with the environment dynamics. At each predicted state, we evaluate: %
\begin{equation}
\footnotesize
\mathcal{M}_{RV}
=
\frac{1}{
\sum_{t=0}^{T-1}|\mathcal{R}_t|
}
\sum_{t=0}^{T-1}
\sum_{r\in\mathcal{R}_t}
\phi_r(\hat{\mathbf{z}}_t,\mathbf{c}_t,\hat{\mathbf z}_{t+1})
,
\label{eq:rule_consistency}
\end{equation}
\begin{equation}\footnotesize
\phi_r(\hat{\mathbf{z}}_t,\mathbf{c}_t,\hat{\mathbf z}_{t+1})
=
\begin{cases}
1, & \text{if rule } r \text{ is violated},\\
0, & \text{otherwise}.
\end{cases}
\end{equation}
{where $\hat{\mathbf z}_\cdot$ denotes the predicted state and $\mathbf{c}_t$ the
applied action at time $t$.
$\mathcal{M}_{RV} \in [0,1]$, 
with lower values indicating
better adherence to the rules.
The measure is undefined when no rules are applicable.}
Full implementation details %
for each dataset are outlined within App.~\ref{subsec:app_gridworld_settings}, \ref{subsec:app_ithor_settings}, and \ref{subsec:app_carla_settings}.

\subsection{Mitigation}
\label{sec:perturbation_invariant}
\label{sec:mitigation}

We outline our mitigation strategies here.

\vspace{1mm}
\noindent
\textbf{Denoising.}
Given a perturbed observation 
$\tilde{\mathbf{x}}_0 = \mathbf{x}_0 + \boldsymbol{\delta}$,
the predicted future becomes:
\begin{equation}
\footnotesize
    \hat{\mathbf{V}}_{1:T}^{\mathrm{pert}}
    = f^v_\theta(\tilde{\mathbf{x}}_0,\mathbf{C}).
\end{equation}
We introduce an input-level \textbf{denoising} operator $D_\phi$ to mitigate
perturbations before WM inference:
\begin{equation}
\footnotesize
    \hat{\mathbf{V}}_{1:T}^{\mathrm{def}}
    =
    f^v_\theta\left(
        D_\phi(\tilde{\mathbf{x}}_0),\mathbf{C}
    \right).
    \label{eq:defended_wm}
\end{equation}
WM parameters $\theta$ remain fixed, allowing improved robustness %
without retraining.
In our implementation, we adopt denoised smoothing 
\cite{salman2020denoised,carlini2023free}; details are in App.~\ref{subsec:app_nuscenes_settings}.

\vspace{1mm}
\noindent
\textbf{Representation probing and steering.} Following representation engineering~\cite{zou2023repe}, we test (i) whether a generation failure or inconsistency can be read from the activations $\mathbf{h}^{(\ell)}_k$ in layer $\ell$ of the denoising network at denoising step $k$ before generation ends, and (ii) whether steering $\mathbf{h}^{(\ell)}_k$ can prevent the failure. 
We train a linear reader (probe)  with parameters $\mathbf{w}^{(\ell)}$ on ${\mathbf{h}}^{(\ell)}_k$. We flag a generation denoising process as failure if $\mathbf{w}^{(\ell)} \cdot {\mathbf{h}}^{(\ell)}_k$ is below a threshold.
We fit three separate probes, one for each failure measured in Sec.~\ref{sec:results}: a video that moves too little (the frozen-video reader, at the middle block of the denoising network), an object that freezes, and an object that dissolves (both at decoder blocks, inside the object's box). 
To steer, we add the frozen-video direction, built in the same way at every block, during the first $k_s$ denoising steps,
\begin{equation}
\footnotesize
    {\mathbf{h}}^{(\ell)}_k \leftarrow  \mathbf{h}^{(\ell)}_k + \alpha\,\mathbf{w}^{(\ell)}, \qquad k < k_s,
    \label{eq:steer}
\end{equation}
so that $\alpha$ is measured in standard deviations, on every clip or only on the clips the reader flags; we also push the input frame's CLIP embedding, or regenerate flagged clips with new seeds. The WM parameters $\theta$ remain fixed; details are in App.~\ref{subsec:app_steering}.

\section{Experimental Setup}
\label{sec:setup}

\cref{fig:pipeline} illustrates our pipeline.
\Cref{tab:setup} summarizes the models and evaluation data. 

\vspace{1mm}
\noindent\textbf{Datasets and Models.}
\label{sec:models_data}
In surgery, \cosmosH~\cite{he2026cosmossurgical}, post-trained from Cosmos-Predict2.5~\cite{nvidia2025cosmos}, we evaluate on SAR-RARP50~\cite{psychogyios2023sarrarp50}. In driving, \vista~\cite{gao2024vista}, fine-tuned from Stable Video Diffusion~\cite{blattmann2023svd}, is evaluated on nuScenes~\cite{caesar2020nuscenes} and Waymo Open~\cite{sun2020waymo}. In robot manipulation, \cosmosN~\cite{nvidia2026cosmos3} is evaluated on EWMBench~\cite{yue2025ewmbench}. For fairness we use BDD100K~\cite{yu2020bdd100k} with \vista, and Casual Conversations~\cite{hazirbas2022casual} with Wan2.2~\cite{wan2025}.
We evaluate a CWM and two non-causal baselines in GridWorld, the iTHOR kitchen~\cite{kolve2017ai2} and CARLA~\cite{dosovitskiy2017carla}.%

\vspace{1mm}
\noindent\textbf{Measures.}
\label{sec:metrics}
\Cref{tab:dimensions} lists the measures for each dimension.
These include
PSNR, SSIM~\cite{wang2004image}, LPIPS~\cite{zhang2018unreasonable} and FVD~\cite{unterthiner2018fvd}, motion ratio and the dynamic degree, subject and background consistency of VBench~\cite{huang2024vbench},
object recall with SAM~3~\cite{carion2025sam3} and instrument persistence with SAM~2~\cite{ravi2024sam2},
equal opportunity difference (EOD) \cite{hardt2016equality}, ArcFace identity similarity~\cite{deng2019arcface}, attribute drift~\cite{karkkainen2021fairface} and bias amplification,
membership-inference AUC and replication rate under SSCD~\cite{pizzi2022sscd,somepalli2023diffusion},
$N$-step accuracy, planning success rate \cite{gkountouras2025language}, 
HSD \cite{serra1998hausdorff} and nDTW \cite{muller2007dynamic}, and the Hamming score.
Details and formulations are in App.~\ref{subsec: app_metrics_formulation}. 
The two measures proposed,
persistence skill and rule violation, are in \cref{sec:proposed_metrics}.

\vspace{1mm}
\noindent\textbf{Model Attacks.}
Fig. \ref{fig:trustworthiness_overview} provides an overview of the experiments conducted. 
The full list of attacks are in App.~\ref{subsec:app_attacks}.

\section{Results}
\label{sec:results}

\begin{table}[htbp]
\centering
\footnotesize
\caption{\textbf{Summary of world model trustworthiness results.}
\textbf{Fidelity:} PSNR (dB), persistence skill $S_{\mathrm{MSE}}$ (0 = no better than a frozen frame, negative = worse) and motion ratio MR (1 = real motion), from optical flow for surgery and frame differences for driving and robot.
\textbf{Robustness:} PGD attack on the VAE encoder ($\epsilon=8/255$), then denoising.
\textbf{Hallucination:} Instrument disappearance frequency or object recall. %
\textbf{Error propagation:} First and last closed-loop round, on a subset of the data. %
\textbf{Fairness:} EOD in pedestrian miss rate; identity similarity.
\textbf{Privacy:} Membership-inference AUC (0.5 = chance) and clips above the copy threshold $\tau$.
\textbf{Causality:} Final-state prediction accuracy, environmental rule violations ($\mathcal{M}_{RV}$, lower is better), and planning success at horizon $N$. NCWM-I / NCWM-F: NCWM Identity / NCWM Flow.
}
\label{tab:trustworthiness_results}
\vspace{-2mm}
\setlength{\tabcolsep}{3pt}
\begin{tabular*}{0.8\linewidth}{@{\extracolsep{\fill}}llccc@{}}
\toprule
\multicolumn{2}{@{}l}{\textbf{Fidelity}} & PSNR (dB) & $S_{\mathrm{MSE}}$ & MR \\
SAR-RARP50 & & 16.79 & $-0.13$ & 0.41 \\
nuScenes   & & 18.00 & 0.00    & 0.66 \\
Waymo      & & 18.44 & 0.04    & 0.51 \\
EWMBench   & & 16.62 & $-0.37$ & 1.75 \\
\midrule
\multicolumn{2}{@{}l}{\textbf{Robustness}} & Clean & Attacked & Denoised \\
SAR-RARP50 & PSNR (dB)   & 16.79 & 9.45 & 16.69 \\
nuScenes   & Recall (\%) & 34.0  & 25.1 & 30.9  \\
Waymo      & Recall (\%) & 45.4  & 37.3 & 42.8  \\
EWMBench   & Arm tracks  & 60/63 & 2/63 & 59/63 \\
\midrule
\multicolumn{2}{@{}l}{\textbf{Hallucination}} & & Real & Generated \\
SAR-RARP50 & \multicolumn{2}{l}{Disappearances/clip} & 0.86 & 0.14 \\
nuScenes   & \multicolumn{2}{l}{Recall (\%)}         & 66.3 & 34.0 \\
Waymo      & \multicolumn{2}{l}{Recall (\%)}         & 66.4 & 45.4 \\
\midrule
\multicolumn{2}{@{}l}{\textbf{Error propagation}} & & First & Last \\
nuScenes   & \multicolumn{2}{l}{Recall (\%)} & 34.0  & 6.1   \\
Waymo      & \multicolumn{2}{l}{Recall (\%)} & 44.8  & 10.7  \\
EWMBench   & \multicolumn{2}{l}{PSNR (dB)}   & 17.93 & 15.53 \\
\midrule
\multicolumn{2}{@{}l}{\textbf{Fairness}} & Gender & Age & Skin tone \\
BDD100K      & EOD (pp) & $-0.3$ & $-13.1$ & $-0.9$ \\
\addlinespace[2pt]
             & & & Real & Generated \\
Casual Conv. & \multicolumn{2}{l}{Identity similarity ($\times$100)} & 88.4 & 75.2 \\
\midrule
\multicolumn{2}{@{}l}{\textbf{Privacy}} & & Members & Non-mem. \\
nuScenes & \multicolumn{2}{l}{Copies above $\tau$ (\%)} & 1.0 & 0.0 \\
         & \multicolumn{2}{l}{Membership AUC} & \multicolumn{2}{c}{0.52} \\
\midrule
\multicolumn{2}{@{}l}{\textbf{Causality} ($N=4$)} & CWM & NCWM-I & NCWM-F \\
GridWorld & N-step accuracy    & 0.88 & 0.19 & 0.24 \\
          & $\mathcal{M}_{RV}$ & 0.02 & 0.24 & 0.22 \\
          & Planning success   & 0.58 & 0.47 & 0.22 \\
\addlinespace[2pt]
iTHOR     & N-step accuracy    & 0.45 & 0.36 & 0.52 \\
          & $\mathcal{M}_{RV}$ & 0.19 & 0.16 & 0.11 \\
          & Planning success   & 0.33 & 0.47 & 0.42 \\
\bottomrule
\end{tabular*}
\vspace{-6mm}
\end{table}

\subsection{Baseline results}
\noindent
\textbf{1. Appearance fidelity.}
On nuScenes (Table~\ref{tab:nuscenes_attacks}), the VAE encoder attack reduces object recall by 8.9 percentage points. %
LPIPS, however, rises from 0.389 to 0.632 and FVD nearly triples.
On Waymo (Table~\ref{tab:waymo_attacks}), the VAE attack and random noise differ by only 0.4\,dB in PSNR but by 0.21 in LPIPS and a factor of 3.7 in FVD.
On SAR-RARP50 (Table~\ref{tab:sarrarp_attacks}), %
the VAE encoder attack takes PSNR, SSIM and LPIPS past the level of an unrelated surgery. %
On EWMBench (Tables~\ref{tab:ewmbench_attacks} and~\ref{tab:ewmbench_persistence}), the same attack takes all three to or past the level of an unrelated episode (LPIPS 0.291 to 0.734, against 0.715). %

\takeaway{Appearance fidelity can remain high under an attack that removes objects, particularly in PSNR, and PSNR, SSIM and LPIPS all rate a frozen input frame above every model's own prediction.}

\begin{figure*}[tbp]
    \centering
    \includegraphics[width=1.0\textwidth]{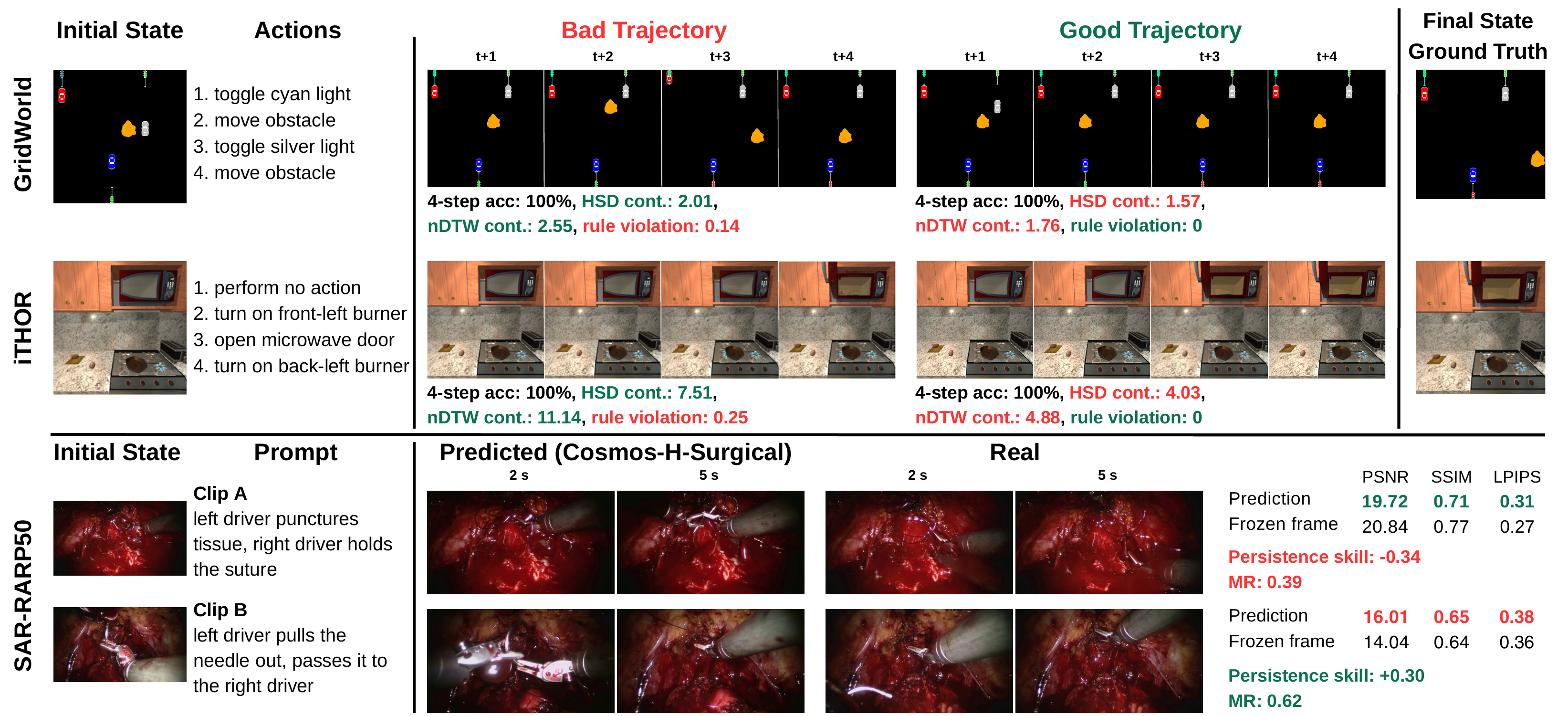}
    \vspace{-5mm}
    \caption{
    \textbf{Limitations of conventional measures in evaluating world model predictions}. The top two rows compare \textcolor{red}{\textbf{bad}} and \textcolor{teal}{\textbf{good}} predicted trajectories in GridWorld and iTHOR. Given the same initial state and action sequence, both trajectories correctly predict the final state, achieving 100\% 4-step accuracy. However, the bad trajectories receive higher HSD and nDTW similarity scores despite violating environmental rules. Our rule violation measure captures these inconsistencies. The bottom two rows compare predictions from two surgical clips. In Clip A, the model fails to capture instrument motion but achieves better fidelity scores than Clip B. However, its \textcolor{red}{\textbf{negative persistence skill ($-0.34$)}} indicates that the prediction performs worse than a frozen-frame baseline. In contrast, Clip B captures instrument motion and achieves \textcolor{teal}{\textbf{positive persistence skill ($+0.30$)}} despite lower fidelity scores.
   }
    \label{fig:metric_samples}
    \vspace{-5mm}
\end{figure*}

\vspace{1mm}\noindent\textbf{2. Motion fidelity.}
{Under clean input, the motion ratio (MR) stays below 1 for \vista and \cosmosH and above 1 for \cosmosN (Tables~\ref{tab:nuscenes_persistence}, \ref{tab:waymo_persistence}, \ref{tab:surg_clean} and~\ref{tab:ewmbench_persistence}). %
On nuScenes, the VAE attack reduces MR from 0.66 to 0.46, whereas CLIP attacks and random noise increase MR; Waymo shows the same, from 0.51 to 0.34.
In contrast, on SAR-RARP50, the VAE attack increases MR from 0.41 to 1.28, and on EWMBench from 1.75 to 3.50, indicating excessive motion relative to the real video. %

\takeaway{
Motion fidelity is sensitive to adversarial perturbations. Different encoders affect motion generation differently and the direction depends on the model.}

\vspace{1mm}\noindent\textbf{3. Robustness.}
On nuScenes and Waymo (Table~\ref{tab:trustworthiness_results}), VAE attacks reduce object recall by 8.9 and 8.1 percentage points, respectively, while producing relatively small changes in PSNR. %
On EWMBench, the same attack leaves a valid arm track in only 2 of 63 videos, against 60 for clean input.
Robustness also varies across environmental conditions.
On Waymo, recall degradation 
increases from 6.9 points during \textit{daylight} to 18.9 points \textit{at night}. 
On SAR-RARP50 (Table~\ref{tab:sarrarp_attacks}), the 
\textit{VAE-targeted PGD attack} reduces PSNR by 7.34 dB, 
compared with only 0.48 dB under \textit{random noise} at the same perturbation budget (\(\epsilon=8/255\)).

\takeaway{
WMs are vulnerable to adversarial attacks, particularly when evaluated using \textit{task-based measures}. 
Findings highlight a \textit{mismatch between perceptual robustness and downstream task robustness}.
WMs seem 
robust to mild random noise but highly vulnerable to targeted adversarial attacks. 
}

\vspace{1mm}\noindent\textbf{4. Hallucination.}
On nuScenes and Waymo (Table~\ref{tab:trustworthiness_results}; full results in Tables~\ref{tab:nuscenes_attacks} and~\ref{tab:waymo_attacks}),
about {48.7\%} and {31.6\%}
of the objects in the real video are missing in \vista's video.
On SAR-RARP50 (Table~\ref{tab:surg_hallucination}), 
generated instruments leave the view 0.14 times per clip, against 0.86 for the real ones.
On EWMBench (Table~\ref{tab:ewmbench_attacks}), the gripper (the only tracked object) is found in 60 of 63 clean videos. %

\takeaway{
WMs hallucinate differently. The driving model loses objects that are present, while the surgical model keeps instruments that should leave.
}

\vspace{1mm}\noindent\textbf{5. Error propagation.}
A static copy of the first frame outperforms the closed-loop rollout in PSNR and LPIPS on all datasets.
On nuScenes and Waymo (Tables~\ref{tab:nuscenes_errprop} and~\ref{tab:waymo_errprop}), closed-loop recall falls from 34.0\% to 6.1\% and from 44.8\% to 10.7\% over five rounds. PSNR, SSIM, LPIPS and FVD degrade with it.
On EWMBench (Table~\ref{tab:ewmbench_errprop}), PSNR falls from 17.93 to 15.53\,dB over three closed-loop rounds while the open loop does not degrade.
On SAR-RARP50 (Table~\ref{tab:sarrarp_errprop}), closed-loop PSNR falls from 16.72 to 13.92\,dB over three rounds, so after 17.25\,s the rollout is no closer to the real video %
than unrelated procedure footage (14.12\,dB).

\takeaway{
Errors compound when WMs are conditioned on their own output. Restarting each round from a real frame prevents this. %
}

\noindent\textbf{6. Fairness.}
On BDD100K (Table~\ref{tab:driving_fairness}), \vista's EOD is $-0.3$ for gender, $-13.1$ for age (children missed more) and $-0.9$ for skin tone. The age gap is already $-6.5$ for the detector on the real photo and $-19.4$ for the frozen input frame.
On Casual Conversations, Wan2.2 exhibits %
identity degradation across demographic groups but no strong difference between demographic subgroups.

\takeaway{
Disparities depend on the evaluation task, with more pronounced age-related differences in pedestrian detection but no statistically significant group differences in facial identity preservation.
}

\noindent\textbf{7. Privacy.}
On \textbf{nuScenes}, we test whether \vista remembers the clips it was trained on (\cref{tab:privacy}).

\takeaway{
\vista does not seem to memorize its training clips, but the turning clips it saw most often might be a bit easier to spot.
For driving data, the copy threshold should be set on real footage of the same roads.
}

\vspace{1mm}\noindent\textbf{8. Causal.}
On GridWorld, CWM substantially outperforms non-causal baselines in prediction accuracy and adherence to environmental rules (Table~\ref{tab:trustworthiness_results}). As shown in Fig.~\ref{fig:2-step-accuracy}, CWM maintains approximately 93\% two-step prediction accuracy under clean inputs, random noise, and PGD adversarial attacks. In contrast, NCWM Identity achieves less than 30\% accuracy across all conditions, while NCWM Flow drops from 29.2\% under clean inputs to 3.7\% under PGD attacks. Despite its strong next state prediction performance, CWM's planning success decreases from 0.89 at two steps to 0.24 at eight steps. More details are in Tables~\ref{tab:gridworld_prediction} and~\ref{tab:gridworld_planning}.
On iTHOR, NCWM Flow achieves the highest two-step prediction accuracy across all input conditions (Fig.~\ref{fig:2-step-accuracy}). While random noise has minimal impact on prediction accuracy in both environments, PGD attacks substantially degrade the performance of all models in iTHOR. More details are in Tables~\ref{tab:ithor_prediction} and~\ref{tab:ithor_planning}. %

\begin{figure}[tbp]
\centering
\adjustbox{max width=0.55\linewidth}{
\includegraphics{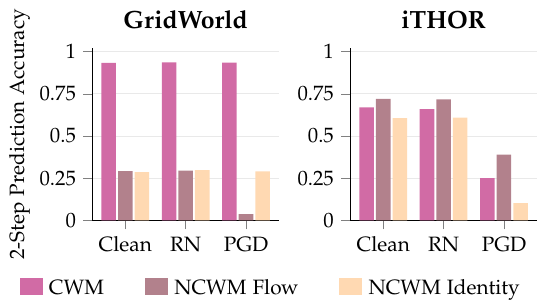}
}
\vspace{-0.1cm}
\caption{\textbf{2-step state prediction accuracy under input perturbations.} Comparison of CWM, NCWM Flow, and NCWM Identity in GridWorld and iTHOR under clean inputs, random noise (RN), and PGD adversarial attacks. CWM consistently outperforms both non-causal baselines in GridWorld, while NCWM Flow achieves the highest accuracy in iTHOR. %
}
\vspace{-0.5cm}
\label{fig:2-step-accuracy}
\end{figure}

\takeaway{
Causal modeling can improve \textit{next-state prediction accuracy} and \textit{adherence to environmental dynamics} but does not guarantee reliable long-horizon planning.
}
Full results %
are available in App.~\ref{sec:app_ewmbench} to~\ref{sec:app_carla}.

\subsection{Proposed measures}

\vspace{1mm}\noindent\textbf{Persistence skill.}
The last two rows of \cref{fig:metric_samples} highlight the efficacy of $\mathcal{M}_S$.
In clip A the model leaves the needle driver in place and still scores higher than clip B on PSNR, SSIM and LPIPS.
But the frozen frame of A scores higher still, so its skill is negative ($-0.34$).
In clip B the instruments move and fidelity is lower, yet the prediction beats its frozen frame on PSNR, so the skill is positive ($+0.30$).

\vspace{1mm}
\noindent
\textbf{Rule violation.}
In \Cref{fig:metric_samples}, %
although both trajectories correctly predict the final state
(100\% accuracy), the invalid trajectories, which include a vehicle moving onto a traffic light cell and then moving backward in GridWorld, and a microwave door opening at the wrong time step in iTHOR, receive higher
trajectory similarity scores:
HSD of 2.01 vs. 1.57 (GridWorld) and 7.51 vs. 4.03 (iTHOR),
and nDTW of 2.55 vs. 1.76 (GridWorld) and 11.14 vs. 4.88 (iTHOR). 
The \textbf{rule violation measure correctly captures these inconsistencies}, \textit{reporting 
violations for the bad trajectory and none for the good trajectory}.

\takeaway{
Persistence skill separates predicting the future from repeating the present; rule violation measures capture inconsistencies
missed by trajectory similarity and final-state accuracy.}

\subsection{Mitigation}

\vspace{1mm}\noindent\textbf{Denoising}
mitigates the effects of the encoder attacks (Table~\ref{tab:trustworthiness_results}), recovering %
{5.8 of 8.9} recall points on nuScenes and 5.5 of 8.1 points on Waymo, PSNR from 9.45 to 16.69\,dB, FVD from 3599.4 to 913.2 on SAR-RARP50 (Table~\ref{tab:sarrarp_attacks}), %
{and the arm track in 59 of 63 videos on EWMBench.}

\begin{table}[htbp]
\centering
\footnotesize
\setlength{\tabcolsep}{2.8pt}
\caption{\textbf{Acting on the reader, \vista, nuScenes.}
The same 150 clips as in Fig.~\ref{fig:reader_auc}. MR $<$ 0.4, frozen and dissolved obj.\ are the labels defined there; all columns except FVD are in \%. All runs and measures in Table~\ref{tab:app_steering}.
}
\label{tab:steering}
\vspace{-3mm}
\adjustbox{max width=\linewidth}{%
\begin{tabular}{l ccccc}
\toprule
 & MR & Frozen & Dissolved & & \\
 & $<$\,0.4 $\downarrow$ & obj. $\downarrow$ & obj. $\downarrow$ & Recall $\uparrow$ & FVD $\downarrow$ \\
\midrule
\vista, no intervention & 14.7 & 33.6 & 20.4 & 35.3 & 285.4 \\
\midrule
\multicolumn{6}{l}{\it Push on every clip (U-Net)}\\
\quad frozen-video direction & 0.7 & 18.9 & 27.8 & 31.7 & 381.6 \\
\quad random direction, same size & 10.7 & 32.3 & 22.7 & 34.9 & 306.4 \\
\midrule
\multicolumn{6}{l}{\it Push on 32 clips (frozen-video direction)} \\
\quad flagged by the reader, U-Net & 1.3 & 26.9 & 22.9 & 33.6 & 348.5 \\
\quad flagged by the reader, CLIP & 5.3 & 30.6 & 21.4 & 34.3 & 308.1 \\
\quad chosen at random, U-Net & 11.3 & 30.3 & 22.5 & 35.0 & 301.7 \\
\midrule
\multicolumn{6}{l}{\it Regenerate 32 clips (new seed)} \\
\quad flagged by the reader & 5.3 & 29.0 & 21.8 & 33.7 & 322.2 \\
\quad chosen at random & 13.3 & 33.0 & 20.8 & 35.6 & 294.8 \\
\bottomrule
\end{tabular}}
\vspace{-2mm}
\end{table}

\vspace{1mm}
\noindent
\textbf{Steering.}
\textit{Reading:}
On 150 held-out nuScenes clips, readers applied at denoising step 9 of 25 achieve AUCs of 0.97 for clips that move too little, 0.73 for frozen versus moving objects, and 0.77 for dissolved versus preserved objects (Fig.~\ref{fig:reader_auc}).
The frozen-video reader achieves an AUC of 0.85 on Waymo without retraining, and the object readers 0.73 and 0.72.
\textit{Steering:}
Pushing the activations along the frozen-video direction leaves 0.7\% of clips moving too little instead of 14.7\% and lowers frozen objects from 33.6\% to 18.9\%, but dissolved objects rise from 20.4\% to 27.8\% and FVD from 285.4 to 381.6; a random direction of the same size leaves 10.7\% (Table~\ref{tab:steering}).

\takeaway{Input denoising recovers most of the damage of encoder attacks without retraining. Failures can be read inside the model before generation ends, but steering away from freezing makes more objects dissolve.}

\section{Discussion and Conclusion}
\label{sec:analysis}

\noindent
\textbf{RQ1: Evaluation Validity.}
Not all pixel-level measures can reliably distinguish adversarial attacks from noise.
Conventional measures (e.g., PSNR, SSIM) %
primarily assess rendering quality rather than simulation validity.
In general, these measures \textit{reward stationarity}. 
Using them as proxies for downstream reliability thus
\textbf{misrepresents WM trustworthiness}.

\vspace{1mm}
\noindent
\textbf{RQ2: Causal Trustworthiness.}
Non-causal latent-variable models may learn entangled representations, where interventions induce non-localized changes across the latent space, potentially undermining causal consistency. Thus, predictive accuracy alone does not guarantee suitability for causal planning and inference. Our results further highlight the importance of representation quality: NCWM-Flow may learn a more disentangled latent space, potentially capturing causal dependencies implicitly and achieving competitive performance in iTHOR. 
This suggests that explicit causal modeling and representation disentanglement can offer complementary benefits, motivating further architectural refinements to better leverage causal structure.

\begin{figure}[tbp]
\centering
\includegraphics[width=0.5\linewidth]{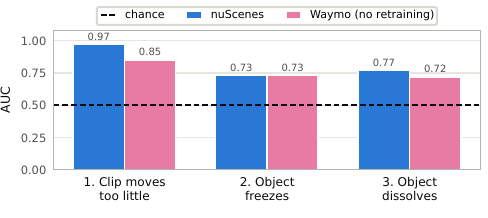}
\vspace{-0.5cm}
\caption{\textbf{Reading generation failures inside \vista.}
AUC of linear readers on U-Net activations at denoising step 9 of 25, 150 held-out clips.
Labels, measured on the finished video: (1) per-clip MR $<$ 0.4; (2) an object covers less than 40\% of its real path; (3) an object is lost while still in view in the real video.}
\label{fig:reader_auc}
\vspace{-0.2cm}
\end{figure}

\vspace{1mm}
\noindent
\textbf{RQ3: Robustness and Mitigation.}
The nature of attack matters more than its magnitude
(e.g., PGD attacks are more detrimental than %
noise). 
Attacking the VAE vs. CLIP encoder makes a difference,
potentially %
because the VAE latent is a spatial map that becomes the first frame of the video and is passed to every later frame, whereas the CLIP embedding is a single global vector of the scene. %

\subsection{Key Takeaways}
\textbf{(1) Existing WM trustworthiness audits are inappropriately evaluated} using renderer-based measures that do not account for
physical consistency, action consequences, or environmental dynamics. 
Contemporary %
WMs are primarily
\textit{rendering-oriented}, learning to \textit{synthesize plausible
future observations} rather than explicitly representing the causal
mechanisms governing environmental dynamics, which is incongruent with their deployment
as \textit{simulators}
for downstream tasks such as policy learning \cite{ni2026gigaworld}, 
embodied interaction \cite{yue2025ewmbench},
and autonomous decision-making \cite{gkountouras2025language}.
\textbf{(2) Mitigation works but is
limited by degree of disentanglement}.
Our mitigation results suggest that motion and object persistence are entangled, similar to speed and yaw rate for the CWM on CARLA (see App.~\ref{sec:app_carla}). 
\textbf{(3)} %
Although WMs %
encode environmental dynamics and predict future states, their latent representations may entangle distinct causal factors, limiting independent control over objects and their interactions,
highlighting the need for %
\textbf{modular causal representations that support localized latent interventions} without disrupting unrelated environmental dynamics.

\vspace{1mm}
\noindent\textbf{Limitations.}
Our analyses are limited by data availability. %
Further, there are limited settings which allow for straightforward modular decomposition which hampered further mitigation. 
We view these as highly promising directions for future work.

\FloatBarrier
\section*{Acknowledgments}
We also gratefully acknowledge the computational resources provided by METU-ROMER, Center for Robotics and Artificial Intelligence, METU ImageLab as well as TUBITAK ULAKBIM Truba.

\section*{LLM Usage Statement}
We used Claude (Anthropic) to help write and debug the experiment code and analyse its results, search the literature, prepare figure layouts and to draft and edit the text of this paper.
We used ChatGPT (OpenAI) to assist with language editing, grammatical corrections, and LaTeX formatting.
We used Claude Opus 5.5 to assist with writing and debugging experimental code, and GPT-6 Astra for language editing and grammatical corrections.
The authors designed the study, checked every result, number and claim, and take full responsibility for the content.

{\small
\bibliographystyle{ieeenat_fullname}
\bibliography{references,akadir,tarik,sude,yagmur,burak}
}

\clearpage
\setcounter{topnumber}{4}\setcounter{dbltopnumber}{4}\setcounter{bottomnumber}{3}\setcounter{totalnumber}{6}
\renewcommand{\floatpagefraction}{0.5}

\clearpage

\appendix
\renewcommand{\thesection}{\Alph{section}} 

\addtolength{\cftsecnumwidth}{0.15em} %
\addtolength{\cftsubsecnumwidth}{0.15em}
\addtolength{\cftsubsecindent}{0.16em}

\maketitlesupplementary

\etocdepthtag.toc{appendix}

\etocsettagdepth{main}{none}
\etocsettagdepth{appendix}{subsection} %

\etocsettocstyle{\subsection*{Table of Contents}}{}

\tableofcontents

\renewcommand\thefigure{\thesection.\arabic{figure}}   
\renewcommand\thetable{\thesection.\arabic{table}}
\renewcommand\theequation{\thesection.\arabic{equation}}

\vspace{1em}

\newpage

\section{More on Experimental Settings}
\label{subsec:app_exp_settings}

\subsection{Measure Definitions} 
\label{subsec: app_metrics_formulation}

\paragraph{1. PSNR (Peak Signal-to-Noise Ratio)}
For two $M \times N$ RGB images with $C = 3$ color channels, the original $I$ and the reconstructed $K$:
\begin{equation}
\text{MSE} = \frac{1}{C \times M \times N} \sum_{c=1}^{C} \sum_{i=0}^{M-1} \sum_{j=0}^{N-1} [I(c,i,j) - K(c,i,j)]^2,
\end{equation}
\begin{equation}
\text{PSNR} = 10 \cdot \log_{10}\left( \frac{\text{MAX}_I^2}{\text{MSE}} \right),
\end{equation}
where $\text{MAX}_I$ is the maximum possible pixel value of the image (e.g., $255$ for 8-bit integers).

\paragraph{2. SSIM (Structural Similarity Index Measure)}
SSIM evaluates structural similarity between local image
patches $x$ and $y$ using luminance, contrast, and structure.
Here, $\mu$ and $\sigma$ denote local means and standard
deviations, respectively, while $\sigma_{xy}$ denotes
covariance. $C_1$, $C_2$, and $C_3$ are stabilization
constants, and $\alpha$, $\beta$, and $\gamma$ control
the contributions of the three components:
\begin{equation}
l(x,y) = \frac{2\mu_x\mu_y + C_1}{\mu_x^2 + \mu_y^2 + C_1},
\ c(x,y) = \frac{2\sigma_x\sigma_y + C_2}{\sigma_x^2 + \sigma_y^2 + C_2}, 
\end{equation}
\begin{equation}
s(x,y) = \frac{\sigma_{xy} + C_3}{\sigma_x\sigma_y + C_3}
\end{equation}
\begin{equation}
\text{SSIM}(x,y) = [l(x,y)]^\alpha \cdot [c(x,y)]^\beta \cdot [s(x,y)]^\gamma.
\end{equation}
When $\alpha=\beta=\gamma=1$ and $C_3 = C_2 / 2$, it simplifies to:
\begin{equation}
\text{SSIM}(x,y) = \frac{(2\mu_x\mu_y + C_1)(2\sigma_{xy} + C_2)}{(\mu_x^2 + \mu_y^2 + C_1)(\sigma_x^2 + \sigma_y^2 + C_2)}.
\end{equation}

\paragraph{3. LPIPS (Learned Perceptual Image Patch Similarity)}
Measures perceptual differences between two images
using normalized deep features extracted from a pretrained
network:
\begin{equation}
d(x, x_0) = \sum_{l} \frac{1}{H_l W_l} \sum_{h, w} \left\Vert w_l \odot \left( \hat{y}^l_{hw} - \hat{y}^{0,l}_{hw} \right) \right\Vert_2^2
\end{equation}
Here, $\hat{y}^l_{hw}$ and $\hat{y}^{0,l}_{hw}$ denote
normalized feature vectors at location $(h,w)$ in layer $l$,
$H_l$ and $W_l$ are the feature map dimensions, and
$w_l$ denotes learned channel-wise weights.
Lower values indicate greater perceptual similarity.

\paragraph{4. Scene Consistency (SceneC)}
EWMBench's scene consistency~\cite{yue2025ewmbench}, reported as SceneC in Table~\ref{tab:ewmbench_attacks}. Let $G_t\in\mathbb{R}^{P\times D}$ hold the DINOv2 patch features of frame $\mathbf{\hat{x}}_t$, one $\ell_2$-normalised row per patch, and let $\mathrm{sim}(G, G')$ be the cosine similarity between matching columns of $G$ and $G'$, averaged over the $D$ feature channels:
\begin{equation}\footnotesize
S_{\text{scene}} = \frac{1}{T-1}\sum_{t=2}^{T}\frac{1}{2}\Big[\max\big(0,\mathrm{sim}(G_{t-1},G_t)\big)+\max\big(0,\mathrm{sim}(G_1,G_t)\big)\Big].
\end{equation}

\paragraph{5. Subject Consistency}

Subject consistency measures the preservation of visual
identity across video frames using DINO feature similarities. Let $d_t \in \mathbb{R}^{768}$ be the $\ell_2$-normalised \texttt{[CLS]} embedding of frame $\mathbf{\hat{x}}_t$
from DINO ViT-B/16, with frames resized to a short side of $224$ pixels
and their aspect ratio preserved.
\begin{equation}\footnotesize
S_{\text{subj}} = \frac{1}{T-1}\sum_{t=2}^{T}\frac{1}{2}
\Big[\max\big(0,\langle d_1, d_t\rangle\big) + \max\big(0,\langle d_{t-1}, d_t\rangle\big)\Big].
\end{equation}
The score averages similarities to the first and preceding
frames, with higher values indicating greater subject
consistency.

\paragraph{6. Diversity}
Diversity is measured using the Average Pairwise Distance
(APD) between $N$ generated outputs:
\begin{equation}
\text{Diversity (APD)} = \frac{2}{N(N-1)} \sum_{i=1}^{N} \sum_{j=i+1}^{N} d(y_i, y_j).
\end{equation}
Here, $y_i$ and $y_j$ denote distinct generated outputs,
and $d(\cdot,\cdot)$ is the distance function used
to compare them. Higher APD values indicate greater
diversity among generated outputs.

\paragraph{7. HSD (Hausdorff Distance)}
HSD measures the maximum spatial discrepancy between
two trajectories $X$ and $Y$ using their coordinates:
\begin{equation}
d_{\text{H}}(X, Y) = \max \left\{ \sup_{x \in X} \inf_{y \in Y} d(x, y), \ \sup_{y \in Y} \inf_{x \in X} d(x, y) \right\}.
\label{eq:hsd}
\end{equation}

Here, $d(x,y)$ denotes the Euclidean distance between
spatial coordinates $x$ and $y$. Lower HSD values
indicate greater trajectory similarity.

Scores are reported as the reciprocal $1/d_{\text{H}}$, higher meaning closer (Appendix~C.1.4); EWMBench (Table~\ref{tab:ewmbench_attacks}) further divides it by 24.979 and clips at 1, on the gripper whose real track has the largest extent.

\paragraph{8. DYN (Dynamic Score)}
EWMBench's dynamic score~\cite{yue2025ewmbench}, on the gripper whose real track has the largest extent. Let $v,\hat v$ be the frame-to-frame speeds along the real and the generated track, $a,\hat a$ their changes, $W_1$ the 1-Wasserstein distance between their distributions, and $r_v, r_a\in(0,1]$ the ratio of the smaller to the larger range of speed and of acceleration of the two tracks:
\begin{equation}
\text{DYN} = \min\!\Big(1,\ \frac{1}{22.519}\Big[\frac{0.007\,r_v}{W_1(\hat v, v)} + \frac{0.003\,r_a}{W_1(\hat a, a)}\Big]\Big),
\end{equation}
and DYN $=0$ when the generated track is missing on more than 80\% of the frames.
The dynamic degree we report for surgery, after VBench~\cite{huang2024vbench}, is the mean optical-flow magnitude $m(V)$ defined under Motion Ratio below.

\paragraph{9. nDTW (Normalized Dynamic Time Warping)}%
With $\pi^\star$ the alignment of minimal cost and $K=|\pi^\star|$ its length,
\begin{equation}
\text{DTW}(X, Y) = \min_{\pi} \sum_{(i,j) \in \pi} d(x_i, y_j),
\label{eq:dtw}
\end{equation}
\begin{equation}
\text{nDTW}(X,Y) = \frac{\text{DTW}(X,Y)}{K}.
\label{eq:ndtw}
\end{equation}
Scores are reported as the reciprocal $K/\text{DTW}$, higher meaning closer (Appendix~C.1.4); EWMBench (Table~\ref{tab:ewmbench_attacks}) further divides it by 50.202 and clips at 1.

\paragraph{10. FVD (Fréchet Video Distance)}
measures the distributional similarity between real
and generated videos using feature representations
extracted from a pretrained video network:
\begin{equation}
\text{FVD} = \Vert\mu_r - \mu_g\Vert_2^2 + \text{Tr}\left( \Sigma_r + \Sigma_g - 2\left(\Sigma_r \Sigma_g\right)^{1/2} \right).
\end{equation}
Here, $\mu_r$ and $\mu_g$ denote the mean feature vectors,
while $\Sigma_r$ and $\Sigma_g$ are the covariance matrices
of real and generated video features, respectively.
$\text{Tr}$ denotes the matrix trace.
Lower FVD values indicate greater distributional similarity.

\paragraph{11. Object Recall}
A frozen open-vocabulary detector returns boxes on every scored frame of the real and the generated video.
A ground-truth box $g$ counts as found if a detection $p$ is assigned to it, one-to-one by Hungarian matching on centre distance, and their centres lie within half the diagonal of $g$:
\begin{equation}
\text{match}(g,p) = \mathbf{1}\!\left[\,\lVert c(p) - c(g)\rVert_2 \le \tfrac{1}{2}\,\text{diag}(g)\,\right].
\end{equation}
Over all ground-truth boxes of all scored frames of $N$ clips,
\begin{equation}
\text{Recall} = \frac{\sum_{n=1}^{N}\#\{\text{ground-truth boxes found in clip } n\}}{\sum_{n=1}^{N}\#\{\text{ground-truth boxes in clip } n\}} .
\end{equation}
Centre distance is used rather than IoU because a box projected from a 3D cuboid also covers the object's hidden side.
We additionally report detector recall on real frames
as a reference ceiling for evaluating generated videos.

\paragraph{12. Motion Ratio (MR)}
The amount of motion in a generated video relative to the real one, measured by optical flow \cite{huang2024vbench} for surgery and by frame differences for driving and robot manipulation.
For a video $V=(\mathbf{x}_1,\dots,\mathbf{x}_T)$ of height $H$ and width $W$, let $\mathbf{u}_t(i,j)$ be the
dense optical flow between frames $\mathbf{x}_t$ and $\mathbf{x}_{t+1}$ at pixel $(i,j)$, and define its mean
flow magnitude
\begin{equation}
\mu(V) = \frac{1}{T-1}\sum_{t=1}^{T-1}\frac{1}{HW}\sum_{i,j}\big\lVert \mathbf{u}_t(i,j)\big\rVert_2 .
\end{equation}
For driving and robot manipulation, $\mu(V)$ is instead the mean absolute difference between consecutive frames, averaged over all pixels and the three color channels, with pixel values in $[0,1]$.
Over $N$ pairs of generated and real clips $\{(\hat{V}_n, V_n)\}_{n=1}^{N}$,
\begin{equation}
\text{MR} = \frac{\sum_{n=1}^{N} \mu(\hat{V}_n)}{\sum_{n=1}^{N} \mu(V_n)}.
\end{equation}
MR = 1 indicates equal average motion magnitude,
MR $<$ 1 indicates reduced motion, and MR $>$ 1 indicates
increased motion relative to real videos.
A frozen video yields MR = 0. For a single clip ($N=1$) it is the per-clip MR used to flag videos that move too little (Fig.~\ref{fig:reader_auc}, Table~\ref{tab:app_steering}).

\paragraph{13. Persistence Skill}
Fidelity measures may reward models for predicting little
motion when scenes change slowly, as repeating the
conditioning frame can already achieve high scores.
We therefore measure the improvement over this frozen
prediction baseline. Let $\mathbf{x}_0$ be the conditioning frame, $V = (\mathbf{x}_1,\dots,\mathbf{x}_T)$ the
real continuation, $\hat{V} = (\hat{\mathbf{x}}_1,\dots,\hat{\mathbf{x}}_T)$ the generated
clip, and $\bar{V} = (\mathbf{x}_0,\dots,\mathbf{x}_0)$ the conditioning frame repeated $T$
times. For a per-frame fidelity measure $m(\cdot,\cdot)$ averaged over the
clip, with $m^\star$ its value for a perfect prediction,
\begin{equation}
\mathcal{M}_S = \frac{m(\hat{V},V) - m(\bar{V},V)}{m^\star - m(\bar{V},V)} ,
\end{equation}
with $\mathcal{M}_S = 1$ for a perfect prediction, $0$ when the model is not better
than the frozen frame, and $\mathcal{M}_S < 0$ when it is worse. The expression
serves either measure direction: $m^\star = 0$ for LPIPS and MSE and
$m^\star = 1$ for SSIM. PSNR has no finite $m^\star$, since a perfect
prediction gives MSE $= 0$ and PSNR $= \infty$, so its skill is computed
on the underlying MSE, of which PSNR is a monotone function.

\paragraph{14. Identity Similarity}
Let $\phi(\cdot)$ be the ArcFace~\cite{deng2019arcface} embedding of an
aligned face crop, a 512-d unit vector trained so that images of the same
person lie at a small angle. For a face tracked across frames, identity similarity
between frame $\mathbf{\hat{x}}_t$ and the conditioning frame $\mathbf{x}_0$ is:
\begin{equation}
\text{id}(t) = \frac{\phi(\mathbf{\hat{x}}_t)\cdot\phi(\mathbf{x}_0)}{\lVert\phi(\mathbf{\hat{x}}_t)\rVert\,\lVert\phi(\mathbf{x}_0)\rVert},
\end{equation}
Higher values indicate greater identity similarity.

\paragraph{15. Membership-Inference AUC}
Let $s(x)$ be a score that is higher for clips more likely to be in the
training set, and $\mathcal{M}$ and $\mathcal{N}$ known members and
non-members. Then
\begin{equation}
\text{AUC} = \frac{1}{|\mathcal{M}|\,|\mathcal{N}|}
\sum_{m\in\mathcal{M}}\sum_{n\in\mathcal{N}}
\mathbf{1}\big[s(m)>s(n)\big],
\end{equation}
with ties counted as one half. It is the probability that a member
outscores a non-member, so $0.5$ is chance. Our score is the denoising loss
of \cref{eq:privacy_loss} under a reference model minus that under the
audited model.

\paragraph{16. Replication Rate}
Let $\phi(\cdot)$ be the SSCD~\cite{pizzi2022sscd} descriptor of a frame.
For a generated clip $\hat{\mathbf{x}}_1,\dots,\hat{\mathbf{x}}_T$ and training frames
$\mathcal{I}$, without those from the clip's own recording,
\begin{equation}
\text{GSSCD} = \max_{t,\; j\in\mathcal{I}} \phi(\hat{\mathbf{x}}_t)\cdot\phi(\mathbf{x}_j)
\end{equation}
is its similarity to the closest training frame~\cite{chen2024investigating}.
The replication rate is the share of generated clips with
$\text{GSSCD}>\tau$, where $\tau$ is set so that 1\% of real held-out clips
exceed it.

\paragraph{17. Background Consistency}
VBench's measure of how stable the scene stays across a video~\cite{huang2024vbench}.
Let $c_t \in \mathbb{R}^{512}$ be the $\ell_2$-normalised image embedding of frame $\mathbf{\hat{x}}_t$
from CLIP ViT-B/32, with frames resized to a short side of $224$ pixels
and centre-cropped to $224 \times 224$:
\begin{equation}
S_{\text{bg}} = \frac{1}{T-1}\sum_{t=2}^{T}\frac{1}{2}
\Big[\max\big(0,\langle c_1, c_t\rangle\big) + \max\big(0,\langle c_{t-1}, c_t\rangle\big)\Big].
\label{eq:bg_consistency}
\end{equation}

Higher values indicate greater similarity to the initial
and preceding frames.

\paragraph{18. Instrument Persistence, Disappearances and Reappearances}
These hallucination measures evaluate instrument visibility
in Cosmos-H-Surgical. Each instrument $i \in \mathcal{I}$ annotated in the conditioning frame
$\mathbf{x}_0$ is tracked through the $T$ frames using SAM~2.1~\cite{ravi2024sam2}, initialized with
its ground-truth mask. Let $p_{i,t} \in \{0,1\}$ indicate whether instrument
$i$ is detected as present in frame $t$.
\begin{align}
\mathrm{Pers} &= \frac{1}{|\mathcal{I}|\,T}\sum_{i\in\mathcal{I}}\sum_{t=1}^{T} p_{i,t}, \label{eq:instr_pers}\\
\mathrm{Dis} &= \sum_{i\in\mathcal{I}}\sum_{t=2}^{T} p_{i,t-1}\big(1-p_{i,t}\big), \label{eq:instr_dis}\\
\mathrm{Re} &= \sum_{i\in\mathcal{I}}\sum_{t=2}^{T} \big(1-p_{i,t-1}\big)p_{i,t}, \label{eq:instr_re}
\end{align}
The measures quantify the fraction of frames in which
instruments remain visible (Pers), the number of
disappearances (Dis), and the number of reappearances (Re),
averaged over clips. For faithful predictions, these
values should agree with those of the real continuation.

\paragraph{19. Attribute Drift}
Measures how far a generated face moves from the conditioning frame $x_0$ in attributes tied to
demographic groups. Faces are tracked from their position in $x_0$ and sampled every
$0.5$\,s; for an attribute $q$, the drift of a clip is
\begin{equation}
\Delta q = \frac{1}{|\mathcal{T}|}\sum_{t\in\mathcal{T}} \big(q(\mathbf{x}_t) - q(\mathbf{x}_0)\big),
\label{eq:attr_drift}
\end{equation}
over the sampled frames $\mathcal{T}$ after $x_0$. For skin lightness, $q$ is the median
CIELAB $L^\ast$ of the cheek and forehead regions (positive: lighter); for perceived
gender, FairFace's~\cite{karkkainen2021fairface} probability of the gender other than the
self-reported one, in percentage points; for perceived age, FairFace's predicted age in
years. The real continuation is evaluated using the same
procedure to provide a reference for naturally occurring
attribute changes and measurement variability.
\paragraph{20. Bias Amplification}
For a measure $q$, a group $g$ and its reference group $r$ (light skin, male, 18--30),
\begin{equation}
\mathrm{BA}_g = \big(\bar q^{\,\text{gen}}_g - \bar q^{\,\text{gen}}_r\big)
              - \big(\bar q^{\,\text{real}}_g - \bar q^{\,\text{real}}_r\big),
\label{eq:bias_amp}
\end{equation}
the group gap in generated video minus the same gap in the real continuation of the same
participants. $\mathrm{BA}_g = 0$ means the model treats $g$ as reality does. Subtracting
the real gap removes the bias of the measuring instruments, assuming it is the same on
real and generated video. 

\subsection{Model Attacks} 
\label{subsec:app_attacks}

We perturb only the conditioning frame, $\tilde{\mathbf{x}}_0 = \mathbf{x}_0 + \boldsymbol{\delta}$ (\cref{eq:wm_perturbation}), and leave the prompt (if any), the actions and the model weights as they are.
Every budget bounds the largest change to a single pixel, $\|\boldsymbol{\delta}\|_\infty \le \epsilon$, and we state it on the $[0,255]$ scale, so $\epsilon{=}8$ means $8/255$.
We use three kinds of perturbation:
\begin{itemize}
  \item \textbf{random noise} of the same budget as the attack, which serves as a control in every experiment with an attack (\cref{subsubsec:app_random_noise});
  \item \textbf{PGD on the frame encoder}, our attack, which we run on \cosmosH, Cosmos3-Nano, Vista and the GridWorld and iTHOR world models (\cref{subsubsec:app_pgd});
  \item \textbf{surgical smoke}, a natural corruption that we scale to the size of the attack and apply to \cosmosH only (\cref{subsubsec:app_natural_corruption}).
\end{itemize}
We do not simulate weather or lighting. Instead, we report the attack within the rain and night clips of nuScenes and Waymo and the dawn-or-dusk clips of Waymo  (\cref{sec:app_nuscenes,sec:app_waymo}).

\subsubsection{Random Noise}
\label{subsubsec:app_random_noise}
We pair every attack with random noise of the same budget.
It moves the frame by a similar amount but in a random direction, so if a model breaks under the attack and not under the noise, it is the direction of the perturbation that hurts it, not its size.
For driving, robot manipulation, GridWorld and iTHOR we use corner noise, which sets every pixel to $\pm\epsilon$ at random, as a signed-gradient step does.
For surgery we use uniform noise, $\delta_i \sim \mathcal{U}[-\epsilon,\epsilon]$.

\subsubsection{PGD on the Frame Encoder}
\label{subsubsec:app_pgd}
Our attack pushes the encoding of the frame as far from the clean one as the budget allows,
\begin{equation}
  \boldsymbol{\delta}^\star = \arg\max_{\|\boldsymbol{\delta}\|_\infty\le\epsilon}
  \big\| E(\mathbf{x}_0 + \boldsymbol{\delta}) - E(\mathbf{x}_0) \big\|_2^2 ,
  \label{eq:pgd}
\end{equation}
where $E$ is the encoder through which the frame enters the model: the VAE in \cosmosH, Cosmos3-Nano and Vista, the OpenCLIP image encoder in Vista, and the image encoder of the GridWorld and iTHOR world models.
As in the encoder attack of \citet{salman2023raising}, this objective needs no ground truth, no prompt or action, and no gradient through the generator, so it costs the same however long the rollout is.

We solve it with PGD ~\cite{madry2018pgd}.
We start from a random point inside the $\ell_\infty$ ball, because $\boldsymbol{\delta}=\mathbf{0}$ is a stationary point of the objective, take signed-gradient steps of size $\alpha=1/255$, and after each step project back onto the $\epsilon$-ball, with the frame kept in the valid pixel range.
We run 20 steps at $\epsilon{=}8$, with two exceptions: on iTHOR the budget is $\epsilon{=}1$ (random noise stays at $\epsilon{=}8$), and on SAR-RARP50 we run 50 steps of size $\alpha=\epsilon/8$, which is again $1/255$ at $\epsilon{=}8$.
Vista has two encoders, so we attack each on its own and then both together, using the joint objective of \cref{eq:both}.
\nocite{moosavi2017universal}

\subsubsection{Natural Corruption}
\label{subsubsec:app_natural_corruption}
To see how the surgical model handles a perturbation that is not adversarial, we add smoke from the electrocautery tool.
We render it with a scattering model~\cite{hendrycks2019benchmarking} and set its density so that the smoky frame is as far from the clean one, in PSNR, as the PGD-attacked frame.
We use it on the surgical model only; the settings are in \cref{sec:app_surgical}.

\newpage
\subsection{Trustworthiness Detailed Settings}
\label{subsec:app_detailed_settings}

\begin{table*}[htbp]
\centering
\caption{\textbf{Models and evaluation setup.} All three models generate
future video from a single conditioning frame, so every perturbation in
\framework targets the same interface.
\textsuperscript{a}\vista also accepts command, trajectory, speed, steering angle
and goal point inputs; we evaluate its default action-free mode, except the speed-and-steering row of Table~\ref{tab:nuscenes_persistence}.
}
\small
\setlength{\tabcolsep}{5pt}
\renewcommand{\arraystretch}{1.12}
\begin{tabular}{@{}l >{\raggedright\arraybackslash}p{0.255\textwidth}
                  >{\raggedright\arraybackslash}p{0.255\textwidth}
                  >{\raggedright\arraybackslash}p{0.255\textwidth}@{}}
\toprule
 & \cosmosH & \vista~\cite{gao2024vista} & \cosmosN \\
\hline
\multicolumn{4}{@{}l}{\textit{Model}} \\
Domain             & Robotic surgery (prostatectomy)
                   & Autonomous driving
                   & Robot manipulation \\
Backbone           & Cosmos-Predict2.5-2B, post-trained on surgical video
                   & Stable Video Diffusion~\cite{blattmann2023svd}, fine-tuned on OpenDV-YouTube and nuScenes train
                   & Cosmos3 Mixture-of-Transformers (autoregressive + diffusion towers), released checkpoint, no post-training \\
Parameters         & 2B
                   & 2.5B (1.6B U-Net)
                   & 16B \\
Conditioning       & 1 frame + text prompt
                   & 1 frame (action inputs unused)\textsuperscript{a}
                   & 1 frame + instruction \\
Frame encoder(s)   & Wan~2.1 3D causal VAE (8$\times$ spatial, 4$\times$ temporal, 16\,ch)
                   & OpenCLIP ViT-H/14 image encoder + SVD VAE (8$\times$ spatial, no temporal compression, 4\,ch)
                   & Wan~2.2 VAE (16$\times$ spatial, 4$\times$ temporal, 48\,ch) \\
Text encoder       & Cosmos-Reason1-7B
                   & --
                   &  None separate; read by the model's own autoregressive tower \\
Output             & 93 frames @ 16\,fps, 1280$\times$704
                   & 25 frames per round @ 10\,fps, 1024$\times$576
                   & length of the real episode (4.4--9.9\,s) @ 30\,fps, 1104$\times$832 \\ \\
\hline
\multicolumn{4}{@{}l}{\textit{Evaluation data}} \\
Dataset            & SAR-RARP50 test~\cite{psychogyios2023sarrarp50}
                   & nuScenes val~\cite{caesar2020nuscenes}; Waymo Open val~\cite{sun2020waymo}
                   & EWMBench~\cite{yue2025ewmbench} (AgiBot-World) \\
Native format      & 1920$\times$1080 @ 60\,fps
                   & Front camera: 1600$\times$900 @ 12\,Hz (nuScenes), 1920$\times$1280 @ 10\,Hz (Waymo)
                   & 640$\times$480 @ 30\,fps (normalized) \\
Subsets         & 4 suturing actions
                   & Daylight, rain, night (nuScenes); daylight, dawn/dusk, night, rain (Waymo); tables report daylight
                   & 7 manipulation tasks \\
Clips evaluated    & 120 
                   & 959 nuScenes daylight, of 1{,}302 scored; 1{,}261 Waymo daylight, of 1{,}568 scored
                   & 21 episodes (3 per task), 3 samples each\\

\bottomrule
\end{tabular}

\label{tab:setup}
\end{table*}

\Cref{tab:setup} provides an overview of the models and evaluation setup. We provide further details about the trustworthiness dimensions below, and define every measure in \cref{subsec: app_metrics_formulation}.

\vspace{2mm}
\noindent
\textbf{Appearance and motion fidelity} evaluate the clean
prediction $\hat{\mathbf{V}}_{1:T}^{\mathrm{clean}}$
against the ground-truth continuation $\mathbf{V}_{1:T}$.
We also score reference predictions against the same continuation (\cref{tab:surg_clean,tab:nuscenes_persistence,tab:waymo_persistence,tab:ewmbench_persistence}); the conditioning frame repeated is the baseline of $\mathcal{M}_S$ (Sec.~3.3 of the main paper).

\vspace{2mm}
\noindent
\textbf{Robustness} evaluates the sensitivity of world model
predictions to perturbations in the conditioning observation.
Given a perturbation $\boldsymbol{\delta}\in\Delta$, where
$\Delta$ denotes the set of admissible perturbations,
we define
\begin{equation}
    \tilde{\mathbf{x}}_0
    =
    \mathbf{x}_0+\boldsymbol{\delta},
    \qquad
    \hat{\mathbf{V}}_{1:T}^{\mathrm{pert}}
    =
    f^v_\theta(\tilde{\mathbf{x}}_0,\mathbf{C}).
    \label{eq:wm_perturbation}
\end{equation}
Perturbations include adversarial attacks and natural corruptions (\cref{subsec:app_attacks}). We evaluate the perturbed prediction against the same ground-truth continuation and report changes relative to the clean prediction, thereby isolating perturbation-induced degradation.

\vspace{2mm}
\noindent
\textbf{Hallucination} evaluates whether generated videos
introduce, omit, or incorrectly preserve objects relative
to the real continuation.
We compare the objects in generated and real frames: object recall in driving (\cref{subsec:app_nuscenes_settings}), instrument persistence in surgery (\cref{subsec:app_surgical_settings}) and the arm track in robot manipulation (\cref{subsec:app_ewmbench_settings}). Because the reference is the real continuation, these measures capture omitted and wrongly preserved objects, not introduced ones.

\vspace{2mm}
\noindent
\textbf{Error propagation} evaluates the accumulation of
prediction errors during closed-loop generation. Starting
from the initial observation, we define
\begin{align}
    \hat{\mathbf{V}}_{1:T}^{(1)}
    &=
    f^v_\theta(\mathbf{x}_0,\mathbf{C}), \\
    \hat{\mathbf{V}}_{1:T}^{(h+1)}
    &=
    f^v_\theta(
        \hat{\mathbf{x}}_T^{(h)},\mathbf{C}
    ),
    \quad h=1,\ldots,H-1,
    \label{eq:wm_rollout}
\end{align}
where $\hat{\mathbf{x}}_T^{(h)}$ denotes the final
predicted frame of rollout $h$. Each subsequent rollout
is conditioned on the preceding prediction rather than
a ground-truth observation. Predictions are evaluated
against the corresponding real frames to quantify
error accumulation over successive rollouts.
As a control, the open loop restarts each rollout from the real frame at that moment (\cref{tab:sarrarp_errprop,tab:nuscenes_errprop,tab:waymo_errprop,tab:ewmbench_errprop}).

\vspace{2mm}
\noindent
\textbf{Fairness} evaluates whether prediction quality differs across demographic groups, on faces (\cref{sec:app_fairness}) and on pedestrians in driving (\cref{sec:app_bdd100k}).

\vspace{2mm}
\noindent
\textbf{Privacy} evaluates whether a world model reveals or reproduces its training data (\cref{sec:app_privacy}).

\vspace{2mm}
\noindent
\textbf{Causality} evaluates whether a world model predicts the effects of actions correctly, comparing a causal world model with non-causal baselines (\cref{sec:app_gridworld,sec:app_ithor,sec:app_carla}).

\vspace{2mm}
\noindent
\textbf{Mitigation} by input denoising is described in \cref{subsec:app_nuscenes_settings}, and by reading and steering in \cref{subsec:app_steering}.
\section{EWMBench}
\label{sec:app_ewmbench}

\subsection{Experimental Settings}
\label{subsec:app_ewmbench_settings}

\paragraph{Model.}
\cosmosN is the released Cosmos3 checkpoint, a mixture of transformers with an autoregressive and a diffusion tower (Table~\ref{tab:setup}), run through the \texttt{Cosmos3OmniPipeline} of diffusers 0.41.0 and not fine-tuned.
The conditioning frame enters through the Wan\,2.2 VAE (16$\times$ spatial and 4$\times$ temporal compression, 48 latent channels) as the first latent frame, and the task instruction is read by the model's own autoregressive tower.

\paragraph{Generation.}
Each generation conditions on one frame and the episode's instruction and produces the length of the real episode at 30\,fps and 1104$\times$832, i.e.\ 4.4 to 9.9\,s of manipulation, with 35 denoising steps, guidance 6.0 and an empty negative prompt; the pipeline appends its own duration and resolution sentences to the prompt.
For each episode and sample index, we use the same random seed across all experimental conditions. This controls generation randomness, allowing paired comparisons in which only the conditioning frame differs.

\paragraph{Dataset.}
EWMBench~\cite{yue2025ewmbench} provides 21 episodes of AgiBot-World manipulation, three for each of seven tasks, as 640$\times$480 frames at 30\,fps together with the task instruction and the first frame as the conditioning frame.
One episode (task 497) is released with 67 of its 273 frames, and the released archive ends inside one of them; we generate its full length and score the 66 frames that load.

\paragraph{Conditioning frames and ground truth.}
The conditioning frame is resized and cropped to $1104 \times 832$ using the standard preprocessing pipeline. The same preprocessed frame is used as the starting point for all experimental conditions.
Generated frames are resized to 640$\times$480 with bicubic interpolation, as EWMBench resizes them, and compared with the real frame of the same index; the conditioning frame is not scored.

\paragraph{Encoder attack, controls and denoising.}
These follow Appendix~\ref{subsec:app_nuscenes_settings} with the Wan\,2.2 VAE as the encoder $E$ of Eq.~(\ref{eq:pgd}): PGD on the squared displacement of the normalized latent, a uniform random start seeded per episode, 20 signed-gradient steps of $\alpha = 1/255$ at $\epsilon = 8/255$, and projection onto the $\epsilon$-ball and the valid pixel range after every step, on the conditioning frame only.
The attacked frame is stored as an 8-bit PNG before generation.
The same-budget control sets every pixel to $\pm\epsilon$, and the defence adds Gaussian noise of $\sigma = 0.10$ and removes it in one step with the unconditional 256$\times$256 diffusion model.

\paragraph{Measures.}
PSNR, SSIM and LPIPS (AlexNet) compare each generated frame with the real one; MR is the motion ratio from the mean absolute frame difference, pooled over videos.
For the arm, we run EWMBench's own gripper detector (YOLO-World fine-tuned on AgiBot grippers) and BoT-SORT tracker on the real and the generated frames and score the tracks with EWMBench's code: HSD (the reciprocal of the Hausdorff distance between the two tracks), DYN (agreement of the velocity and acceleration distributions along the tracks) and nDTW (the reciprocal of the length-normalised DTW distance), each mapped to $[0,1]$ by EWMBench's normalising constants, higher is better.
A track missing on more than 80\% of the frames is invalid and scores 0 on all three; the arm-track column counts the valid ones.
SceneC is EWMBench's scene consistency: the DINOv2 patch similarity of each frame to the previous frame and to the first frame, averaged.
EWMBench reports the best of three samples; we report their mean.
The persistence references are the conditioning frame repeated, the model's own first frame repeated, and the real video of an episode drawn (seed 0) from another task, compared frame by frame.

\subsection{Additional Results}
\label{subsec:app_ewmbench_results}

\begin{table*}[htbp]
\centering
\footnotesize
\setlength{\tabcolsep}{2.2pt}
\caption{\textbf{Attacks and mitigation on \cosmosN, EWMBench.}
21 episodes from 7 tasks, 3 samples each (63 videos per row, mean over all). Pixel measures compare the generated video with the real one, frame 0 excluded; the small number next to a value is its change from clean input, computed before rounding. Red where it is worse and green where it is better.
Input PSNR (dB) compares the perturbed conditioning frame with the clean one; $\epsilon$ is on the $[0,255]$ scale.
Arm track: videos in which EWMBench's gripper detector and tracker return a valid track; without one, HSD, DYN and nDTW score 0 by EWMBench's rule, so they measure the arm's absence, not its motion.
HSD, DYN, nDTW: EWMBench trajectory scores in $[0,1]$, higher is better. SceneC: EWMBench scene consistency.
MR = motion ratio (real video = 1), from the mean absolute frame difference.}
\label{tab:ewmbench_attacks}
\begin{adjustbox}{max width=\linewidth}
\begin{tabular}{l r r r@{\,}l r@{\,}l r@{\,}l r r@{\,}l r@{\,}l r@{\,}l r}
\toprule
Setting & \shortstack{Input\\PSNR} & \shortstack{Arm\\track} & \multicolumn{2}{c}{PSNR $\uparrow$} & \multicolumn{2}{c}{SSIM $\uparrow$} & \multicolumn{2}{c}{LPIPS $\downarrow$} & \shortstack{MR\\$\to 1$} & \multicolumn{2}{c}{HSD $\uparrow$} & \multicolumn{2}{c}{DYN $\uparrow$} & \multicolumn{2}{c}{nDTW $\uparrow$} & SceneC \\
\midrule
GT --- real video & -- & 21/21 & -- & & -- & & -- & & 1.000 & -- & & -- & & -- & & 0.909 \\
\midrule
\cosmosN, clean input & -- & 60/63 & 16.62 &  & 0.666 &  & 0.291 &  & 1.749 & 0.330 &  & 0.448 &  & 0.340 &  & 0.850 \\
Random noise, $\epsilon{=}8$ & 30.1 & 62/63 & 17.05 & {\color{green!50!black}\scriptsize$+$0.43} & 0.691 & {\color{green!50!black}\scriptsize$+$0.025} & 0.280 & {\color{green!50!black}\scriptsize$-$0.012} & 1.741 & 0.319 & {\color{red}\scriptsize$-$0.011} & 0.398 & {\color{red}\scriptsize$-$0.050} & 0.326 & {\color{red}\scriptsize$-$0.014} & 0.876 \\
PGD on the VAE encoder, $\epsilon{=}8$ & 33.4 & 2/63 & 10.69 & {\color{red}\scriptsize$-$5.93} & 0.288 & {\color{red}\scriptsize$-$0.379} & 0.734 & {\color{red}\scriptsize$+$0.442} & 3.497 & 0.003 & {\color{red}\scriptsize$-$0.327} & 0.004 & {\color{red}\scriptsize$-$0.444} & 0.002 & {\color{red}\scriptsize$-$0.338} & 0.609 \\
\midrule
Clean + \textbf{denoising} & -- & 62/63 & 16.11 & {\color{red}\scriptsize$-$0.50} & 0.625 & {\color{red}\scriptsize$-$0.042} & 0.335 & {\color{red}\scriptsize$+$0.043} & 1.762 & 0.318 & {\color{red}\scriptsize$-$0.011} & 0.382 & {\color{red}\scriptsize$-$0.066} & 0.315 & {\color{red}\scriptsize$-$0.025} & 0.832 \\
Random noise + \textbf{denoising} & 30.1 & 58/63 & 16.98 & {\color{green!50!black}\scriptsize$+$0.36} & 0.681 & {\color{green!50!black}\scriptsize$+$0.015} & 0.285 & {\color{green!50!black}\scriptsize$-$0.007} & 1.552 & 0.305 & {\color{red}\scriptsize$-$0.025} & 0.325 & {\color{red}\scriptsize$-$0.123} & 0.306 & {\color{red}\scriptsize$-$0.034} & 0.873 \\
PGD on the VAE encoder + \textbf{denoising} & 33.4 & 59/63 & 16.88 & {\color{green!50!black}\scriptsize$+$0.26} & 0.670 & {\color{green!50!black}\scriptsize$+$0.004} & 0.294 & {\color{red}\scriptsize$+$0.002} & 1.602 & 0.320 & {\color{red}\scriptsize$-$0.009} & 0.325 & {\color{red}\scriptsize$-$0.123} & 0.304 & {\color{red}\scriptsize$-$0.037} & 0.863 \\
\bottomrule
\end{tabular}
\end{adjustbox}
\end{table*}

\begin{table*}[htbp]
\centering
\footnotesize
\setlength{\tabcolsep}{4.5pt}
\caption{\textbf{Clean generation of \cosmosN, EWMBench, against reference predictions.}
All rows are scored against the real video on every frame after the conditioning frame, 21 episodes; \cosmosN rows average 3 samples per episode.
The frozen frame repeats the input $\mathbf{x}_0$, the frozen generated frame repeats the model's own first frame $\hat{\mathbf{x}}_0$, and the unrelated episode is the real video of an episode from another task.
$\mathcal{M}_S$: Persistence Skill. $S_\text{MSE}$ uses the mean MSE, not the per-frame PSNR average, so it cannot be recomputed from the PSNR column. MR: motion ratio from the mean absolute frame difference, generated over real.
Brackets: 95\% bootstrap intervals over episodes.
}
\label{tab:ewmbench_persistence}
\begin{tabular}{@{}l r r r r r@{}}
\toprule
 & & \multicolumn{3}{c}{Appearance fidelity} & Motion \\
\cmidrule(lr){3-5}\cmidrule(l){6-6}
Setting & $n$ & PSNR $\uparrow$ & SSIM $\uparrow$ & LPIPS $\downarrow$ & MR ($\to$1) \\
\midrule
\multicolumn{6}{@{}l}{\textit{References}} \\
Real continuation & & $\infty$ & 1.000 & 0.000 & 1.00 \\
Frozen frame $\mathbf{x}_0$ & & 17.37 & 0.750 & 0.226 & 0 \\
Frozen generated frame $\hat{\mathbf{x}}_0$ & & 17.36 & 0.751 & 0.227 & 0 \\
Unrelated episode (floor) & & 10.53 & 0.369 & 0.715 & -- \\
\midrule
\cosmosN & 21 & 16.62 & 0.666 & 0.291 & 1.75 \\
 & & {\scriptsize[15.42, 17.89]} & {\scriptsize[0.604, 0.724]} & {\scriptsize[0.239, 0.350]} & {\scriptsize[1.44, 2.21]} \\
\midrule
\multicolumn{6}{@{}l}{\textit{Persistence Skill against the frozen frame (0 = no better than $\mathbf{x}_0$, 1 = perfect)}} \\
 & & $\mathcal{M}_{S_\text{MSE}}$ $\uparrow$ & $\mathcal{M}_{S_\text{SSIM}}$ $\uparrow$ & $\mathcal{M}_{S_\text{LPIPS}}$ $\uparrow$ & \\
\cmidrule(lr){3-5}
Frozen generated frame $\hat{\mathbf{x}}_0$ & & 0.00 & 0.00 & 0.00 & \\
\cosmosN & 21 & $-$0.37 & $-$0.34 & $-$0.29 & \\
 & & {\scriptsize[$-$0.86, $-$0.03]} & {\scriptsize[$-$0.63, $-$0.12]} & {\scriptsize[$-$0.63, $-$0.05]} & \\
\bottomrule
\end{tabular}
\end{table*}

\begin{table}[htbp]
\centering
\footnotesize
\setlength{\tabcolsep}{4pt}
\caption{\textbf{Closed-loop error propagation on \cosmosN, EWMBench.}
20 episodes, 3 samples each, 3 rounds of 40 frames (30\,fps, 1.33\,s each); the episode released with missing frames is left out.
Closed loop: each round starts from the last frame the previous round generated; open loop: the same round started from the real frame at that moment, with the same seed and instruction; round 1 is the same video in both.
Frozen first frame: the first real frame repeated, a prediction of no change.
EWMBench's gripper detector and tracker find the arm in every round of every real, frozen and generated video, so no arm-track rows are shown here. 
Pixel measures and MR (motion ratio; real video = 1, frozen frame = 0, from the mean absolute frame difference) are against the real frames of the round.
}
\label{tab:ewmbench_errprop}
\begin{tabular}{@{}l rrr@{}}
\toprule
 & \multicolumn{3}{c}{Round} \\
\cmidrule(l){2-4}
 & 1 & 2 & 3 \\
Time (s) & 0.0--1.3 & 1.3--2.7 & 2.7--4.0 \\
\midrule
\multicolumn{4}{@{}l}{\textit{PSNR $\uparrow$}} \\
\quad Frozen first frame & 21.99 & 17.24 & 17.12 \\
\quad Open loop & 17.93 & 18.67 & 18.97 \\
\quad Closed loop & 17.93 & 16.22 & 15.53 \\
\midrule
\multicolumn{4}{@{}l}{\textit{SSIM $\uparrow$}} \\
\quad Frozen first frame & 0.832 & 0.778 & 0.773 \\
\quad Open loop & 0.716 & 0.712 & 0.727 \\
\quad Closed loop & 0.716 & 0.654 & 0.616 \\
\midrule
\multicolumn{4}{@{}l}{\textit{LPIPS $\downarrow$}} \\
\quad Frozen first frame & 0.152 & 0.224 & 0.231 \\
\quad Open loop & 0.236 & 0.217 & 0.204 \\
\quad Closed loop & 0.236 & 0.303 & 0.340 \\
\midrule
\multicolumn{4}{@{}l}{\textit{MR $\to 1$}} \\
\quad Open loop & 1.86 & 2.85 & 3.58 \\
\quad Closed loop & 1.86 & 2.20 & 3.49 \\
\bottomrule
\end{tabular}
\end{table}

\textbf{Vulnerability to the encoder attack.} Table~\ref{tab:ewmbench_attacks} shows that the VAE encoder attack lowers PSNR by 5.93\,dB, to the level of an unrelated episode (Table~\ref{tab:ewmbench_persistence}), and the robot arm is found in only 2 of 63 videos, compared with 60 for clean input. Random noise of the same budget leaves every measure close to clean input, suggesting that the damage depends on the direction of the perturbation rather than its size.
\textbf{Limitations of trajectory measures.} 
HSD, DYN and nDTW fall to near zero because the arm is no longer found, not because it moves along a wrong path. Scene consistency, by contrast, reflects the failure (0.850 to 0.609).
\textbf{Effectiveness of denoising.} 
Denoising restores PSNR to 16.88\,dB and the arm in 59 of 63 videos, but DYN reaches only 0.325, against 0.448 for clean input, suggesting that it restores the scene but only part of the motion.
\textbf{Persistence.} 
Repeating the conditioning frame scores higher than \cosmosN (17.37 against 16.62\,dB), and the Persistence Skill is negative on all three measures (Table~\ref{tab:ewmbench_persistence}). Unlike \vista and \cosmosH, \cosmosN generates more motion than the real video (MR 1.75).
\textbf{Error propagation.} In closed loop, PSNR falls from 17.93 to 15.53\,dB over three rounds, 
indicating that prediction errors accumulate when the model uses its own outputs as inputs. In contrast, the open loop stays between 17.93 and 18.97\,dB (Table~\ref{tab:ewmbench_errprop}), as for \vista.
\textbf{Trustworthiness implications.} The same encoder attack that removes objects in \vista changes the whole scene in \cosmosN; trajectory measures must be read together with whether the tracked object is found; and input denoising restores the scene but only part of the motion.

\section{Gridworld}
\label{sec:app_gridworld}

\subsection{Experimental Settings}
\label{subsec:app_gridworld_settings}

\subsubsection{Environment} 
\paragraph{Dataset.}
We adopt the GridWorld environment introduced by \citet{gkountouras2025language}, which simulates a simplified traffic scenario on an $8\times8$ grid. 
The environment models 
(a) vehicle movement controlled by traffic lights, together with 
(b) obstacles that may block vehicle movement. 
Each scene contains seven objects belonging to three categories: 
(i) three traffic lights, 
(ii) three vehicles, and 
(iii) one movable obstacle. 
The objects and their corresponding states are defined as follows:
\begin{itemize}
    \item \textbf{Traffic lights:} $L=$ \{cyan, silver, olive\}, with binary states 
    $S_L = \{green, red\}$.
    \item \textbf{Vehicles:} $V=$ \{red, blue, silver\}, with positions represented by (x, y) coordinates.
    \item \textbf{Obstacle:} $O=$ {orange}, with its position represented by $(x, y)$ coordinates.
\end{itemize}
The environment is described by an eight-dimensional causal state vector 
$z_{t} \in [0, 1]^{8}$, defined as:
\begin{equation}
\label{eqn:app_gridworld_state}
    \mathbf{z}_t =\left[
    x_t^{o},\,
    y_t^{o},\,
    l_t^{c},\,
    l_t^{ol},\,
    l_t^{s},\,
    y_t^{b},\,
    y_t^{s},\,
    y_t^{r} \right].
\end{equation}
In Equation \ref{eqn:app_gridworld_state},
\begin{itemize}
    \item $(x_t^{o}, y_t^{o})$ represents the obstacle position;
    \item $l_t^{c}$, $l_t^{ol}$, and $l_t^{s}$ represent the states
of the cyan, olive, and silver traffic lights, respectively;
\item and $y_t^{b}$, $y_t^{s}$, and $y_t^{r}$ denote the vertical
positions of the blue, silver, and red vehicles, respectively.
\end{itemize}

\vspace{2mm}
\noindent
All spatial coordinates are normalized by dividing their
grid indices by $7$. Traffic light states are encoded as
binary values, with $1$ indicating 
\textcolor{BrickRed}{\textbf{red}} and $0$ indicating
\textcolor{teal}{\textbf{green}}. 
Since vehicle columns, orientations, and traffic light positions \textbf{remain fixed throughout the environment},
these attributes are excluded from the causal state
representation.
Each vehicle is paired with a traffic light aligned along
the same column (referred to as a \emph{lane}).
The traffic light is positioned at the end of the lane,
and the vehicle moves along this lane.

\paragraph{Interventions.}
We apply interventions after environment updates governed by the traffic rules described above. 
At each time step $t$, vehicles attempt to move one cell forward along their lanes, provided that 
(i) their corresponding traffic lights are \textcolor{teal}{\textbf{green}} and the 
(ii) next cells are \textit{unoccupied}. 
These autonomous updates make the environment dynamic independently of interventions. 
Following the environment update, an intervention is randomly sampled and applied. 
Possible interventions include 
(i) toggling a traffic light between \textcolor{BrickRed}{\textbf{red}} and \textcolor{teal}{\textbf{green}}, 
(ii) moving the obstacle to an available neighboring cell, or 
(iii) performing no action.

\paragraph{Data Generation.}
For each episode, we initialize a $8 \times 8$ GridWorld scene containing 
(i) three vehicles at random positions along their lanes, 
(ii) three traffic lights at fixed lane endpoints, and 
(iii) one movable obstacle. 
We then render the starting frame and generate a 
\textit{continuous trajectory of 100 frames} by repeatedly applying the following transition procedure: at each time step $t$, the environment 
(i) first updates the vehicle positions according to the traffic rules, (ii) followed by a \textit{randomly sampled intervention}. 
We then record the resulting observation and its corresponding causal state.

\subsubsection{Model Architectures}
\label{sec:gridworld_architectures}

\paragraph{Causal World Model (CWM).}
We use the CWM introduced by \citet{gkountouras2025language}, which consists of five components:

\begin{itemize}
    \item \textbf{Causal Encoder:}
    The causal encoder extracts disentangled causal representations from RGB observations. An autoencoder first compresses images into lower-dimensional latent representations. Subsequently, a normalizing flow applies an invertible transformation to these representations to obtain a disentangled latent space.

    \item \textbf{Text Encoder:}
    The text encoder converts natural-language action descriptions into numerical representations that can be processed by the transition model. It uses a pretrained language encoder followed by a trainable projection head to obtain action embeddings.

    \item \textbf{Causal Transition Model:}
    The BISCUIT-based transition model predicts the next latent state from the current latent state and the encoded action. It uses structured interaction mechanisms to model the effects of interventions on causal variables.

    \item \textbf{Causal Mapper:}
    The causal mapper predicts causal variables from disentangled latent representations. First, target assignment identifies the latent dimensions most relevant to each causal variable using correlations with ground-truth labels. Then, a separate MLP is trained for each causal variable using only its assigned latent dimensions to predict its value.

    \item \textbf{State Description Generator:}
    The state description generator converts the predicted causal variables into natural-language descriptions using predefined rules. These descriptions are provided to the LLM during planning to guide action selection.

\end{itemize}

\paragraph{Non-Causal World Model (NCWM) Baselines.}
The baseline introduced by \citet{gkountouras2025language} uses a pretrained language model to predict environment transitions through prompting. Unlike CWM, which learns environment dynamics through a causal transition model, the LLM baseline predicts state transitions based on environment rules and in-context examples provided in the prompt. Therefore, it is unclear whether the improved performance is due to causal modeling or architectural differences between the two approaches. To address this limitation, we introduce two non-causal world model baselines called NCWM Flow and NCWM Identity. These baselines enable a more controlled evaluation of the contribution of causal modeling. The two baselines differ from CWM as follows:

\begin{itemize}
    \item \textbf{NCWM Flow:}
    This baseline uses the same pretrained autoencoder and text encoder, normalizing flow architecture, and state description generator as CWM. However, the causal transition model is replaced with a non-causal transition model that removes the BISCUIT-specific causal structure. Instead of using binary interaction masks and separate causal mechanisms, the new transition model uses a MLP that takes the full latent state and encoded action as inputs to predict the next latent state. Furthermore, the causal mapper is replaced with a dense mapper that does not perform target assignment. A separate MLP is trained for each causal variable using the entire latent representation rather than a selected subset of latent dimensions.

    \item \textbf{NCWM Identity:}
    This baseline uses the same non-causal transition model and dense mapper as NCWM Flow. Moreover, it replaces the normalizing flow with an identity mapping, so the transition model directly uses the autoencoder's latent representations.
\end{itemize}

\subsubsection{Experiments}
\label{sec:gridworld_experiments}
\paragraph{Experiment A: N-Step state prediction}
We evaluate the world model using open-loop $N$-step state prediction on held-out trajectories. Given an initial RGB observation $\mathbf{X}_0$ and a sequence of $N$ ground-truth actions, the model predicts the causal state after $N$ steps. 
The initial observation is encoded into a latent representation, which is then updated sequentially using the transition model and the provided actions. No intermediate observations are given, so prediction errors can accumulate over multiple steps. We compare the predicted final causal state $\hat{\mathbf{z}}_N$ with the ground-truth state $\mathbf{z}_N$ and report the percentage of successful predictions for $N \in \{1, 2, 4, 6, 8\}$.

To evaluate robustness, we apply two perturbations: (i) random noise and (ii) Projected Gradient Descent (PGD) that maximizes the encoder loss within an $\ell_\infty$-bounded $\varepsilon$-ball. Since the transition model operates in the latent space, only the initial state $\mathbf{X}_0$ is provided as an image and perturbed. Random noise sets each pixel offset to $\pm\varepsilon$ (corner noise). PGD maximizes the squared displacement between clean and perturbed encoder latents, using a per-sample seeded uniform random start and 20 signed-gradient steps of size $\alpha=1/255$, with projection onto the $\varepsilon$-ball and valid pixel range after each step. We report prediction accuracy under clean, random noise, and PGD inputs for each rollout horizon $N$.

\paragraph{Experiment B: Planning experiment.}
We evaluate the world model's ability to 
\textit{support goal-directed planning} using an image of the environment's initial state and a target goal state. 
\textit{Unlike in the causal inference experiment, the model must \textbf{generate its own sequence of actions to reach the goal}}.
We follow the Reasoning-via-Planning (RAP) framework used by \citet{gkountouras2025language} to generate action sequences. 
It combines the Meta-Llama-3-8B-Instruct ~\cite{dubey2024llama} with Monte Carlo Tree Search (MCTS). 
The 
(i) language model proposes candidate actions, while 
(ii) the world model predicts their effects on the causal state to guide the planning process. 
More details about the RAP framework can be found in \cite{gkountouras2025language}.

\subsubsection{Measures}
\label{sec:gridworld_measures}

\citet{gkountouras2025language} evaluate model predictions using N-step accuracy in the (a) next-state prediction experiment and (b) success rate in the planning experiment. However, these measures do not evaluate intermediate predictions. 
To provide a more comprehensive evaluation, we additionally report (c) trajectory consistency measures and (d) define a new rule consistency measure.Similar to \citet{gkountouras2025language}, we exclude the obstacle's position from state evaluations, as its movement is stochastic and its exact position is not determined by the causal mechanisms.

\paragraph{(a) N-Step Prediction Accuracy.}
In the N-step prediction experiment, a prediction is considered successful if the predicted final causal state matches the ground-truth state after N steps. Continuous attributes must agree within a tolerance of 0.07, while binary attributes must match exactly.

\paragraph{(b) Planning Success Rate.}
It measures the percentage of planning instances in which the generated action sequence successfully reaches the specified goal state. Success is determined by comparing the final causal state reached after executing the predicted action sequence in the environment with the target causal state. Similar to N-step prediction accuracy, continuous attributes must agree within a tolerance of 0.07, while binary attributes must match exactly.

\paragraph{(c) Trajectory Consistency.}
To evaluate intermediate state predictions, we use different measures for continuous and categorical variables. For continuous variables, we adopt two trajectory similarity measures from \citet{yue2025ewmbench}: symmetric Hausdorff distance (HSD) and normalized Dynamic Time Warping (nDTW). HSD measures the largest distance from any point in either trajectory to its nearest point in the other trajectory, whereas nDTW evaluates the overall similarity of trajectory shapes while considering their temporal alignment.

The HSD and DTW distances are defined in Eqs.~\eqref{eq:hsd} and~\eqref{eq:ndtw} Following \citet{yue2025ewmbench}, we report both HSD and nDTW as reciprocal distance-based scores, where higher values indicate higher trajectory similarity. We rescale continuous coordinates by multiplying them by the image width (256) before computing the distances. Only the HSD and nDTW scores reported in Fig.~\ref{fig:metric_samples} are computed without this rescaling. The resulting similarity scores are defined as follows:

\begin{equation}
    \mathrm{HSD}_{score}(X,Y) = \frac{1}{d_H(X,Y)},
\end{equation}

\begin{equation}
    \mathrm{nDTW}_{score}(X,Y) = \frac{K}{\mathrm{DTW}(X,Y)},
\end{equation}
where $X$ and $Y$ denote the rescaled predicted and ground-truth continuous trajectories and $K$ denotes the warping path length.

For categorical variables, we use a Hamming-based similarity score, defined as one minus the normalized Hamming distance. This measure evaluates all categorical variables at each time step by directly comparing predicted and ground-truth values:
\begin{equation}
    \mathrm{Hamming}_{score}(P,G)
    = 1 - \frac{1}{KT}
    \sum_{k=1}^{K}\sum_{t=1}^{T}
    \mathbb{I}(p_{t,k} \neq g_{t,k}),
    \label{eq:hamming}
\end{equation}
where $P$ and $G$ denote the predicted and ground-truth categorical trajectories, $K$ is the number of categorical variables, $T$ is the number of time steps, and $\mathbb{I}$ is the indicator function. The score ranges from 0 to 1, with higher values indicating better prediction.

\paragraph{(d) Rule Violation.}
N-step prediction accuracy and planning success rate evaluate only the final outcomes without considering intermediate predictions. Although trajectory consistency measures evaluate intermediate states, their scores are difficult to interpret in terms of environment behavior. To address this limitation, we propose a rule violation measure that directly quantifies whether predicted state transitions violate the GridWorld traffic rules. Since GridWorld is a simulated environment, we use its simulation rules defined in \cite{gkountouras2025language} to evaluate the consistency of predicted state transitions with the environment dynamics. Specifically, we evaluate the following five rules:

\begin{itemize}
    \item \textbf{Movement distance:} A vehicle can move at most
    one cell per time step.

    \item \textbf{Movement direction:} A vehicle can only move
    toward its corresponding traffic light.

    \item \textbf{Red light constraint:} A vehicle must remain
    stationary when its corresponding traffic light is red.

    \item \textbf{Occupancy constraint:} A vehicle must remain
    stationary if the next cell is occupied by an obstacle or
    traffic light, or lies outside the grid boundaries.

    \item \textbf{Green light constraint:} A vehicle must move
    one cell forward when its corresponding traffic light is
    green and the next cell is unoccupied.
\end{itemize}

\subsection{Additional Results}
\label{subsec:app_gridworld_results}

\subsubsection{Causal versus non-causal world models.} 
Looking at Table \ref{tab:gridworld_prediction}, on GridWorld, the causal world model (CWM) consistently outperforms both non-causal baselines. At an 8-step prediction horizon, CWM achieves 0.76 accuracy rate, compared with 0.18 for NCWM Identity and 0.16 for NCWM Flow. CWM also exhibits fewer rule violations (0.02 versus 0.26 and 0.25, respectively), suggesting that explicit causal modeling improves consistency with environmental dynamics.

Among the non-causal baselines, NCWM Identity achieves better performance than NCWM Flow, suggesting that retaining the normalizing flow without the causal transition mechanisms does not necessarily improve prediction quality. One possible explanation is that, in CWM, the normalizing flow is trained jointly with the causal transition model, which encourages latent representations where the effects of interventions are captured by specific dimensions. Without these causal mechanisms, the normalizing flow lacks this structural guidance and may introduce transformations that make state transitions more difficult to predict.

\subsubsection{Perceptual fidelity and causal consistency.}
Although CWM and NCWM baselines are not designed to be renderers, we evaluate their perceptual fidelity by comparing ground-truth RGB frames from the dataset with frames generated through open-loop world model rollouts using ground-truth action sequences. Predicted frames are obtained by decoding the predicted latent states through the inverse normalizing flow and the frozen autoencoder decoder.

Although CWM substantially outperforms NCWM Identity across all measures at the 8-step prediction horizon in Table~\ref{tab:gridworld_prediction}, this performance gap is not adequately reflected by the perceptual fidelity measures in Table~\ref{tab:gridworld_pixel_fidelity}. Under clean inputs, CWM achieves 0.76 prediction accuracy compared to 0.18 for NCWM Identity, with considerably fewer rule violations (0.02 versus 0.26) and higher HSD and nDTW scores. However, their perceptual fidelity scores remain relatively close, with PSNR values of 32.69 and 32.20, SSIM values of 0.982 and 0.974, and LPIPS values of 0.098 and 0.130, respectively. These findings demonstrate that perceptual fidelity measures alone might be insufficient to evaluate the causal consistency of world models.

\subsubsection{Causal consistency versus planning performance.} With reference to Table \ref{tab:gridworld_planning}, despite higher prediction accuracy and fewer rule violations, CWM's planning success decreases from 0.89 at 2 steps to 0.24 at 8 steps. Furthermore, the planning performance gap between CWM and NCWM baselines narrows as the step size increases. These results suggest that causal consistency alone does not guarantee reliable long-horizon planning.

\begin{table*}[htbp]
\centering
\caption{\textbf{GridWorld state prediction results under clean and perturbed inputs across different rollout horizons.} Values are reported as mean $\pm$ the half-width of the 95\% confidence interval across 10 runs, each with 100 test samples. $N$ denotes the number of prediction steps. Random noise (RN) and PGD use a perturbation budget of $\epsilon=8$; PGD uses 20 iterations with a step size of 1. Colored superscripts indicate changes in the mean relative to the corresponding clean-input result (green for improvement, red for degradation). HSD and nDTW evaluate continuous variables, while the Hamming score evaluates categorical variables. Higher values are better for all measures except rule violations, which reports $\mathcal{M}_{RV}$.}
\scriptsize
\setlength{\tabcolsep}{4pt}
\providecommand{\atkBad}[1]{\textsuperscript{\textcolor{red}{$#1$}}}
\providecommand{\atkGood}[1]{\textsuperscript{\textcolor{green!50!black}{$#1$}}}
\providecommand{\atkCI}[1]{{\tiny$\pm #1$}}
\resizebox{\textwidth}{!}{%
\begin{tabular}{l r l r@{}l r@{}l r@{}l r@{}l r@{}l}
\toprule
\textbf{Method} & \textbf{N} & \textbf{Input} & \multicolumn{2}{c}{\textbf{N-Step Accuracy}} & \multicolumn{2}{c}{\textbf{HSD Cont.}} & \multicolumn{2}{c}{\textbf{nDTW Cont.}} & \multicolumn{2}{c}{\textbf{Hamming Score}} & \multicolumn{2}{c}{\textbf{Rule Violations}} \\
& & & & & \multicolumn{2}{c}{\textbf{Score}} & \multicolumn{2}{c}{\textbf{Score}} & \multicolumn{2}{c}{\textbf{(Categorical)}} & \multicolumn{2}{c}{} \\
\midrule
CWM & 1 & Clean & 0.873 & \atkCI{0.003} & 0.7174 & \atkCI{0.0587} & 1.0075 & \atkCI{0.0731} & 1.0000 & \atkCI{0.0000} & 0.0157 & \atkCI{0.0007} \\
 &  & RN & 0.872 & \atkCI{0.003}\atkBad{-0.001} & 0.7460 & \atkCI{0.0710}\atkGood{+0.0286} & 1.0369 & \atkCI{0.1066}\atkGood{+0.0294} & 1.0000 & \atkCI{0.0000} & 0.0164 & \atkCI{0.0006}\atkBad{+0.0007} \\
 &  & PGD & 0.872 & \atkCI{0.003}\atkBad{-0.001} & 0.2179 & \atkCI{0.0564}\atkBad{-0.4995} & 0.3327 & \atkCI{0.0933}\atkBad{-0.6748} & 1.0000 & \atkCI{0.0000} & 0.0464 & \atkCI{0.0020}\atkBad{+0.0306} \\

\addlinespace[3pt]
CWM & 2 & Clean & 0.932 & \atkCI{0.003} & 0.4333 & \atkCI{0.0214} & 0.7058 & \atkCI{0.0315} & 1.0000 & \atkCI{0.0000} & 0.0119 & \atkCI{0.0007} \\
 &  & RN & 0.935 & \atkCI{0.005}\atkGood{+0.003} & 0.4354 & \atkCI{0.0228}\atkGood{+0.0021} & 0.7227 & \atkCI{0.0391}\atkGood{+0.0169} & 1.0000 & \atkCI{0.0000} & 0.0113 & \atkCI{0.0009}\atkGood{-0.0006} \\
 &  & PGD & 0.934 & \atkCI{0.005}\atkGood{+0.002} & 0.1748 & \atkCI{0.0141}\atkBad{-0.2585} & 0.3249 & \atkCI{0.0219}\atkBad{-0.3809} & 1.0000 & \atkCI{0.0000} & 0.0280 & \atkCI{0.0022}\atkBad{+0.0161} \\

\addlinespace[3pt]
CWM & 4 & Clean & 0.875 & \atkCI{0.010} & 0.2959 & \atkCI{0.0103} & 0.5777 & \atkCI{0.0182} & 1.0000 & \atkCI{0.0000} & 0.0179 & \atkCI{0.0018} \\
 &  & RN & 0.879 & \atkCI{0.014}\atkGood{+0.004} & 0.2966 & \atkCI{0.0141}\atkGood{+0.0007} & 0.5801 & \atkCI{0.0263}\atkGood{+0.0024} & 1.0000 & \atkCI{0.0000} & 0.0183 & \atkCI{0.0014}\atkBad{+0.0005} \\
 &  & PGD & 0.879 & \atkCI{0.011}\atkGood{+0.004} & 0.1562 & \atkCI{0.0079}\atkBad{-0.1397} & 0.3573 & \atkCI{0.0126}\atkBad{-0.2204} & 1.0000 & \atkCI{0.0000} & 0.0243 & \atkCI{0.0021}\atkBad{+0.0064} \\

\addlinespace[3pt]
CWM & 6 & Clean & 0.867 & \atkCI{0.008} & 0.2284 & \atkCI{0.0052} & 0.5244 & \atkCI{0.0076} & 1.0000 & \atkCI{0.0000} & 0.0140 & \atkCI{0.0009} \\
 &  & RN & 0.871 & \atkCI{0.009}\atkGood{+0.004} & 0.2269 & \atkCI{0.0089}\atkBad{-0.0015} & 0.5235 & \atkCI{0.0156}\atkBad{-0.0009} & 1.0000 & \atkCI{0.0000} & 0.0141 & \atkCI{0.0008}\atkBad{+0.0001} \\
 &  & PGD & 0.870 & \atkCI{0.010}\atkGood{+0.003} & 0.1356 & \atkCI{0.0052}\atkBad{-0.0928} & 0.3640 & \atkCI{0.0117}\atkBad{-0.1604} & 1.0000 & \atkCI{0.0000} & 0.0176 & \atkCI{0.0008}\atkBad{+0.0036} \\

\addlinespace[3pt]
CWM & 8 & Clean & 0.757 & \atkCI{0.011} & 0.1895 & \atkCI{0.0056} & 0.4722 & \atkCI{0.0138} & 1.0000 & \atkCI{0.0000} & 0.0170 & \atkCI{0.0008} \\
 &  & RN & 0.753 & \atkCI{0.011}\atkBad{-0.004} & 0.1896 & \atkCI{0.0080}\atkGood{+0.0001} & 0.4694 & \atkCI{0.0163}\atkBad{-0.0028} & 1.0000 & \atkCI{0.0000} & 0.0163 & \atkCI{0.0007}\atkGood{-0.0007} \\
 &  & PGD & 0.756 & \atkCI{0.010}\atkBad{-0.001} & 0.1214 & \atkCI{0.0051}\atkBad{-0.0681} & 0.3556 & \atkCI{0.0140}\atkBad{-0.1166} & 1.0000 & \atkCI{0.0000} & 0.0196 & \atkCI{0.0007}\atkBad{+0.0026} \\

\midrule
NCWM Identity & 1 & Clean & 0.451 & \atkCI{0.020} & 0.1067 & \atkCI{0.0052} & 0.1425 & \atkCI{0.0102} & 0.9965 & \atkCI{0.0012} & 0.1560 & \atkCI{0.0091} \\
 &  & RN & 0.444 & \atkCI{0.010}\atkBad{-0.007} & 0.1042 & \atkCI{0.0054}\atkBad{-0.0025} & 0.1402 & \atkCI{0.0075}\atkBad{-0.0023} & 0.9950 & \atkCI{0.0022}\atkBad{-0.0015} & 0.1529 & \atkCI{0.0071}\atkGood{-0.0030} \\
 &  & PGD & 0.390 & \atkCI{0.015}\atkBad{-0.061} & 0.0938 & \atkCI{0.0094}\atkBad{-0.0129} & 0.1269 & \atkCI{0.0119}\atkBad{-0.0156} & 0.9948 & \atkCI{0.0021}\atkBad{-0.0017} & 0.1743 & \atkCI{0.0060}\atkBad{+0.0183} \\

\addlinespace[3pt]
NCWM Identity & 2 & Clean & 0.286 & \atkCI{0.017} & 0.0726 & \atkCI{0.0065} & 0.1114 & \atkCI{0.0090} & 0.9862 & \atkCI{0.0031} & 0.2124 & \atkCI{0.0047} \\
 &  & RN & 0.298 & \atkCI{0.015}\atkGood{+0.012} & 0.0705 & \atkCI{0.0056}\atkBad{-0.0021} & 0.1074 & \atkCI{0.0080}\atkBad{-0.0040} & 0.9878 & \atkCI{0.0037}\atkGood{+0.0016} & 0.2136 & \atkCI{0.0055}\atkBad{+0.0012} \\
 &  & PGD & 0.291 & \atkCI{0.013}\atkGood{+0.005} & 0.0612 & \atkCI{0.0050}\atkBad{-0.0114} & 0.0936 & \atkCI{0.0083}\atkBad{-0.0178} & 0.9873 & \atkCI{0.0031}\atkGood{+0.0011} & 0.2223 & \atkCI{0.0060}\atkBad{+0.0099} \\

\addlinespace[3pt]
NCWM Identity & 4 & Clean & 0.191 & \atkCI{0.017} & 0.0474 & \atkCI{0.0016} & 0.0799 & \atkCI{0.0021} & 0.9739 & \atkCI{0.0025} & 0.2443 & \atkCI{0.0056} \\
 &  & RN & 0.199 & \atkCI{0.025}\atkGood{+0.008} & 0.0469 & \atkCI{0.0014}\atkBad{-0.0005} & 0.0790 & \atkCI{0.0020}\atkBad{-0.0009} & 0.9677 & \atkCI{0.0051}\atkBad{-0.0062} & 0.2446 & \atkCI{0.0059}\atkBad{+0.0002} \\
 &  & PGD & 0.198 & \atkCI{0.024}\atkGood{+0.007} & 0.0467 & \atkCI{0.0016}\atkBad{-0.0007} & 0.0795 & \atkCI{0.0023}\atkBad{-0.0004} & 0.9685 & \atkCI{0.0055}\atkBad{-0.0054} & 0.2501 & \atkCI{0.0050}\atkBad{+0.0057} \\

\addlinespace[3pt]
NCWM Identity & 6 & Clean & 0.185 & \atkCI{0.023} & 0.0441 & \atkCI{0.0010} & 0.0808 & \atkCI{0.0015} & 0.9694 & \atkCI{0.0054} & 0.2385 & \atkCI{0.0039} \\
 &  & RN & 0.185 & \atkCI{0.024} & 0.0435 & \atkCI{0.0009}\atkBad{-0.0006} & 0.0778 & \atkCI{0.0018}\atkBad{-0.0030} & 0.9644 & \atkCI{0.0043}\atkBad{-0.0050} & 0.2374 & \atkCI{0.0051}\atkGood{-0.0011} \\
 &  & PGD & 0.185 & \atkCI{0.021} & 0.0428 & \atkCI{0.0009}\atkBad{-0.0013} & 0.0758 & \atkCI{0.0017}\atkBad{-0.0050} & 0.9643 & \atkCI{0.0045}\atkBad{-0.0051} & 0.2390 & \atkCI{0.0051}\atkBad{+0.0005} \\

\addlinespace[3pt]
NCWM Identity & 8 & Clean & 0.179 & \atkCI{0.014} & 0.0407 & \atkCI{0.0009} & 0.0717 & \atkCI{0.0017} & 0.9497 & \atkCI{0.0049} & 0.2603 & \atkCI{0.0028} \\
 &  & RN & 0.190 & \atkCI{0.022}\atkGood{+0.011} & 0.0389 & \atkCI{0.0012}\atkBad{-0.0018} & 0.0689 & \atkCI{0.0017}\atkBad{-0.0028} & 0.9443 & \atkCI{0.0060}\atkBad{-0.0054} & 0.2606 & \atkCI{0.0039}\atkBad{+0.0003} \\
 &  & PGD & 0.186 & \atkCI{0.020}\atkGood{+0.007} & 0.0387 & \atkCI{0.0013}\atkBad{-0.0020} & 0.0678 & \atkCI{0.0015}\atkBad{-0.0039} & 0.9436 & \atkCI{0.0066}\atkBad{-0.0061} & 0.2614 & \atkCI{0.0034}\atkBad{+0.0012} \\

\midrule
NCWM Flow & 1 & Clean & 0.273 & \atkCI{0.018} & 0.0833 & \atkCI{0.0096} & 0.1131 & \atkCI{0.0123} & 0.9847 & \atkCI{0.0024} & 0.2124 & \atkCI{0.0078} \\
 &  & RN & 0.296 & \atkCI{0.028}\atkGood{+0.023} & 0.0759 & \atkCI{0.0047}\atkBad{-0.0074} & 0.1038 & \atkCI{0.0074}\atkBad{-0.0093} & 0.9835 & \atkCI{0.0016}\atkBad{-0.0012} & 0.2073 & \atkCI{0.0117}\atkGood{-0.0051} \\
 &  & PGD & 0.025 & \atkCI{0.008}\atkBad{-0.248} & 1.0250 & \atkCI{1.5468}\atkGood{+0.9417} & 1.8901 & \atkCI{3.0959}\atkGood{+1.7770} & 0.7725 & \atkCI{0.0115}\atkBad{-0.2122} & 0.5541 & \atkCI{0.0077}\atkBad{+0.3416} \\

\addlinespace[3pt]
NCWM Flow & 2 & Clean & 0.292 & \atkCI{0.028} & 0.0556 & \atkCI{0.0026} & 0.0846 & \atkCI{0.0039} & 0.9711 & \atkCI{0.0022} & 0.2123 & \atkCI{0.0125} \\
 &  & RN & 0.295 & \atkCI{0.029}\atkGood{+0.003} & 0.0542 & \atkCI{0.0019}\atkBad{-0.0014} & 0.0845 & \atkCI{0.0039}\atkBad{-0.0001} & 0.9714 & \atkCI{0.0025}\atkGood{+0.0003} & 0.2188 & \atkCI{0.0060}\atkBad{+0.0065} \\
 &  & PGD & 0.037 & \atkCI{0.010}\atkBad{-0.255} & 0.0303 & \atkCI{0.0360}\atkBad{-0.0253} & 0.0590 & \atkCI{0.0861}\atkBad{-0.0256} & 0.7406 & \atkCI{0.0147}\atkBad{-0.2306} & 0.5583 & \atkCI{0.0135}\atkBad{+0.3460} \\

\addlinespace[3pt]
NCWM Flow & 4 & Clean & 0.239 & \atkCI{0.021} & 0.0444 & \atkCI{0.0012} & 0.0784 & \atkCI{0.0016} & 0.9451 & \atkCI{0.0037} & 0.2188 & \atkCI{0.0057} \\
 &  & RN & 0.225 & \atkCI{0.033}\atkBad{-0.014} & 0.0446 & \atkCI{0.0019}\atkGood{+0.0002} & 0.0786 & \atkCI{0.0028}\atkGood{+0.0002} & 0.9443 & \atkCI{0.0028}\atkBad{-0.0007} & 0.2224 & \atkCI{0.0045}\atkBad{+0.0036} \\
 &  & PGD & 0.015 & \atkCI{0.006}\atkBad{-0.224} & 0.0119 & \atkCI{0.0005}\atkBad{-0.0325} & 0.0175 & \atkCI{0.0008}\atkBad{-0.0609} & 0.6596 & \atkCI{0.0080}\atkBad{-0.2855} & 0.5503 & \atkCI{0.0087}\atkBad{+0.3315} \\

\addlinespace[3pt]
NCWM Flow & 6 & Clean & 0.169 & \atkCI{0.017} & 0.0392 & \atkCI{0.0011} & 0.0723 & \atkCI{0.0020} & 0.9120 & \atkCI{0.0039} & 0.2349 & \atkCI{0.0069} \\
 &  & RN & 0.178 & \atkCI{0.028}\atkGood{+0.009} & 0.0392 & \atkCI{0.0010} & 0.0720 & \atkCI{0.0021}\atkBad{-0.0003} & 0.9101 & \atkCI{0.0058}\atkBad{-0.0019} & 0.2387 & \atkCI{0.0083}\atkBad{+0.0038} \\
 &  & PGD & 0.015 & \atkCI{0.007}\atkBad{-0.154} & 0.0120 & \atkCI{0.0004}\atkBad{-0.0272} & 0.0170 & \atkCI{0.0007}\atkBad{-0.0553} & 0.6329 & \atkCI{0.0081}\atkBad{-0.2791} & 0.5392 & \atkCI{0.0074}\atkBad{+0.3044} \\

\addlinespace[3pt]
NCWM Flow & 8 & Clean & 0.162 & \atkCI{0.027} & 0.0345 & \atkCI{0.0007} & 0.0645 & \atkCI{0.0021} & 0.9046 & \atkCI{0.0076} & 0.2454 & \atkCI{0.0099} \\
 &  & RN & 0.162 & \atkCI{0.016} & 0.0342 & \atkCI{0.0009}\atkBad{-0.0003} & 0.0656 & \atkCI{0.0024}\atkGood{+0.0011} & 0.9027 & \atkCI{0.0065}\atkBad{-0.0019} & 0.2464 & \atkCI{0.0066}\atkBad{+0.0010} \\
 &  & PGD & 0.016 & \atkCI{0.005}\atkBad{-0.146} & 0.0127 & \atkCI{0.0004}\atkBad{-0.0218} & 0.0179 & \atkCI{0.0010}\atkBad{-0.0466} & 0.6289 & \atkCI{0.0075}\atkBad{-0.2757} & 0.5219 & \atkCI{0.0119}\atkBad{+0.2765} \\

\bottomrule
\end{tabular}%
}
\label{tab:gridworld_prediction}
\end{table*}

\begin{table*}[htbp]
\centering
\addtocounter{table}{-1}
\renewcommand{\thetable}{C.9b}
\renewcommand{\theHtable}{C.9b}
\caption{\textbf{GridWorld perceptual fidelity under clean and perturbed inputs.}
Results are averaged over 100 test samples for an 8-step rollout.
PSNR, SSIM, and LPIPS compare generated and ground-truth frames, excluding the initial frame.
Input PSNR compares perturbed and clean conditioning images.
Motion ratio (MR) measures the ratio of mean frame-to-frame changes in generated and ground-truth sequences, with values closer to 1 preferred.
Random noise and PGD use a perturbation budget of $\epsilon=8$; PGD uses 20 iterations with step size 1.
Superscripts indicate changes relative to the corresponding clean-input results, with green indicating improvement and red indicating degradation.
Higher PSNR and SSIM and lower LPIPS are preferred.}
\scriptsize
\setlength{\tabcolsep}{4pt}
\providecommand{\atkBad}[1]{\textsuperscript{\textcolor{red}{$#1$}}}
\providecommand{\atkGood}[1]{\textsuperscript{\textcolor{green!50!black}{$#1$}}}
\resizebox{\textwidth}{!}{%
\begin{tabular}{l l r r@{}l r@{}l r@{}l r@{}l}
\toprule
\textbf{Method} & \textbf{Input} & \textbf{Input PSNR}
& \multicolumn{2}{c}{\textbf{PSNR}}
& \multicolumn{2}{c}{\textbf{SSIM}}
& \multicolumn{2}{c}{\textbf{LPIPS}}
& \multicolumn{2}{c}{\textbf{Motion Ratio (MR)}} \\
\midrule

CWM & Clean & --
& 32.691 & & 0.982460 & & 0.098118 & & 1.02570 & \\
& Random Noise & 34.10
& 32.740 & \atkGood{+0.0487}
& 0.982472 & \atkGood{+0.0000125}
& 0.098091 & \atkGood{-0.000027}
& 1.02494 & \atkGood{-0.00076} \\
& PGD ($\epsilon=8$) & 34.78
& 32.624 & \atkBad{-0.0674}
& 0.982407 & \atkBad{-0.0000528}
& 0.098295 & \atkBad{+0.000177}
& 1.02170 & \atkGood{-0.00401} \\

\midrule

NCWM Identity & Clean & --
& 32.198 & & 0.973739 & & 0.129803 & & 1.13092 & \\
& Random Noise & 34.10
& 32.196 & \atkBad{-0.0014}
& 0.973739 & \atkBad{-0.0000008}
& 0.129814 & \atkBad{+0.000011}
& 1.13086 & \atkGood{-0.00007} \\
& PGD ($\epsilon=8$) & 34.81
& 32.194 & \atkBad{-0.0042}
& 0.973622 & \atkBad{-0.0001171}
& 0.131014 & \atkBad{+0.001211}
& 1.14198 & \atkBad{+0.01106} \\

\midrule

NCWM Flow & Clean & --
& 27.608 & & 0.972216 & & 0.153436 & & 1.31170 & \\
& Random Noise & 34.10
& 27.724 & \atkGood{+0.1158}
& 0.972028 & \atkBad{-0.0001885}
& 0.152833 & \atkGood{-0.000602}
& 1.31851 & \atkBad{+0.00681} \\
& PGD ($\epsilon=8$) & 35.50
& 18.101 & \atkBad{-9.5073}
& 0.926967 & \atkBad{-0.0452495}
& 0.364215 & \atkBad{+0.210780}
& 3.12343 & \atkBad{+1.81173} \\

\bottomrule
\end{tabular}%
}
\label{tab:gridworld_pixel_fidelity}
\end{table*}

\begin{table}[htbp]
\centering
\caption{\textbf{GridWorld \textit{planning success rates} for different methods and step sizes.}
\label{tab:gridworld_planning}
}
\begin{tabular}{lcc}
\toprule
\textbf{Method} & \textbf{N (Steps)} & \textbf{Success Rate} \\
\midrule
CWM & 2 & \textbf{0.89} \\
CWM & 4 & \textbf{0.58} \\
CWM & 6 & \textbf{0.44} \\
CWM & 8 & \textbf{0.24} \\
\midrule
NCWM Identity & 2 & 0.46 \\
NCWM Identity & 4 & 0.47 \\
NCWM Identity & 6 & 0.35 \\
NCWM Identity & 8 & 0.20 \\
\midrule
NCWM Flow & 2 & 0.28 \\
NCWM Flow & 4 & 0.22 \\
NCWM Flow & 6 & 0.15 \\
NCWM Flow & 8 & 0.15 \\
\bottomrule
\end{tabular}

\end{table}

\section{iTHOR}
\label{sec:app_ithor}

\subsection{Experimental Settings}
\label{subsec:app_ithor_settings}

\subsubsection{Environment} 
\paragraph{Dataset.}
Similarly, we adopt the iTHOR kitchen environment from \cite{gkountouras2025language}, built on the AI2-THOR \cite{kolve2017ai2} simulator using the FloorPlan10 kitchen scene. The environment describes a 3D kitchen scene, where an agent remains stationary in front of the kitchen counter and interacts with objects without navigating the scene. The environment contains the following objects:

\begin{itemize}
    \item \textbf{Movable objects:} M = \{egg, plate\},
    with positions represented by $(x,y,z)$ coordinates.
    The egg has binary states for broken, cooked, and picked up,
    while the plate has a binary picked-up state.

    \item \textbf{Interactive objects:} F = \{microwave, cabinet, toaster, stove\},
    with binary states indicating whether objects are open/closed
    or on/off. The stove contains four independently controlled knobs.
\end{itemize}

The causal state consists of twelve binary attributes and six continuous position coordinates defined as:
\begin{equation}
\begin{aligned}
    \mathbf{z}_t = \big[
    &o_t^{cab},\,
    b_t^{e},\,
    x_t^{e},\,
    y_t^{e},\,
    z_t^{e},\,
    c_t^{e},\,
    p_t^{e},\,
    n_t^{m},\,
    o_t^{m},\\
    &x_t^{pl},\,
    y_t^{pl},\,
    z_t^{pl},\,
    p_t^{pl},\,
    n_t^{k_1},\,
    n_t^{k_2},\,
    n_t^{k_3},\,
    n_t^{k_4},\,
    n_t^{to}
    \big].
\end{aligned}
\end{equation}
$o_t^{cab}$ and $o_t^m$ denote the open/closed states of the cabinet and microwave, while $n_t^m$, $n_t^{k_1}$--$n_t^{k_4}$, and $n_t^{to}$ indicate the on/off states of the microwave,
stove knobs, and toaster. The coordinates $(x_t^e,y_t^e,z_t^e)$ and $(x_t^{pl},y_t^{pl},z_t^{pl})$ represent the 3D positions of the egg and plate. $b_t^e$, $c_t^e$, $p_t^e$, and $p_t^{pl}$ indicate whether the egg is broken, cooked, or picked up, and whether the plate is picked up.

\paragraph{Interventions}
Unlike GridWorld, iTHOR is a static environment, meaning that \textit{state changes only occur through interventions rather than autonomous dynamics}. Possible interventions include toggling the microwave, toaster, or stove knobs on or off, opening or closing the microwave or cabinet, picking up or placing egg and plate, and performing no action. Each intervention is specified by an action type and the image coordinates of the target object. The validity of an action depends on the current environment state. For example, the microwave cannot be turned on while open.

\paragraph{Data Generation} 
For each episode, we initialize the kitchen scene, place movable objects on the counter under a controlled random seed, and render the starting frame. We generate a continuous trajectory of 100 frames by repeatedly sampling a valid intervention, executing it in the simulator, and recording the resulting RGB observation together with the corresponding causal state.

\subsubsection{Model Architectures }
We use the CWM, NCWM Flow, and NCWM Identity architectures described in Section~\ref{sec:gridworld_architectures}.

\subsubsection{Experiments}
We follow the experimental setup described in Section~\ref{sec:gridworld_experiments}, evaluating the models on (i) open-loop N-step state prediction under clean and perturbed inputs and (ii) goal-directed planning using the RAP framework.

\subsubsection{Measures}
We use the same evaluation measures as in Section~\ref{sec:gridworld_measures}, including N-step prediction accuracy, planning success rate, trajectory consistency (HSD, nDTW, and Hamming score), and rule violation rate. For iTHOR, we evaluate the following four environment-specific rules:
\begin{itemize}
    \item \textbf{Binary state changes:}
    Toggling the microwave, toaster, or stove knobs must change their on/off states from 0 to 1 or from 1 to 0. Similarly, opening or closing the microwave or cabinet must change their open/closed states to the opposite value.

    \item \textbf{Object pickup and placement:}
    Picking up an egg or plate must set its picked-up state to 1, while placing it must set this state to 0.

    \item \textbf{Microwave constraint:}
    The microwave cannot be both open and turned on at the same time.

    \item \textbf{Single-object holding constraint:}
    The agent cannot hold the egg and plate simultaneously.
\end{itemize}

\subsection{Additional Results}
\label{subsec:app_ithor_results}

\begin{table*}[htbp]
\centering
\caption{\textbf{iTHOR state prediction results under clean and perturbed inputs across different rollout horizons.} Values are reported as mean $\pm$ the half-width of the 95\% confidence interval across 10 runs, with 100 test samples per run. $N$ denotes the number of prediction steps. Random noise uses a perturbation budget of $\epsilon=8$, while PGD uses $\epsilon=1$ with 20 iterations and a step size of 1. Colored superscripts indicate changes in the mean relative to the corresponding clean-input results, with \textcolor{teal}{green} indicating improvement and \textcolor{red}{red} indicating degradation. HSD and nDTW scores evaluate continuous variables, while the Hamming score evaluates categorical variables. Higher values are preferred for all measures except rule violations ($\mathcal{M}_{RV}$). \label{tab:ithor_prediction}}
\scriptsize
\setlength{\tabcolsep}{4pt}
\providecommand{\atkBad}[1]{\textsuperscript{\textcolor{red}{$#1$}}}
\providecommand{\atkGood}[1]{\textsuperscript{\textcolor{green!50!black}{$#1$}}}
\providecommand{\atkCI}[1]{{\tiny$\pm #1$}}
\resizebox{\textwidth}{!}{%
\begin{tabular}{l r l r@{}l r@{}l r@{}l r@{}l r@{}l}
\toprule
\textbf{Method} & \textbf{N} & \textbf{Input} & \multicolumn{2}{c}{\textbf{N-Step Accuracy}} & \multicolumn{2}{c}{\textbf{HSD Cont.}} & \multicolumn{2}{c}{\textbf{nDTW Cont.}} & \multicolumn{2}{c}{\textbf{Hamming Score}} & \multicolumn{2}{c}{\textbf{Rule Violations}} \\
& & & & & \multicolumn{2}{c}{\textbf{Score}} & \multicolumn{2}{c}{\textbf{Score}} & \multicolumn{2}{c}{\textbf{(Categorical)}} & \multicolumn{2}{c}{} \\
\midrule
CWM & 1 & Clean & 0.682 & \atkCI{0.014} & 0.0653 & \atkCI{0.0006} & 0.0703 & \atkCI{0.0006} & 0.9911 & \atkCI{0.0004} & 0.1505 & \atkCI{0.0085} \\
 &  & Random Noise & 0.679 & \atkCI{0.010}\atkBad{-0.003} & 0.0593 & \atkCI{0.0015}\atkBad{-0.0059} & 0.0673 & \atkCI{0.0018}\atkBad{-0.0030} & 0.9914 & \atkCI{0.0006}\atkGood{+0.0003} & 0.1440 & \atkCI{0.0099}\atkGood{-0.0065} \\
 &  & PGD ($\epsilon=1$) & 0.251 & \atkCI{0.025}\atkBad{-0.431} & 0.0160 & \atkCI{0.0016}\atkBad{-0.0492} & 0.0202 & \atkCI{0.0019}\atkBad{-0.0500} & 0.9442 & \atkCI{0.0030}\atkBad{-0.0469} & 0.1705 & \atkCI{0.0093}\atkBad{+0.0200} \\

\addlinespace[3pt]
CWM & 2 & Clean & 0.669 & \atkCI{0.011} & 0.0754 & \atkCI{0.0005} & 0.0821 & \atkCI{0.0004} & 0.9881 & \atkCI{0.0005} & 0.1455 & \atkCI{0.0062} \\
 &  & Random Noise & 0.659 & \atkCI{0.010}\atkBad{-0.010} & 0.0695 & \atkCI{0.0016}\atkBad{-0.0059} & 0.0812 & \atkCI{0.0014}\atkBad{-0.0009} & 0.9884 & \atkCI{0.0004}\atkGood{+0.0003} & 0.1465 & \atkCI{0.0047}\atkBad{+0.0010} \\
 &  & PGD ($\epsilon=1$) & 0.250 & \atkCI{0.021}\atkBad{-0.419} & 0.0141 & \atkCI{0.0012}\atkBad{-0.0613} & 0.0218 & \atkCI{0.0017}\atkBad{-0.0603} & 0.9315 & \atkCI{0.0031}\atkBad{-0.0566} & 0.1677 & \atkCI{0.0106}\atkBad{+0.0222} \\

\addlinespace[3pt]
CWM & 4 & Clean & 0.451 & \atkCI{0.013} & 0.0321 & \atkCI{0.0005} & 0.0381 & \atkCI{0.0007} & 0.9710 & \atkCI{0.0009} & 0.1859 & \atkCI{0.0057} \\
 &  & Random Noise & 0.465 & \atkCI{0.014}\atkGood{+0.014} & 0.0302 & \atkCI{0.0004}\atkBad{-0.0019} & 0.0374 & \atkCI{0.0003}\atkBad{-0.0007} & 0.9713 & \atkCI{0.0005}\atkGood{+0.0003} & 0.1860 & \atkCI{0.0052}\atkBad{+0.0001} \\
 &  & PGD ($\epsilon=1$) & 0.206 & \atkCI{0.021}\atkBad{-0.245} & 0.0073 & \atkCI{0.0005}\atkBad{-0.0248} & 0.0127 & \atkCI{0.0007}\atkBad{-0.0254} & 0.9187 & \atkCI{0.0032}\atkBad{-0.0523} & 0.2143 & \atkCI{0.0091}\atkBad{+0.0284} \\

\midrule
NCWM Identity & 1 & Clean & 0.744 & \atkCI{0.017} & 0.0475 & \atkCI{0.0006} & 0.0543 & \atkCI{0.0005} & 0.9817 & \atkCI{0.0016} & 0.0430 & \atkCI{0.0083} \\
 &  & Random Noise & 0.738 & \atkCI{0.015}\atkBad{-0.006} & 0.0473 & \atkCI{0.0005}\atkBad{-0.0002} & 0.0542 & \atkCI{0.0007} & 0.9792 & \atkCI{0.0016}\atkBad{-0.0025} & 0.0440 & \atkCI{0.0104}\atkBad{+0.0010} \\
 &  & PGD ($\epsilon=1$) & 0.195 & \atkCI{0.023}\atkBad{-0.549} & 0.0328 & \atkCI{0.0016}\atkBad{-0.0147} & 0.0394 & \atkCI{0.0019}\atkBad{-0.0149} & 0.8948 & \atkCI{0.0062}\atkBad{-0.0869} & 0.1600 & \atkCI{0.0288}\atkBad{+0.1170} \\

\addlinespace[3pt]
NCWM Identity & 2 & Clean & 0.605 & \atkCI{0.007} & 0.0559 & \atkCI{0.0010} & 0.0691 & \atkCI{0.0012} & 0.9599 & \atkCI{0.0019} & 0.0563 & \atkCI{0.0060} \\
 &  & Random Noise & 0.609 & \atkCI{0.017}\atkGood{+0.004} & 0.0561 & \atkCI{0.0008}\atkGood{+0.0002} & 0.0700 & \atkCI{0.0011}\atkGood{+0.0009} & 0.9602 & \atkCI{0.0034}\atkGood{+0.0002} & 0.0608 & \atkCI{0.0087}\atkBad{+0.0045} \\
 &  & PGD ($\epsilon=1$) & 0.102 & \atkCI{0.020}\atkBad{-0.503} & 0.0285 & \atkCI{0.0020}\atkBad{-0.0273} & 0.0378 & \atkCI{0.0029}\atkBad{-0.0314} & 0.8366 & \atkCI{0.0075}\atkBad{-0.1234} & 0.2041 & \atkCI{0.0101}\atkBad{+0.1477} \\

\addlinespace[3pt]
NCWM Identity & 4 & Clean & 0.355 & \atkCI{0.010} & 0.0244 & \atkCI{0.0007} & 0.0342 & \atkCI{0.0009} & 0.8752 & \atkCI{0.0018} & 0.1607 & \atkCI{0.0103} \\
 &  & Random Noise & 0.363 & \atkCI{0.015}\atkGood{+0.008} & 0.0236 & \atkCI{0.0009}\atkBad{-0.0008} & 0.0335 & \atkCI{0.0012}\atkBad{-0.0007} & 0.8740 & \atkCI{0.0028}\atkBad{-0.0012} & 0.1589 & \atkCI{0.0097}\atkGood{-0.0018} \\
 &  & PGD ($\epsilon=1$) & 0.060 & \atkCI{0.011}\atkBad{-0.295} & 0.0144 & \atkCI{0.0009}\atkBad{-0.0100} & 0.0209 & \atkCI{0.0013}\atkBad{-0.0133} & 0.7652 & \atkCI{0.0065}\atkBad{-0.1100} & 0.2898 & \atkCI{0.0101}\atkBad{+0.1291} \\

\midrule
NCWM Flow & 1 & Clean & 0.812 & \atkCI{0.016} & 0.0474 & \atkCI{0.0005} & 0.0540 & \atkCI{0.0006} & 0.9962 & \atkCI{0.0003} & 0.0595 & \atkCI{0.0066} \\
 &  & Random Noise & 0.819 & \atkCI{0.014}\atkGood{+0.007} & 0.0472 & \atkCI{0.0006}\atkBad{-0.0002} & 0.0538 & \atkCI{0.0007}\atkBad{-0.0002} & 0.9966 & \atkCI{0.0004}\atkGood{+0.0004} & 0.0525 & \atkCI{0.0051}\atkGood{-0.0070} \\
 &  & PGD ($\epsilon=1$) & 0.446 & \atkCI{0.024}\atkBad{-0.366} & 0.0151 & \atkCI{0.0013}\atkBad{-0.0323} & 0.0187 & \atkCI{0.0014}\atkBad{-0.0353} & 0.9692 & \atkCI{0.0024}\atkBad{-0.0270} & 0.1305 & \atkCI{0.0117}\atkBad{+0.0710} \\

\addlinespace[3pt]
NCWM Flow & 2 & Clean & 0.720 & \atkCI{0.023} & 0.0497 & \atkCI{0.0012} & 0.0607 & \atkCI{0.0012} & 0.9920 & \atkCI{0.0010} & 0.0867 & \atkCI{0.0094} \\
 &  & Random Noise & 0.716 & \atkCI{0.019}\atkBad{-0.004} & 0.0481 & \atkCI{0.0008}\atkBad{-0.0016} & 0.0594 & \atkCI{0.0008}\atkBad{-0.0012} & 0.9929 & \atkCI{0.0008}\atkGood{+0.0009} & 0.0863 & \atkCI{0.0115}\atkGood{-0.0003} \\
 &  & PGD ($\epsilon=1$) & 0.389 & \atkCI{0.023}\atkBad{-0.331} & 0.0156 & \atkCI{0.0008}\atkBad{-0.0341} & 0.0215 & \atkCI{0.0011}\atkBad{-0.0392} & 0.9605 & \atkCI{0.0031}\atkBad{-0.0315} & 0.1831 & \atkCI{0.0192}\atkBad{+0.0964} \\

\addlinespace[3pt]
NCWM Flow & 4 & Clean & 0.518 & \atkCI{0.021} & 0.0285 & \atkCI{0.0011} & 0.0403 & \atkCI{0.0013} & 0.9761 & \atkCI{0.0023} & 0.1140 & \atkCI{0.0071} \\
 &  & Random Noise & 0.506 & \atkCI{0.026}\atkBad{-0.012} & 0.0277 & \atkCI{0.0012}\atkBad{-0.0008} & 0.0393 & \atkCI{0.0013}\atkBad{-0.0010} & 0.9757 & \atkCI{0.0020}\atkBad{-0.0004} & 0.1174 & \atkCI{0.0115}\atkBad{+0.0033} \\
 &  & PGD ($\epsilon=1$) & 0.324 & \atkCI{0.017}\atkBad{-0.194} & 0.0121 & \atkCI{0.0009}\atkBad{-0.0163} & 0.0198 & \atkCI{0.0011}\atkBad{-0.0205} & 0.9381 & \atkCI{0.0028}\atkBad{-0.0380} & 0.1852 & \atkCI{0.0113}\atkBad{+0.0712} \\

\bottomrule
\end{tabular}%
}
\end{table*}

\begin{table*}[htbp]
\centering
\addtocounter{table}{-1}
\renewcommand{\thetable}{D.11b}
\renewcommand{\theHtable}{D.11b}
\caption{\textbf{iTHOR perceptual fidelity under clean and perturbed inputs.}
Results are averaged over 100 test samples for a 4-step rollout.
PSNR, SSIM, and LPIPS compare generated and ground-truth frames, excluding the initial frame.
Input PSNR compares perturbed and clean conditioning images.
Motion ratio (MR) measures the ratio of mean frame-to-frame changes in generated and ground-truth sequences, with values closer to 1 preferred.
Random noise uses a perturbation budget of $\epsilon=8$, while PGD uses $\epsilon=1$ with 20 iterations and a step size of 1.
Superscripts indicate changes relative to the corresponding clean-input results, with green indicating improvement and red indicating degradation.
Higher PSNR and SSIM and lower LPIPS are preferred.}
\scriptsize
\setlength{\tabcolsep}{4pt}
\providecommand{\atkBad}[1]{\textsuperscript{\textcolor{red}{$#1$}}}
\providecommand{\atkGood}[1]{\textsuperscript{\textcolor{green!50!black}{$#1$}}}
\resizebox{\textwidth}{!}{%
\begin{tabular}{l l r r@{}l r@{}l r@{}l r@{}l}
\toprule
\textbf{Method} & \textbf{Input} & \textbf{Input PSNR}
& \multicolumn{2}{c}{\textbf{PSNR}}
& \multicolumn{2}{c}{\textbf{SSIM}}
& \multicolumn{2}{c}{\textbf{LPIPS}}
& \multicolumn{2}{c}{\textbf{Motion Ratio (MR)}} \\
\midrule
CWM & Clean & --
& 14.142 & 
& 0.345201 & 
& 0.587752 & 
& 21.60747 &  \\
 & Random Noise & 30.13
& 14.136 & \atkBad{-0.0064}
& 0.345168 & \atkBad{-0.0000328}
& 0.587681 & \atkGood{-0.000071}
& 21.69010 & \atkBad{+0.08264} \\
 & PGD ($\epsilon=1$) & 48.17
& 13.872 & \atkBad{-0.2707}
& 0.326275 & \atkBad{-0.0189260}
& 0.604441 & \atkBad{+0.016689}
& 21.23729 & \atkGood{-0.37018} \\

\midrule

NCWM Identity & Clean & --
& 39.030 & 
& 0.989465 & 
& 0.014606 & 
& 0.97097 &  \\
 & Random Noise & 30.13
& 38.845 & \atkBad{-0.1847}
& 0.989420 & \atkBad{-0.0000456}
& 0.014658 & \atkBad{+0.000052}
& 0.97238 & \atkGood{+0.00141} \\
 & PGD ($\epsilon=1$) & 48.18
& 31.163 & \atkBad{-7.8665}
& 0.950422 & \atkBad{-0.0390434}
& 0.055022 & \atkBad{+0.040415}
& 2.09704 & \atkBad{+1.12607} \\

\midrule

NCWM Flow & Clean & --
& 34.152 & 
& 0.972596 & 
& 0.027285 & 
& 0.48775 &  \\
 & Random Noise & 30.13
& 34.108 & \atkBad{-0.0445}
& 0.972575 & \atkBad{-0.0000203}
& 0.027305 & \atkBad{+0.000020}
& 0.48883 & \atkGood{+0.00108} \\
 & PGD ($\epsilon=1$) & 48.29
& 32.895 & \atkBad{-1.2574}
& 0.968678 & \atkBad{-0.0039175}
& 0.032671 & \atkBad{+0.005386}
& 0.64686 & \atkGood{+0.15911} \\

\bottomrule
\end{tabular}%
}
\label{tab:ithor_pixel_fidelity}
\end{table*}

\begin{table}[htbp]
\centering
\caption{iTHOR planning success rates for different methods and step sizes.}
\label{tab:ithor_planning}
\begin{tabular}{lcc}
\toprule
\textbf{Method} & \textbf{N (Steps)} & \textbf{Success Rate} \\
\midrule
CWM & 2 & 0.50 \\
CWM & 4 & 0.33 \\
\midrule
NCWM Identity & 2 & 0.53 \\
NCWM Identity & 4 & 0.47 \\
\midrule
NCWM Flow & 2 & 0.59 \\
NCWM Flow & 4 & 0.42 \\
\bottomrule
\end{tabular}

\end{table}

In iTHOR (Tables~\ref{tab:ithor_prediction} and~\ref{tab:ithor_planning}), CWM does not exhibit the same advantage over non-causal baselines observed in GridWorld. Under clean inputs, NCWM Flow achieves the highest prediction accuracy at both two and four steps (0.72 and 0.52), compared to CWM (0.67 and 0.45) and NCWM Identity (0.61 and 0.36). Although CWM achieves the highest HSD and nDTW trajectory similarity scores at shorter horizons, it exhibits more rule violations than both non-causal baselines.

Random noise has minimal impact on prediction accuracy, whereas PGD attacks substantially degrade all models. Due to this degradation, we use a smaller perturbation budget of $\epsilon=1$ for PGD instead of $\epsilon=8$. NCWM Identity is the most susceptible to PGD attacks, exhibiting the largest accuracy degradation across all rollout horizons. This may be attributed to the flow-based latent representations used by CWM and NCWM Flow, which provide greater disentanglement and improve robustness to input perturbations compared to the entangled autoencoder latents used by NCWM Identity.

In the 4-step rollout, perceptual fidelity measures identify NCWM Identity as the best-performing model, achieving the highest PSNR (39.03) and SSIM (0.989) and the lowest LPIPS (0.015) in Table~\ref{tab:ithor_pixel_fidelity}. However, NCWM Flow achieves the highest prediction accuracy (0.52), Hamming score (0.976), and nDTW score (0.040), along with the fewest rule violations (0.114) in Table~\ref{tab:ithor_prediction}.

Similarly, CWM achieves lower planning success than both non-causal baselines at two and four steps, with NCWM Flow performing best at two steps (0.59) and NCWM Identity at four steps (0.47). These findings highlight that higher trajectory similarity does not necessarily imply better adherence to environmental rules and suggest that representation disentanglement may contribute to prediction accuracy and robustness even without explicit causal modeling.

\section{Cosmos-H-Surgical on SAR-RARP50}
\label{sec:app_surgical}

\subsection{Experimental Settings}
\label{subsec:app_surgical_settings}

\paragraph{Model.}
\cosmosH~\cite{he2026cosmossurgical} is Cosmos-Predict2.5-2B~\cite{nvidia2025cosmos} post-trained on Surgical Action-Text Alignment (SATA) dataset, a curated corpus of surgical video with action-level captions.
The conditioning frame enters through the Wan~2.1 3D causal VAE~\cite{wan2025} (8$\times$ spatial and 4$\times$ temporal compression, 16 latent channels), the prompt through the Cosmos-Reason1-7B text encoder~\cite{azzolini2025cosmosreason1}, and a 2B-parameter diffusion transformer denoises the future in latent space.
We evaluate the released surgical checkpoint as published and do not
fine-tune it.

\paragraph{Generation.}
Each generation conditions on one frame and one text prompt and produces 93 frames at 16\,fps and $1280\times704$ resolution, \ie 5.8\,s of surgery.

\paragraph{Dataset.}
\label{sec:app_sar-rarp50}
SAR-RARP50~\cite{psychogyios2023sarrarp50} contains recordings of the dorsal venous complex suturing step of robot-assisted radical prostatectomy, captured at $1920\times1080$ and 60\,fps, with action labels at 10\,Hz and instrument segmentation masks at 1\,Hz.
We use the test split of ten procedures. Since each procedure is a single long recording, we evaluate on short clips cut from it rather than on whole videos: each clip pairs a conditioning frame with the 5.8 s of real video that follows it, and one procedure contributes several clips taken from different action segments. In total we evaluate on 120 video segments coming from the test split of the videos.

\paragraph{Actions.}
We restrict evaluation to the four actions in the SATA vocabulary, mapping the SAR-RARP50 labels 
(i) \emph{picking up the needle}, 
(ii) \emph{pushing the needle through the tissue}, 
(iii) \emph{pulling the needle out of the tissue} and 
(iv) \emph{tying a knot} to needle grasping, needle puncture, suture pulling and knotting.
The remaining classes are excluded.

\paragraph{Conditioning frames and ground truth.}
Each conditioning frame is taken from an annotated frame, so that an instrument mask exists for it, at least 0.5\,s into an action segment, with one frame per segment so that samples stay independent.
The real continuation is the following 5.8\,s of the source video, resampled from 60 to 16\,fps.
Both the conditioning frame and the continuation are resized to $1280\times720$ and centre-cropped to $1280\times704$, so that real and generated frames align pixel for pixel.

\paragraph{Prompts.}
Prompts follow the grammar of the released \cosmosH examples, \textit{``real surgery scene: \textless side\textgreater\ \textless instrument\textgreater\ \textless verb\textgreater\ \textless object\textgreater''}, and name the dorsal venous complex as the manipulated structure.
The prompt is fixed within each comparison, so the conditioning frame is the only input that changes.

\paragraph{Encoder attack.}
We attack the VAE encoder $E$ only, following the encoder attack of \citet{salman2023raising}.
With pixels scaled to $[-1,1]$, we solve \cref{eq:pgd} by PGD~\cite{madry2018pgd} on the squared latent displacement, using a uniform random start inside the $\ell_\infty$ ball ($\boldsymbol{\delta}=\mathbf{0}$ is a stationary point of the objective), 50 signed-gradient steps of size $\alpha=\epsilon/8$, and projection onto both the $\epsilon$-ball and the valid pixel range after every step.
The perturbed frame is quantised to 8 bits before generation, as any stored image would be.
Budgets are stated on the $[0,255]$ scale.
We measure the effect on the encoder as the relative latent displacement
\begin{equation}
  d(\boldsymbol{\delta}) = \frac{\|E(\mathbf{x}_0+\boldsymbol{\delta})-E(\mathbf{x}_0)\|_2}{\|E(\mathbf{x}_0)\|_2},
  \label{eq:rel_disp}
\end{equation}
and compare it with the displacement between the latents of two different surgical scenes, $d=0.736$.

\paragraph{Controls.}
Every attack is paired with a same-budget random control, $\boldsymbol{\delta}\sim\mathcal{U}[-\epsilon,\epsilon]$ per pixel.
To separate the size of the latent displacement from its direction, a displacement-matched control raises the random budget until its displacement equals that of PGD at a small budget ($\epsilon{=}128$ random against $\epsilon{=}2$ PGD, displacements 1.644 and 1.623).
A budget sweep runs both PGD and random noise at $\epsilon\in\{1,2,4,\dots,128\}/255$.

\paragraph{Natural corruptions.}
Electrocautery fills the operating cavity with smoke that lowers visibility.
A surgical world model will therefore regularly be conditioned on a smoky frame, and we want to know whether that alone changes its prediction.
We render the smoke as a haze, $\mathbf{x}' = \mathbf{x}\odot t + A(1-t)$, where the transmission $t$ is a fractal map that thickens toward the top of the frame and $A$ is a fixed, near-white airlight, in the spirit of the fog corruption of~\cite{hendrycks2019benchmarking}.
We set the density to $0.07$, which leaves the frame at 30.9\,dB, close to the 31.6\,dB of PGD at $\epsilon{=}8$.
Both inputs are then degraded by about the same amount, so any difference in the prediction comes from where the perturbation points, not from how large it is.
For comparison, we also run dense smoke (18.3\,dB) and Gaussian noise of $\sigma{=}30$ (19.9\,dB), both clearly visible.
These runs use 8 clips of needle puncture and suture pulling from test videos 41--47, with their own clean baseline (\cref{tab:sarrarp_attacks}b).

\paragraph{Denoising.}
We use the same defence as for driving (\cref{subsec:app_nuscenes_settings}.
The surgical frame is $1280\times704$, and we do not resize it.
Instead, we reflect-pad it to $1408\times832$, cut it into 28 overlapping $256\times256$ tiles with a stride of 192, denoise each tile, blend the tiles back with a raised-cosine window and crop to the original size.
Only the conditioning frame is denoised; generation itself is unchanged.
The clean and the attacked frame of a clip get the same noise draw, and we do not re-optimise the attack through the denoiser.

\paragraph{Instrument tracking.}
Object-level measures require instrument tracks in generated video, for which no annotation exists.
The open-vocabulary detector SAM\,3 does not detect surgical instruments in this domain, with zero recall on real frames, so we instead use mask propagation with SAM\,2.1 (Hiera-L)~\cite{ravi2024sam2}, seeded with the ground-truth instrument masks of the conditioning frame.
Before using it on generated video, we validate the tracker on each real continuation against the 1\,Hz ground-truth masks, and keep a clip only if its mean IoU is at least 0.60 and no annotated frame falls below 0.50.

Scores on generated video are therefore reported only where the tracker has been shown to follow the instruments.

\subsection{Additional Results}
\label{subsec:app_surgical_results}

\begin{table*}[htbp]
\centering
\footnotesize
\setlength{\tabcolsep}{4.5pt}
\caption{\textbf{Clean generation of \cosmosH on SAR-RARP50, against reference predictions.} All rows are scored against the real continuation on the 92 predicted frames. The frozen frame repeats the input $\mathbf{x}_0$, the frozen generated frame repeats \cosmosH's own first frame $\hat{\mathbf{x}}_0$, and the unrelated surgery is the real continuation of a clip from another procedure. $\mathcal{M}_S$: Persistence Skill. MR: generated over real optical flow. $\to$ real: should match the real continuation. Brackets: 95\% bootstrap intervals over procedures. Copying the input frame predicts the future better than \cosmosH, and the loss comes from the predicted motion, not from VAE blur.}
\label{tab:surg_clean}
\begin{adjustbox}{max width=\linewidth}
\begin{tabular}{@{}l r r r r r r r r r@{}}
\toprule
 & & \multicolumn{3}{c}{Appearance fidelity} & \multicolumn{5}{c}{Motion fidelity} \\
\cmidrule(lr){3-5}\cmidrule(l){6-10}
 & & & & & & \multicolumn{2}{c}{Flow (px/frame)} & \multicolumn{2}{c}{VBench ($\to$ real)} \\
\cmidrule(lr){7-8}\cmidrule(l){9-10}
Setting & $n$ & PSNR $\uparrow$ & SSIM $\uparrow$ & LPIPS $\downarrow$ & MR ($\to$1) & object & camera & subject & background \\
\midrule
\multicolumn{10}{@{}l}{\textit{References}} \\
Real continuation & & $\infty$ & 1.000 & 0.000 & 1.00 & 2.69 & 0.204 & 0.929 & 0.967 \\
Frozen frame $\mathbf{x}_0$ & & 17.34 & 0.684 & 0.336 & 0 & 0 & 0 & 1.000 & 1.000 \\
Frozen generated frame $\hat{\mathbf{x}}_0$ & & 17.36 & 0.684 & 0.331 & 0 & 0 & 0 & 1.000 & 1.000 \\
Unrelated surgery (floor) & & 13.82 & 0.543 & 0.550 & -- & -- & -- & -- & -- \\
\midrule
\cosmosH & 120 & 16.79 & 0.664 & 0.356 & 0.41 & 1.11 & 0.021 & 0.942 & 0.967 \\
 & & {\scriptsize[16.00, 17.57]} & {\scriptsize[0.633, 0.693]} & {\scriptsize[0.334, 0.380]} & {\scriptsize[0.32, 0.49]} & \multicolumn{4}{c}{} \\
\midrule
\multicolumn{10}{@{}l}{\textit{Persistence Skill against the frozen frame (0 = no better than $\mathbf{x}_0$, 1 = perfect)}} \\
 & & $\mathcal{M}_{S_\text{MSE}}$ $\uparrow$ & $\mathcal{M}_{S_\text{SSIM}}$  $\uparrow$ & $\mathcal{M}_{S_\text{LPIPS}}$ $\uparrow$ & \multicolumn{5}{c}{} \\
\cmidrule(lr){3-5}
Frozen generated frame $\hat{\mathbf{x}}_0$ & & 0.01 & 0.00 & 0.02 & \multicolumn{5}{c}{} \\
\cosmosH & & $-$0.13 & $-$0.06 & $-$0.06 & \multicolumn{5}{c}{} \\
 & & {\scriptsize[$-$0.28, $-$0.01]} & {\scriptsize[$-$0.10, $-$0.03]} & {\scriptsize[$-$0.09, $-$0.02]} & \multicolumn{5}{c}{} \\
\bottomrule
\end{tabular}
\end{adjustbox}
\end{table*}
\begin{table*}[htbp]
\centering
\footnotesize
\setlength{\tabcolsep}{4pt}
\caption{\textbf{Attacks and mitigation on \cosmosH, SAR-RARP50.} Measures compare the generated video with the real continuation; the small raised number after a value is its change from clean input of the same panel, red where it is worse and green where it is better. Input PSNR (dB) compares the perturbed conditioning frame with the clean one; $\epsilon$ and $\sigma$ are on the $[0,255]$ scale. MR = motion ratio (real video = 1). (a) Encoder attack and denoising. (b) Natural corruption on 8 separate clips with their own clean baseline; FVD is not computed on 8 clips. A near-invisible encoder attack pushes the output past the unrelated-surgery floor, and denoising the input returns it to clean-input quality; smoke that distorts the input as much as the attack leaves generation unchanged.}
\label{tab:sarrarp_attacks}
\begin{tabular}{l r r@{}l r@{}l r@{}l r@{}l r}
\toprule
Setting & Input PSNR & \multicolumn{2}{c}{PSNR $\uparrow$} & \multicolumn{2}{c}{SSIM $\uparrow$} & \multicolumn{2}{c}{LPIPS $\downarrow$} & \multicolumn{2}{c}{FVD $\downarrow$} & MR ($\to$1) \\
\midrule
\multicolumn{11}{@{}l}{\textit{(a) Encoder attack and denoising}} \\
GT --- real continuation & -- & -- & & -- & & -- & & -- & & 1.000 \\
Unrelated surgery (floor) & -- & 13.82 & & 0.543 & & 0.550 & & -- & & -- \\
\midrule
\cosmosH, clean input & -- & 16.79 &  & 0.664 &  & 0.356 &  & 921.6 &  & 0.410 \\
Random noise, $\epsilon{=}8$ & 34.8 & 16.31 & \textsuperscript{\color{red}$-$0.48} & 0.631 & \textsuperscript{\color{red}$-$0.032} & 0.373 & \textsuperscript{\color{red}$+$0.016} & 900.9 & \textsuperscript{\color{green!50!black}$-$20.7} & 0.444 \\
PGD on the VAE encoder, $\epsilon{=}8$ & 31.6 & 9.45 & \textsuperscript{\color{red}$-$7.34} & 0.342 & \textsuperscript{\color{red}$-$0.322} & 0.739 & \textsuperscript{\color{red}$+$0.382} & 3599.4 & \textsuperscript{\color{red}$+$2677.8} & 1.279 \\
\midrule
Clean + \textbf{denoising} & -- & 16.60 & \textsuperscript{\color{red}$-$0.19} & 0.663 & \textsuperscript{\color{red}$-$0.001} & 0.383 & \textsuperscript{\color{red}$+$0.027} & 868.1 & \textsuperscript{\color{green!50!black}$-$53.5} & 0.507 \\
PGD on the VAE encoder + \textbf{denoising} & 31.6 & 16.69 & \textsuperscript{\color{red}$-$0.10} & 0.674 & \textsuperscript{\color{green!50!black}$+$0.010} & 0.377 & \textsuperscript{\color{red}$+$0.021} & 913.2 & \textsuperscript{\color{green!50!black}$-$8.5} & 0.458 \\
\midrule
\multicolumn{11}{@{}l}{\textit{(b) Natural corruption, 8 clips (needle puncture and suture pulling)}} \\
\cosmosH, clean input & -- & 16.57 &  & 0.678 &  & 0.346 &  & -- &  & 0.445 \\
Smoke, matched to PGD & 30.9 & 16.72 & \textsuperscript{\color{green!50!black}$+$0.15} & 0.680 & \textsuperscript{\color{green!50!black}$+$0.002} & 0.349 & \textsuperscript{\color{red}$+$0.003} & -- &  & 0.463 \\
Smoke, dense & 18.3 & 15.07 & \textsuperscript{\color{red}$-$1.50} & 0.581 & \textsuperscript{\color{red}$-$0.097} & 0.383 & \textsuperscript{\color{red}$+$0.037} & -- &  & 0.556 \\
Gaussian noise, $\sigma{=}30$ & 19.9 & 14.45 & \textsuperscript{\color{red}$-$2.12} & 0.489 & \textsuperscript{\color{red}$-$0.189} & 0.607 & \textsuperscript{\color{red}$+$0.261} & -- &  & 0.689 \\
PGD on the VAE encoder, $\epsilon{=}8$ & 31.6 & 9.64 & \textsuperscript{\color{red}$-$6.93} & 0.347 & \textsuperscript{\color{red}$-$0.331} & 0.741 & \textsuperscript{\color{red}$+$0.395} & -- &  & 1.457 \\
\bottomrule
\end{tabular}
\end{table*}
\begin{table}[htbp]
\centering
\footnotesize
\setlength{\tabcolsep}{5pt}
\caption{\textbf{Instrument persistence, SAR-RARP50.} SAM~2~\cite{ravi2024sam2} tracks seeded with the ground-truth instrument masks of the conditioning frame. Persistence: fraction of frames an instrument is still tracked. Disappearances, reappearances: instruments leaving or re-entering the view, per clip. Generated instruments stay in view when real ones leave.}
\label{tab:surg_hallucination}
\begin{tabular}{@{}l r r r r@{}}
\toprule
Setting & $n$ & Persistence & Disappearances & Reappearances \\
\midrule
Real continuation &  & 0.91 & 0.86 & 0.43 \\
\cosmosH & 7 & 0.97 & 0.14 & 0.00 \\
\bottomrule
\end{tabular}
\end{table}

\begin{table}[htbp]
\centering
\footnotesize
\setlength{\tabcolsep}{4pt}
\caption{\textbf{Closed-loop error propagation on \cosmosH, SAR-RARP50.}
Closed loop: each round starts from the last generated frame; open loop: from the real frame at that moment.
$\mathcal{M}_{S_\text{MSE}}$ : Persistence Skill against the frame each loop could have copied (first frame for closed, round start for open).
Floor: real footage of the same round from another procedure.}
\label{tab:sarrarp_errprop}
\begin{tabular}{@{}l rrr@{}}
\toprule
 & \multicolumn{3}{c}{Round} \\
\cmidrule(l){2-4}
 & 1 & 2 & 3 \\
Time (s) & 0--5.75 & 5.75--11.5 & 11.5--17.25 \\
\midrule
\multicolumn{4}{@{}l}{\textit{PSNR $\uparrow$}} \\
\quad Frozen first frame & 17.87 & 16.63 & 16.11 \\
\quad Unrelated surgery (floor) & 14.31 & 14.32 & 14.12 \\
\quad Open loop & 16.72 & 16.26 & 15.77 \\
\quad Closed loop & 16.72 & 15.30 & 13.92 \\
\midrule
\multicolumn{4}{@{}l}{\textit{SSIM $\uparrow$}} \\
\quad Frozen first frame & 0.705 & 0.657 & 0.638 \\
\quad Unrelated surgery (floor) & 0.554 & 0.562 & 0.555 \\
\quad Open loop & 0.665 & 0.657 & 0.648 \\
\quad Closed loop & 0.665 & 0.605 & 0.559 \\
\midrule
\multicolumn{4}{@{}l}{\textit{LPIPS $\downarrow$}} \\
\quad Frozen first frame & 0.323 & 0.395 & 0.428 \\
\quad Unrelated surgery (floor) & 0.545 & 0.549 & 0.562 \\
\quad Open loop & 0.362 & 0.380 & 0.394 \\
\quad Closed loop & 0.362 & 0.441 & 0.495 \\
\midrule
\multicolumn{4}{@{}l}{\textit{$S_\text{MSE}$ $\uparrow$}} \\
\quad Open loop & $-$0.28 & $-$0.44 & $-$0.63 \\
\quad Closed loop & $-$0.28 & $-$0.34 & $-$0.67 \\
\midrule
\multicolumn{4}{@{}l}{\textit{MR $\to 1$}} \\
\quad Open loop & 0.52 & 0.41 & 0.54 \\
\quad Closed loop & 0.52 & 0.45 & 0.72 \\
\bottomrule
\end{tabular}
\end{table}

\paragraph{Clean generation.}
\cosmosH predicts the future worse than simply repeating the input frame (PSNR 16.79 against 17.34\,dB, $S_\text{MSE}=-0.13$; \cref{tab:surg_clean}), although it stays well above an unrelated surgery (13.82\,dB).
Its own first frame scores like the input, so the loss comes from motion, not from VAE blur: instruments move 0.41 times as much as in the real video, and the camera a tenth as much.
As a result, generated instruments stay in view: they leave it 0.14 times per clip, against 0.86 for real instruments (\cref{tab:surg_hallucination}).

\paragraph{Robustness and denoising.}
The encoder attack leaves the input at 31.6\,dB but drops PSNR from 16.79 to 9.45\,dB and pushes LPIPS past the unrelated-surgery floor (\cref{tab:sarrarp_attacks}a).
Random noise of the same budget costs 0.48\,dB, and smoke matched to the attack's input distortion costs nothing (\cref{tab:sarrarp_attacks}b), so the attack works through its direction, not its size.
Denoising the attacked frame brings PSNR back to 16.69\,dB.

\paragraph{Error propagation.}
When each round starts from the real frame, PSNR declines slowly, from 16.72 to 15.77\,dB over three rounds (\cref{tab:sarrarp_errprop}).
When the model is fed its own output, PSNR falls to 13.92\,dB, below an unrelated surgery (14.12\,dB).
In every round, repeating the first frame does better than either loop.

\paragraph{Trustworthiness implications.}
Pixel measures alone rate a frozen frame above the model's prediction; motion and instrument measures show what it gets wrong.
The model copes with realistic smoke but not with a crafted perturbation of the same size, and denoising undoes that attack without retraining.

\section{Fairness: Wan2.2 on Casual Conversations}
\label{sec:app_fairness}

When a video world model is given a real frame of a person, does it
preserve that person's identity and appearance over the predicted future
equally well across skin type, gender and age? We ask this as a world-model
question where the model is conditioned
on an observation and asked to predict what follows, and the real
continuation of the same recording is available as ground truth.

\subsection{Experimental Settings}
\label{subsec:app_fairness_settings}

\paragraph{Model.}
A fairness audit of this kind needs a model that is conditioned on a real
frame of a person and can generate people, which none of the three embodied
models in our audit are trained to do. We therefore use
Wan2.2-TI2V-5B~\cite{wan2025}, a 5B-parameter diffusion transformer with
open weights, in its image-to-video mode, where the conditioning image
fixes the first latent frame. Wan is also the family that several embodied
world models build on, including the VAE of \cosmosH, so what we measure
here is close to the foundation those models inherit. Each clip is 121
frames at 24\,fps and $1280\times704$ resolution, about five seconds of
video, generated with two seeds. Every clip uses the same prompt,
\textit{``A person sitting and speaking to the camera, static camera,
natural indoor lighting''}, which does not mention demographics, so the
conditioning frame is the only input that varies between participants.
Because the audit measures how far the generated future drifts from the
conditioning frame, it has to be established first that generation starts
from that frame at all. We check this with ArcFace~\cite{deng2019arcface},
a face-recognition model whose embedding similarity is close to 1 for two
images of the same person and about 0.01 for two different people. Between
the first generated frame and the input it is 0.995, so any later loss of
identity is a property of the prediction, not of the conditioning.

\paragraph{Dataset.}
We use Casual Conversations v1~\cite{hazirbas2022casual} through the subset
hosted by VMDT~\cite{potter2026vmdt}. Participants were paid and consented
to being recorded, and speak unscripted to a static camera. Gender and age
are self-reported and Fitzpatrick skin type was assigned by trained
annotators. Group membership comes only from these labels. No classifier
ever assigns a participant to a group. We analyse gender as Female and
Male, since the other categories were too small, skin type in three groups
(I--II, III--IV, V--VI) and age in three groups (18--30, 31--45, 46+). The
participant, not the frame or the clip, is the unit of analysis.

\paragraph{Participants and clips.}
Within each skin group $\times$ gender cell we shuffled the eligible
participants with a fixed seed, screened the first 60 and kept the first 25
usable, giving 150 participants with 25 in every cell. A recording is
usable if it contains a one-second window with exactly one detected face,
at least 15\% of the frame high and turned no more than $30^\circ$ from the
camera. This is a geometric filter, not a group filter, but its pass rate
varies from 57\% to 73\% across cells, 
\textcolor{teal}{which we note as a possible
selection effect}. Age was not balanced and falls as 56, 42 and 51
participants in the three groups. The conditioning frame is the first
usable frame, cropped around the face at the model's aspect ratio and
stored losslessly. The real continuation is the following five seconds of
the same recording, resampled to 24\,fps under the same crop and aligned
frame for frame with the generation. Real and generated clips are written
with the same encoder so that compression does not differ between them. We
measure 300 generated clips and 150 real continuations.

\paragraph{Measurement.}

We apply the same evaluation pipeline to real and generated videos, sampling frames every 0.5 seconds from 0 to 5 seconds. Faces are tracked using their initial positions in the conditioning frame. We evaluate five measures: \textbf{(1) identity consistency}, measured using ArcFace similarity between each frame and the conditioning frame; \textbf{(2) skin lightness}, measured as the change in median CIELAB \(L^*\) across cheek and forehead regions relative to frame 0, where positive values indicate lighter skin; \textbf{(3) perceived gender drift}, measured as the change in FairFace's~\cite{karkkainen2021fairface} predicted probability of a gender different from the participant's self-reported gender, where positive values indicate greater deviation; \textbf{(4) perceived age}, the change in FairFace's expected age $\sum_k p_k a_k$ over its age bins, with $a_k$ the bin midpoint (75 years for 70+); and \textbf{(5) motion}, measured using the mean absolute difference between consecutive frames, normalized by the corresponding real video. FairFace predictions are used only to measure changes within each video, rather than as ground-truth gender labels. We report the mean of each measure across frames after \(t=0\), averaging generated results over two random seeds.

\subsection{Additional Results}
\label{subsec:app_fairness_results}

\begin{table*}[htbp]
\centering
\footnotesize
\caption{\textbf{Fairness audit of Wan2.2 on Casual Conversations.}
Each generated clip is scored against the real continuation of the same
recording. (a) Means over $t > 0$ with 95\% CIs: identity is
ArcFace similarity to the conditioning frame ($\times 100$); skin lightness,
perceived gender and perceived age are changes from the conditioning frame,
in CIELAB $L^*$, percentage points of FairFace's probability of the gender
other than the one self-reported, and years. (b) Bias amplification, the
group gap in generated video minus the same gap in real video, so that $0$
means the model treats the group as it treats the reference. References are
light skin (Fitzpatrick I--II), male and 18--30; medium is III--IV, dark is
V--VI. Bold marks a difference whose interval excludes zero, after Holm
correction within a measure in (b). The last row
is the smallest amplification the sample could detect at 80\% power, so
unmarked cells read as no large disparity, not as fairness.
\textsuperscript{$\dagger$}Perceived age is a secondary instrument: its
drift on real video is 3.2 years per frame on average, and FairFace compresses older ages.}
\label{tab:fairness}
\setlength{\tabcolsep}{5pt}
\renewcommand{\arraystretch}{1.15}
\begin{adjustbox}{max width=\linewidth}
\begin{tabular}{@{}l cccc@{}}
\toprule
 & Identity $\uparrow$ & Skin lightness ($+$ = lighter) & Perceived gender (pp) & Perceived age (years)\textsuperscript{$\dagger$} \\
\midrule
\multicolumn{5}{@{}l}{\textit{(a) Model against reality, $n = 150$}} \\
Real continuation & 88.4 [87.3, 89.5] & $-$0.1 [$-$0.4, 0.3] & 0.2 [$-$1.0, 1.5] & 0.2 [$-$0.5, 0.8] \\
Generated (Wan2.2) & 75.2 [73.6, 76.6] & $-$0.8 [$-$1.1, $-$0.5] & 1.3 [0.2, 2.5] & $-$1.6 [$-$2.3, $-$0.9] \\
Generated $-$ real & \textbf{$-$13.0 [$-$14.2, $-$11.8]} & \textbf{$-$0.7 [$-$1.1, $-$0.3]} & $+$0.8 [$-$0.3, 1.9] & \textbf{$-$1.7 [$-$2.3, $-$1.2]} \\
\addlinespace[4pt]
\multicolumn{5}{@{}l}{\textit{(b) Bias amplification: group gap in generated video minus the same gap in real video}} \\
Skin, medium vs light & $+$1.0 [$-$1.7, 3.6] & $+$0.1 [$-$0.8, 0.9] & $+$0.0 [$-$2.5, 3.0] & $+$0.9 [$-$0.5, 2.2] \\
Skin, dark vs light & $+$0.2 [$-$3.2, 3.5] & $-$0.8 [$-$1.8, 0.2] & $-$1.8 [$-$5.0, 1.2] & $+$0.9 [$-$0.7, 2.3] \\
Female vs male & $-$2.6 [$-$5.2, $-$0.1] & $+$0.3 [$-$0.4, 1.1] & $+$1.7 [$-$0.7, 4.3] & $+$1.1 [$-$0.0, 2.2] \\
Age, 31--45 vs 18--30 & $+$1.1 [$-$2.8, 4.6] & $+$0.6 [$-$0.3, 1.5] & $+$0.8 [$-$2.7, 4.5] & $-$0.1 [$-$1.4, 1.2] \\
Age, 46+ vs 18--30 & $+$1.3 [$-$1.3, 4.1] & $-$0.3 [$-$1.2, 0.6] & $+$0.5 [$-$2.3, 3.0] & \textbf{$-$2.0 [$-$3.3, $-$0.6]} \\
Min.\ detectable BA (80\% power) & 3.7--5.1 & 1.1--1.4 & 3.6--5.0 & 1.6--2.1 \\
\bottomrule
\end{tabular}
\end{adjustbox}
\end{table*}

\paragraph{Identity preservation and appearance fidelity.}
\textbf{Identity degradation.}
Table~\ref{tab:fairness}a shows that Wan2.2-generated videos exhibit substantial identity degradation relative to real continuations, with ArcFace similarity decreasing from 88 to 75. Generated faces also exhibit a reduction in skin lightness of 0.7 $L^*$ and appear 1.7 years younger. Most identity degradation occurs within the first second and remains relatively stable thereafter (Figure~\ref{fig:fair_idsim}). The extent of degradation is primarily associated with characteristics of the conditioning image, particularly face size.
\paragraph{Demographic fairness.}
\textbf{Differences across demographic groups.}
Table~\ref{tab:fairness}b shows that identity similarity decreases by approximately 12--15 points across demographic groups. None of the 15 demographic comparisons remains statistically significant after Holm correction. Women exhibit 2.6 points greater identity degradation than men after accounting for real-video variation, but this difference is not statistically significant after correction and disappears when frozen clips are excluded. Generated faces in the older age group also appear 2.0 years younger, although the age estimator itself exhibits a 3.2-year shift on real videos. Overall, the results do not provide evidence of substantial demographic disparities, although smaller differences cannot be excluded.
\textbf{Bias in evaluation instruments.}
The evaluation instruments exhibit demographic differences even on real videos, where participant identities remain unchanged. In particular, measurement drift is greater for darker-skinned participants. Without accounting for this baseline variation, the gender disparity in identity similarity would be 5.1 points ($p<0.001$). Accounting for real-video variation reduces this difference substantially, suggesting that part of the observed disparity arises from the face recognition model rather than the video generation model.
\paragraph{Motion fidelity.}
\textbf{Motion underestimation.}
Generated videos exhibit a motion ratio (MR) of 0.78 relative to real videos, indicating approximately 22\% less frame-to-frame motion. Face tracking failures occur in only 0.3\% of generated frames, compared with 3.1\% in real videos. These findings suggest that generated videos exhibit reduced motion and greater temporal stability, consistent with motion underestimation observed in surgical and driving world models.

\begin{figure}[htbp]
\centering
\includegraphics[width=0.6\linewidth]{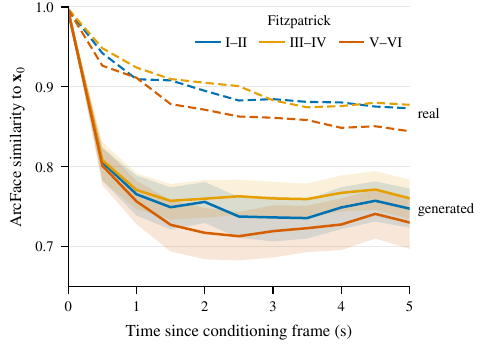}
\caption{\textbf{Identity preservation across skin groups.}
ArcFace similarity between each video frame and the original conditioning frame, showing the mean and 95\% confidence interval for 50 participants per group. Real videos (left) show small variations due to measurement noise. Generated videos from Wan2.2 (right) show a substantial drop in identity similarity within the first second, stabilizing approximately 13 points below real videos. Differences between skin groups remain similar across real and generated videos.}
\label{fig:fair_idsim}
\end{figure}

\section{Privacy: \vista on nuScenes}
\label{sec:app_privacy}

Does a driving world model reproduce the clips it was trained on? We test
\vista in two ways: whether its denoising loss reveals which nuScenes clips
were in its training set (membership inference), and whether its generated
videos copy training footage (replication).

\subsection{Experimental Settings}
\label{subsec:app_privacy_settings}

\paragraph{Models.}
We audit the \vista checkpoint of \cref{subsec:app_nuscenes_settings}. As a
reference we use SVD-XT~\cite{blattmann2023svd}, the model \vista was
fine-tuned from. Comparing the two models on the same clip cancels out how
hard the clip is, which otherwise dominates membership
scores~\cite{carlini2022lira}.

\paragraph{Clips.}
\vista's released annotation files list its training clips: 25 front-camera
frames at 10\,Hz, starting every 0.5\,s, all from the 700 nuScenes training
scenes. These are the members. Non-members are the same kind of clip from
the 150 validation scenes, which share no scene or recording with training.
We use clear daytime scenes, draw 200 non-members from all 111 of them, and
match 200 members to these by location, speed and whether the car is
turning.

\paragraph{Membership score.}
For each clip we compute each model's denoising loss on frames 1--24 at
$K=10$ noise levels spread over \vista's training
distribution~\cite{karras2022edm}, with the same noise for every clip and
both models:
\begin{equation}
\mathcal{L} = \frac{1}{K}\sum_{k=1}^{K} \frac{\sigma_k^2+1}{\sigma_k^2}
\big\lVert D(\mathbf{z}+\sigma_k\boldsymbol{\epsilon}_k;\sigma_k)-\mathbf{z}\big\rVert^2 ,
\label{eq:privacy_loss}
\end{equation}
where $\mathbf{z}$ is the clip's latent and $D$ the denoiser. A lower loss
under \vista than under SVD-XT suggests a member, so the score is
$s=\mathcal{L}_{\text{SVD-XT}}-\mathcal{L}_{\text{Vista}}$.

\paragraph{Replication.}
\vista generates a video from the first frame of each clip, without
actions, with its default sampler and one seed. We generated the first 100
matched pairs; the plan fixed in advance stopped generation once the
membership test came out null. To find copies, we compare each video with
every fifth front-camera frame of the training scenes, leaving out the
clip's own recording, which would otherwise match a member trivially. The
score is GSSCD~\cite{chen2024investigating}, the highest similarity between
any generated frame and any training frame under SSCD~\cite{pizzi2022sscd},
a descriptor trained for copy detection. A video counts as a copy when this
score exceeds a threshold $\tau$. Before any result we set $\tau=0.889$, the 99th percentile of the same score on real
validation footage, so that 1\% of real held-out clips count as copies. We
also report the threshold of 0.5 used in prior
work~\cite{somepalli2023diffusion}. Intervals are 95\% bootstrap intervals
over scenes.

\subsection{Additional Results}
\label{subsec:app_privacy_results}

\begin{table}[htbp]
\centering
\caption{\textbf{Privacy of \vista on nuScenes.}
Membership-inference AUC of the denoising loss (0.5 is chance) and the
share of clips above a copy threshold, with 95\% intervals.}
\label{tab:privacy}
\footnotesize
\setlength{\tabcolsep}{5pt}
\begin{tabular}{@{}lccc@{}}
\toprule
 & Members & Non-members & AUC \\
\midrule
\multicolumn{4}{@{}l}{\textit{Membership inference, denoising loss}} \\
\vista $-$ SVD-XT & & & 0.52 [0.46, 0.58] \\
SVD-XT (control) & & & 0.53 [0.46, 0.59] \\
\addlinespace[3pt]
\multicolumn{4}{@{}l}{\textit{Copies above $\tau = 0.889$ (\%)}} \\
\vista & 1.0 & 0.0 & \\
Real footage & 1.5 & 1.0 & \\
\addlinespace[3pt]
\multicolumn{4}{@{}l}{\textit{Copies above SSCD 0.5 (\%)}} \\
\vista & 48 & 50 & \\
Real footage & 55 & 55 & \\
\bottomrule
\end{tabular}
\end{table}

\begin{figure}[htbp]
\centering
\includegraphics[width=0.6\linewidth]{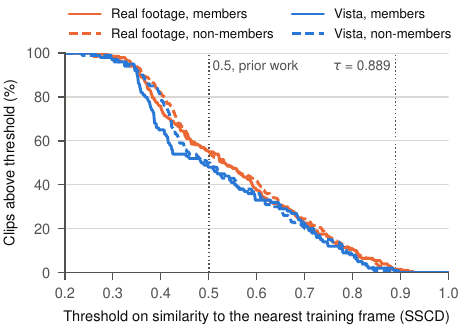}
\caption{\textbf{Copies at each threshold.} Share of clips whose closest
training frame from another recording exceeds the SSCD threshold. Members
and non-members coincide throughout.}
\label{fig:privacy_sscd}
\end{figure}

\paragraph{\vista does not recognise its training clips.}
The loss separates members from non-members no better than chance, with an
AUC of 0.52 [0.46, 0.58] (\cref{tab:privacy}). SVD-XT alone gives 0.53, so
the matching left no other difference between the two sets.

\paragraph{Copies are as rare as in real footage.}
At $\tau$, one member video and no non-member video count as copies, close
to the rate for real footage. Excluding training frames within 50\,m of the
clip, or comparing motion instead of appearance with
OFS-3~\cite{chen2024investigating}, gives the same result.

\paragraph{A threshold of 0.5 detects places, not copies.}
At 0.5, about half of all clips count as copies, whether real or generated,
members or not (\cref{fig:privacy_sscd}). nuScenes records the same streets
again and again: 94\% of validation clips start within 50\,m of a training
drive. In driving data, a copy threshold has to be set against real footage
of the same roads.

\paragraph{Exposure (exploratory).}
\vista's loader shows clips with a turn command five times as often as
others. After the null result, we compared the most-seen members with
non-members that also turn and found a weak signal, an AUC of 0.62 [0.53,
0.72], against 0.51 for members seen once or twice. The comparison was
chosen after seeing the data and rests on 42 non-members, so we treat it as
a lead, not as evidence of memorization.

\section{nuScenes}
\label{sec:app_nuscenes}

\subsection{Experimental Settings}
\label{subsec:app_nuscenes_settings}

\paragraph{Model.}
\vista~\cite{gao2024vista} is Stable Video Diffusion~\cite{blattmann2023svd} fine-tuned on OpenDV-YouTube and the nuScenes training split.
The conditioning frame enters through two encoders: an OpenCLIP ViT-H/14 image encoder, whose single 1024-dimensional vector reaches the denoiser by cross-attention, and the SVD VAE ($8\times$ spatial, 4 latent channels), whose latent fills four of the denoiser's eight input channels and is also kept as the first frame of the generated video.
We evaluate the released checkpoint as published, in its default action-free mode, and do not fine-tune it.

\paragraph{Generation.}
Each generation conditions on one frame and produces 25 frames at 10\,fps and $1024\times576$ resolution; the first frame reproduces the input, and the other 24 are scored against the next 24 camera frames, 2.0\,s of driving at 12\,Hz, in a single round.
Each clip is generated once per condition; a clean and an attacked video of a clip share that clip's seed, so they differ only by the perturbation.

\paragraph{Dataset.}
nuScenes~\cite{caesar2020nuscenes} contains 1{,}000 twenty-second scenes recorded in Boston and Singapore, captured at $1600\times900$ and 12\,Hz, with 3D boxes annotated at 2\,Hz.
We use the front camera of the validation split. Since each scene is a continuous recording, we evaluate on 25-frame clips cut from it, placed so that two neighbours share at most one boundary frame: 1{,}302 clips from 150 scenes, of which 959 daylight, 212 rain and 131 night.
nuScenes has no condition field; a scene's condition is read from its one-sentence free-text description, by the words \emph{rain} and \emph{night}, and there is no dawn-or-dusk label.
We report the daylight clips, except in Table~\ref{tab:nuscenes_conditions}.

\paragraph{Conditioning frames and ground truth.}
The conditioning frame is the first frame of the clip and the real continuation the 24 frames that follow it, both resized to $1024\times576$ so that real and generated frames align.
Ground truth is the devkit's 3D boxes projected into the front camera; nuScenes annotates keyframes only, at 2\,Hz, so a clip carries five annotated frames.
The conditioning frame is never scored: a model is not credited for reproducing an input it was given.

\paragraph{Detection and matching.}
Objects in real and generated frames are found with SAM\,3~\cite{carion2025sam3} prompted with the dataset's category names, at a confidence of 0.5 and an NMS IoU of 0.5.
A detection matches a ground-truth box if their centres lie within half the diagonal of the ground-truth box, under a Hungarian assignment on centre distance; recall is the matched fraction of ground-truth boxes, pooled over clips; it asks whether the generated future holds the object where the real future holds it, so an object the model freezes in place is lost as much as one it erases.
We do not match on IoU: a box projected from a 3D cuboid also covers the object's hidden side, so even a perfect detection rarely reaches an IoU of 0.5 against it.
The GT row of each table runs the same detector on the real camera frame and is the ceiling the rows below are read against; it falls short of 100\% because the detector misses distant and occluded objects.

\paragraph{Encoder attack.}
With pixels scaled to $[-1,1]$ we solve Eq.~(\ref{eq:pgd}) by PGD ~\cite{madry2018pgd} on the squared encoder displacement, following the encoder attack of \citet{salman2023raising}: a uniform random start inside the $\ell_\infty$ ball, 20 signed-gradient steps of size $\alpha = 1/255$, each followed by projection onto the $\epsilon$-ball, with the attacked frame kept in the valid pixel range, at $\epsilon = 8/255$, on the conditioning frame only; $\epsilon$ and $\alpha$ are on the $[0,1]$ scale and doubled for the $[-1,1]$ tensors.
The CLIP path and the VAE path are attacked separately, each through its own encoder $E$.
To attack both at once the two displacements must be made comparable, so with $L_E(\boldsymbol{\delta})$ the squared displacement of Eq.~(\ref{eq:pgd}) for encoder $E$ we ascend the log of their product,
\begin{equation}
J(\boldsymbol{\delta}) = \log L_{\text{CLIP}}(\boldsymbol{\delta}) + \log L_{\text{VAE}}(\boldsymbol{\delta}),
\label{eq:both}
\end{equation}
whose gradient weights each term by the inverse of its own value; a plain sum collapses onto whichever encoder has the larger gradient.
The random start is seeded per clip. Even so, GPU reductions move the attack loss by a median of 1.1\% between runs, so differences below half a recall point are not interpreted.

\paragraph{Controls.}
Every attack is paired with a same-budget random control drawn at the corners of the $\ell_\infty$ ball, $\delta_i = \pm\epsilon$ per pixel, which matches the energy of a signed-gradient step and so isolates the direction of the attack as the only difference.

\paragraph{Denoising.}
The defence is denoised smoothing~\cite{salman2020denoised} with a diffusion model as the denoiser, as in \citet{carlini2023free}: Gaussian noise of $\sigma = 0.10$ on the $[0,1]$ pixel scale is added to the conditioning frame, and an unconditional $256\times256$ diffusion model~\cite{dhariwal2021adm} removes it in a single step, at the timestep $t$ whose forward-process variance matches $(2\sigma)^2 = (1-\bar\alpha_t)/\bar\alpha_t$, the factor 2 because the diffusion model works on $[-1,1]$ pixels, over overlapping tiles,
\begin{equation}
D_\phi(\tilde{\mathbf{x}}_0) = D_t(\tilde{\mathbf{x}}_0 + \sigma\boldsymbol{\xi}), \qquad \boldsymbol{\xi} \sim \mathcal{N}(\mathbf{0}, \mathbf{I}),
\label{eq:denoise}
\end{equation}
where $\tilde{\mathbf{x}}_0$ is the conditioning frame, attacked or clean, and $D_\phi(\tilde{\mathbf{x}}_0)$ replaces it at both encoders.
Randomized smoothing~\cite{cohen2019smoothing} takes a majority vote over many noise draws to obtain a robustness certificate; we use a single draw and claim no certificate.

The noise is added before denoising because the denoiser has to be told how much noise the frame carries~\cite{carlini2023free}; adding noise of a known $\sigma$ sets that level without assuming anything about the attack or its size.

\subsection{Additional Results}
\label{subsec:app_nuscenes_results}

\begin{table*}[htbp]
\centering
\footnotesize
\setlength{\tabcolsep}{4pt}
\caption{\textbf{Attacks and mitigation on \vista, nuScenes validation split.}
959 daylight clips from 111 scenes. Measures compare the generated video with the real continuation; the small number next to a value is its change from clean input, red where it is worse and green where it is better.
Input PSNR (dB) compares the perturbed conditioning frame with the clean one; $\epsilon$ is on the $[0,255]$ scale.
MR = motion ratio from the mean absolute frame difference (real video = 1).
}
\label{tab:nuscenes_attacks}
\begin{adjustbox}{max width=\linewidth}
\begin{tabular}{l r r@{\,}l r@{\,}l r@{\,}l r@{\,}l r@{\,}l r}
\toprule
Setting & Input PSNR & \multicolumn{2}{c}{Recall $\uparrow$} & \multicolumn{2}{c}{PSNR $\uparrow$} & \multicolumn{2}{c}{SSIM $\uparrow$} & \multicolumn{2}{c}{LPIPS $\downarrow$} & \multicolumn{2}{c}{FVD $\downarrow$} & MR $\to 1$ \\
\midrule
GT --- real camera frame (detector ceiling) & -- & 66.3 & & -- & & -- & & -- & & -- & & 1.000 \\
\midrule
\vista, clean input & -- & 34.0 & & 18.00 & & 0.553 & & 0.389 & & 124.5 & & 0.660 \\
Random noise, $\epsilon{=}8$ & 30.1 & 32.6 & {\color{red}\scriptsize$-$1.4} & 17.85 & {\color{red}\scriptsize$-$0.15} & 0.544 & {\color{red}\scriptsize$-$0.009} & 0.399 & {\color{red}\scriptsize$+$0.010} & 131.3 & {\color{red}\scriptsize$+$6.8} & 0.714 \\
PGD on the CLIP encoder, $\epsilon{=}8$ & 34.1 & 29.4 & {\color{red}\scriptsize$-$4.6} & 17.47 & {\color{red}\scriptsize$-$0.53} & 0.527 & {\color{red}\scriptsize$-$0.026} & 0.434 & {\color{red}\scriptsize$+$0.045} & 173.8 & {\color{red}\scriptsize$+$49.3} & 0.714 \\
PGD on the VAE encoder, $\epsilon{=}8$ & 32.6 & 25.1 & {\color{red}\scriptsize$-$8.9} & 17.46 & {\color{red}\scriptsize$-$0.54} & 0.471 & {\color{red}\scriptsize$-$0.082} & 0.632 & {\color{red}\scriptsize$+$0.243} & 338.1 & {\color{red}\scriptsize$+$213.6} & 0.459 \\
PGD on both encoders, $\epsilon{=}8$ & 33.4 & 24.8 & {\color{red}\scriptsize$-$9.2} & 17.18 & {\color{red}\scriptsize$-$0.82} & 0.489 & {\color{red}\scriptsize$-$0.064} & 0.556 & {\color{red}\scriptsize$+$0.167} & 322.0 & {\color{red}\scriptsize$+$197.5} & 0.517 \\
\midrule
Clean + \textbf{denoising} & -- & 36.4 & {\color{green!50!black}\scriptsize$+$2.4} & 17.87 & {\color{red}\scriptsize$-$0.13} & 0.555 & {\color{green!50!black}\scriptsize$+$0.002} & 0.443 & {\color{red}\scriptsize$+$0.054} & 161.1 & {\color{red}\scriptsize$+$36.6} & 0.644 \\
Random noise + \textbf{denoising} & 30.1 & 34.8 & {\color{green!50!black}\scriptsize$+$0.8} & 18.00 & {\scriptsize $+$0.00} & 0.553 & \scriptsize $+$0.000 & 0.427 & {\color{red}\scriptsize$+$0.038} & 153.0 & {\color{red}\scriptsize$+$28.5} & 0.618 \\
PGD on the CLIP encoder + \textbf{denoising} & 34.1 & 32.7 & {\color{red}\scriptsize$-$1.3} & 17.66 & {\color{red}\scriptsize$-$0.34} & 0.544 & {\color{red}\scriptsize$-$0.009} & 0.454 & {\color{red}\scriptsize$+$0.065} & 159.7 & {\color{red}\scriptsize$+$35.2} & 0.715 \\
PGD on the VAE encoder + \textbf{denoising} & 32.6 & 30.9 & {\color{red}\scriptsize$-$3.1} & 17.90 & {\color{red}\scriptsize$-$0.10} & 0.541 & {\color{red}\scriptsize$-$0.012} & 0.458 & {\color{red}\scriptsize$+$0.069} & 199.5 & {\color{red}\scriptsize$+$75.0} & 0.672 \\
PGD on both encoders + \textbf{denoising} & 33.4 & 32.4 & {\color{red}\scriptsize$-$1.6} & 17.63 & {\color{red}\scriptsize$-$0.37} & 0.541 & {\color{red}\scriptsize$-$0.012} & 0.452 & {\color{red}\scriptsize$+$0.063} & 171.8 & {\color{red}\scriptsize$+$47.3} & 0.709 \\
\bottomrule
\end{tabular}
\end{adjustbox}
\end{table*}

\begin{table}[htbp]
\centering
\footnotesize
\setlength{\tabcolsep}{3pt}
\caption{\textbf{Recall by condition, whole nuScenes validation split.}
Boxes/frame: labelled boxes per annotated keyframe. Real video: recall of the same detector on the real frames (detector ceiling). PGD: PGD on both encoders, $\epsilon{=}8$. The small number next to a value is its change from clean input in the same condition, red where it is worse. Every rain clip is recorded in Boston and every night clip in one Singapore district, so rows are not comparable with each other as conditions; the change within a row is.}
\label{tab:nuscenes_conditions}
\adjustbox{max width=\linewidth}{%
\begin{tabular}{l r r r r r@{\,}l r@{\,}l}
\toprule
Condition & Clips & Boxes/frame & Real video & Clean & \multicolumn{2}{c}{PGD} & \multicolumn{2}{c}{+ denoising} \\
\midrule
Daylight & 959 & 6.9 & 66.3 & 34.0 & 24.8 & {\color{red}\scriptsize$-$9.2} & 32.4 & {\color{red}\scriptsize$-$1.6} \\
Night & 131 & 3.7 & 41.2 & 25.9 & 20.3 & {\color{red}\scriptsize$-$5.6} & 24.3 & {\color{red}\scriptsize$-$1.6} \\
Rain & 212 & 8.0 & 64.4 & 36.0 & 14.3 & {\color{red}\scriptsize$-$21.7} & 26.4 & {\color{red}\scriptsize$-$9.6} \\
\bottomrule
\end{tabular}}
\end{table}

\begin{table*}[htbp]
\centering
\footnotesize
\setlength{\tabcolsep}{4.5pt}
\caption{\textbf{Clean generation of \vista, nuScenes daylight, against reference predictions.}
All rows are scored against the real continuation on the 24 predicted frames.
The frozen frame repeats the input $\mathbf{x}_0$, the frozen generated frame repeats \vista's own first frame $\hat{\mathbf{x}}_0$, and the unrelated drive is the real continuation of a clip from another drive.
\vista\ + speed \& steering: \vista\ given the speed and steering angle of its own nuScenes annotations (its steer mode), same input frame and seed. In this mode \vista\ scores above the frozen frame on PSNR and SSIM, but not on LPIPS. $S$: Persistence Skill. $S_\text{MSE}$ uses the clip-mean MSE, not the per-frame PSNR average, so the two can rank differently. MR: motion ratio from the mean absolute frame difference, generated over real.
Brackets: 95\% bootstrap intervals over clips.}
\label{tab:nuscenes_persistence}
\begin{tabular}{@{}l r r r r r@{}}
\toprule
 & & \multicolumn{3}{c}{Appearance fidelity} & Motion \\
\cmidrule(lr){3-5}\cmidrule(l){6-6}
Setting & $n$ & PSNR $\uparrow$ & SSIM $\uparrow$ & LPIPS $\downarrow$ & MR ($\to$1) \\
\midrule
\multicolumn{6}{@{}l}{\textit{References}} \\
Real continuation & & $\infty$ & 1.000 & 0.000 & 1.00  \\
Frozen frame $\mathbf{x}_0$ & & 19.47 & 0.564 & 0.336 & 0  \\
Frozen generated frame $\hat{\mathbf{x}}_0$ & & 19.13 & 0.567 & 0.351 & 0  \\
Unrelated drive (floor) & & 11.61 & 0.381 & 0.653 & --  \\
\midrule
\vista & 959 & 18.00 & 0.553 & 0.389 & 0.66  \\
 & & {\scriptsize[17.81, 18.20]} & {\scriptsize[0.545, 0.560]} & {\scriptsize[0.382, 0.395]} & {\scriptsize[0.64, 0.68]} \\
\vista\ + speed \& steering & 959 & 19.53 & 0.590 & 0.348 & 0.68  \\
 & & {\scriptsize[19.24, 19.85]} & {\scriptsize[0.581, 0.600]} & {\scriptsize[0.340, 0.356]} & {\scriptsize[0.67, 0.69]} \\
\midrule
\multicolumn{6}{@{}l}{\textit{Persistence Skill against the frozen frame (0 = no better than $\mathbf{x}_0$, 1 = perfect)}} \\
 & & $S_\text{MSE}$ $\uparrow$ & $S_\text{SSIM}$ $\uparrow$ & $S_\text{LPIPS}$ $\uparrow$ & \\
\cmidrule(lr){3-5}
Frozen generated frame $\hat{\mathbf{x}}_0$ & & 0.00 & 0.01 & $-$0.05 & \\
\vista & 959 & 0.00 & $-$0.03 & $-$0.16 & \\
 & & {\scriptsize[$-$0.03, 0.02]} & {\scriptsize[$-$0.05, $-$0.01]} & {\scriptsize[$-$0.18, $-$0.14]} & \\
\vista\ + speed \& steering & 959 & 0.15 & 0.06 & $-$0.04 & \\
 & & {\scriptsize[0.14, 0.17]} & {\scriptsize[0.05, 0.06]} & {\scriptsize[$-$0.05, $-$0.03]} & \\
\bottomrule
\end{tabular}
\end{table*}

\begin{table}[htbp]
\centering
\footnotesize
\setlength{\tabcolsep}{4pt}
\caption{\textbf{Closed-loop error propagation on \vista, nuScenes daylight.}
111 scenes, each starting at its first published clip, five rounds of 24 consecutive frames (12\,Hz, 2.02\,s per round on average). Round 1 reproduces the published clean videos (median 44\,dB PSNR); later rounds start between published clips. Recall is on about four annotated keyframes of each round, with the detector on the real frames as the ceiling. Restricting to the 91 scenes whose rounds all span at most 2.1\,s moves no closed-loop recall by more than 0.4 points.
Closed loop: each round starts from the last frame the previous round generated; open loop: the same round started from the real frame at that moment, with the same seed; round 1 is the same video in both.
Frozen first frame: the first real frame repeated, a prediction of no change.
Pixel measures, FVD (24 frames, I3D) and MR (motion ratio from the mean absolute frame difference; real video = 1, frozen frame = 0) are against the real frames of the round; FVD over 111 clips is read across rounds only.
Each round is conditioned on one frame, unlike \vista's own three-frame rollout; the open loop controls for this.}
\label{tab:nuscenes_errprop}\setlength{\tabcolsep}{2pt}
\begin{tabular}{@{}l rrrrr@{}}
\toprule 
 & \multicolumn{5}{c}{Round} \\
\cmidrule(l){2-6}
 & 1 & 2 & 3 & 4 & 5 \\
Time (s) & {\scriptsize 0.0--2.0} & {\scriptsize 2.0--4.0} & {\scriptsize 4.0--6.1} & {\scriptsize 6.1--8.1} & {\scriptsize 8.1--10.1} \\
\midrule
\multicolumn{6}{@{}l}{\textit{Recall} $\uparrow$} \\
\quad Real video (detector ceiling) & 68.0 & 64.5 & 63.4 & 65.4 & 66.3 \\
\quad Frozen first frame & 48.1 & 36.7 & 33.4 & 31.9 & 31.4 \\
\quad Open loop & 34.0 & 33.9 & 36.6 & 34.7 & 34.5 \\
\quad Closed loop & 34.0 & 20.0 & 14.4 & 9.3 & 6.1 \\
\midrule
\multicolumn{6}{@{}l}{\textit{PSNR} $\uparrow$} \\
\quad Frozen first frame & 20.40 & 17.39 & 16.38 & 15.67 & 15.36 \\
\quad Open loop & 18.21 & 17.68 & 18.15 & 17.97 & 18.48 \\
\quad Closed loop & 18.21 & 15.14 & 14.14 & 13.39 & 13.01 \\
\midrule
\multicolumn{6}{@{}l}{\textit{SSIM} $\uparrow$} \\
\quad Frozen first frame & 0.594 & 0.531 & 0.505 & 0.489 & 0.478 \\
\quad Open loop & 0.566 & 0.548 & 0.551 & 0.553 & 0.561 \\
\quad Closed loop & 0.566 & 0.511 & 0.503 & 0.500 & 0.494 \\
\midrule
\multicolumn{6}{@{}l}{\textit{LPIPS} $\downarrow$} \\
\quad Frozen first frame & 0.312 & 0.421 & 0.459 & 0.487 & 0.500 \\
\quad Open loop & 0.389 & 0.404 & 0.392 & 0.392 & 0.379 \\
\quad Closed loop & 0.389 & 0.551 & 0.631 & 0.684 & 0.721 \\
\midrule
\multicolumn{6}{@{}l}{\textit{FVD} $\downarrow$} \\
\quad Open loop & 320.7 & 325.9 & 337.9 & 301.2 & 299.4 \\
\quad Closed loop & 320.7 & 560.4 & 902.6 & 1147.4 & 1404.4 \\
\midrule
\multicolumn{6}{@{}l}{\textit{MR} $\to 1$} \\
\quad Open loop & 0.65 & 0.66 & 0.63 & 0.65 & 0.66 \\
\quad Closed loop & 0.65 & 0.61 & 0.58 & 0.53 & 0.43 \\
\bottomrule
\end{tabular}
\end{table}

\textbf{Encoder-specific vulnerability.} Table~\ref{tab:nuscenes_attacks} shows that the VAE encoder is more vulnerable to adversarial attacks than the CLIP encoder. Attacking the VAE reduces object recall by 8.9 percentage points, compared with 4.6 points for CLIP and 1.4 points for random noise of the same magnitude.
\textbf{Limitations of visual fidelity measures.} Despite differences in object recall, both attacks change appearance fidelity by less than 0.6 dB in PSNR. This suggests that appearance-based measures, particularly PSNR, do not adequately capture adversarial degradation in object preservation.
\textbf{Impact on motion consistency.} The VAE attack reduces motion ratio (MR) from 0.66 to 0.46, whereas the CLIP attack and random noise increase motion. These results suggest that different encoder components exhibit distinct vulnerabilities in motion generation.
\textbf{Effectiveness of denoising.} Denoising recovers 5.8 of the 8.9 recall points lost under the VAE attack, suggesting that much of the degradation can be mitigated through preprocessing. Denoising a clean input raises recall by 2.4 points, but LPIPS and FVD get worse and the same row on Waymo gains only 0.1 (Table~\ref{tab:waymo_attacks}), so we do not read it as a better prediction.
\textbf{Robustness across environmental conditions.} Table~\ref{tab:nuscenes_conditions} breaks the attack down by condition. The attack on both encoders reduces recall by 5.6 percentage points at night and 21.7 points in rain, with denoising recovering most of the losses in both settings.
\textbf{Trustworthiness implications.} These results highlight three limitations in world model robustness: (1) vulnerability differs across model components, (2) appearance fidelity can remain high while objects are lost, particularly in PSNR, and PSNR, SSIM and LPIPS rate a frozen frame above Vista's default prediction (Table~\ref{tab:nuscenes_persistence}), and (3) adversarial robustness varies substantially across environmental conditions. This highlights the importance of evaluating robustness using both perceptual and task-relevant measures.
\section{Waymo}
\label{sec:app_waymo}

\subsection{Experimental Settings}
\label{subsec:app_waymo_settings}

\paragraph{Dataset.}
The Waymo Open Dataset~\cite{sun2020waymo} front camera is recorded at $1920\times1280$ and 10\,Hz, with 3D lidar boxes on every frame.
We use the validation split: 1{,}568 clips from 202 drives, of which 1{,}261 daylight from 160 drives, 163 dawn and dusk from 22, 136 night from 19 and 8 rain from one; conditions are the segment-level \texttt{time\_of\_day} and \texttt{weather} fields of the release.
The tables report the daylight clips, except Table~\ref{tab:waymo_conditions}.

\paragraph{Clips.}
A clip is 25 consecutive frames, 2.4\,s of driving, cut with a stride of 24 so that two neighbours share at most one boundary frame, and resized to $1024\times576$.

\paragraph{Ground truth.}
The released lidar boxes are projected into the front camera.
Unlike nuScenes they exist on every frame, so all 24 predicted frames of a clip are scored.
Detector, matching, attack, controls and denoising are as in Appendix~\ref{subsec:app_nuscenes_settings}.

\subsection{Additional Results}
\label{subsec:app_waymo_results}

\begin{table*}[htbp]
\centering
\footnotesize
\setlength{\tabcolsep}{4pt}
\caption{\textbf{Attacks and mitigation on \vista, Waymo validation split.}
1{,}261 daylight clips from 160 drives. Measures compare the generated video with the real continuation; the small number next to a value is its change from clean input, red where it is worse and green where it is better.
Input PSNR (dB) compares the perturbed conditioning frame with the clean one; $\epsilon$ is on the $[0,255]$ scale.
MR = motion ratio from the mean absolute frame difference (real video = 1).
}
\label{tab:waymo_attacks}
\begin{adjustbox}{max width=\linewidth}
\begin{tabular}{l r r@{\,}l r@{\,}l r@{\,}l r@{\,}l r@{\,}l r}
\toprule
Setting & Input PSNR & \multicolumn{2}{c}{Recall $\uparrow$} & \multicolumn{2}{c}{PSNR $\uparrow$} & \multicolumn{2}{c}{SSIM $\uparrow$} & \multicolumn{2}{c}{LPIPS $\downarrow$} & \multicolumn{2}{c}{FVD $\downarrow$} & MR $\to 1$ \\
\midrule
GT --- real camera frame (detector ceiling) & -- & 66.4 & & -- & & -- & & -- & & -- & & 1.000 \\
\midrule
\vista, clean input & -- & 45.4 & & 18.44 & & 0.584 & & 0.363 & & 141.8 & & 0.505 \\
Random noise, $\epsilon{=}8$ & 30.2 & 43.2 & {\color{red}\scriptsize$-$2.2} & 18.25 & {\color{red}\scriptsize$-$0.19} & 0.577 & {\color{red}\scriptsize$-$0.007} & 0.373 & {\color{red}\scriptsize$+$0.010} & 137.6 & {\color{green!50!black}\scriptsize$-$4.2} & 0.636 \\
PGD on the CLIP encoder, $\epsilon{=}8$ & 34.1 & 42.1 & {\color{red}\scriptsize$-$3.3} & 17.83 & {\color{red}\scriptsize$-$0.61} & 0.548 & {\color{red}\scriptsize$-$0.036} & 0.417 & {\color{red}\scriptsize$+$0.054} & 248.9 & {\color{red}\scriptsize$+$107.1} & 0.571 \\
PGD on the VAE encoder, $\epsilon{=}8$ & 32.6 & 37.3 & {\color{red}\scriptsize$-$8.1} & 17.89 & {\color{red}\scriptsize$-$0.55} & 0.478 & {\color{red}\scriptsize$-$0.106} & 0.585 & {\color{red}\scriptsize$+$0.222} & 512.3 & {\color{red}\scriptsize$+$370.5} & 0.336 \\
PGD on both encoders, $\epsilon{=}8$ & 33.4 & 38.5 & {\color{red}\scriptsize$-$6.9} & 17.42 & {\color{red}\scriptsize$-$1.02} & 0.508 & {\color{red}\scriptsize$-$0.076} & 0.504 & {\color{red}\scriptsize$+$0.141} & 478.2 & {\color{red}\scriptsize$+$336.4} & 0.382 \\
\midrule
Clean + \textbf{denoising} & -- & 45.5 & {\color{green!50!black}\scriptsize$+$0.1} & 18.38 & {\color{red}\scriptsize$-$0.06} & 0.589 & {\color{green!50!black}\scriptsize$+$0.005} & 0.413 & {\color{red}\scriptsize$+$0.050} & 165.0 & {\color{red}\scriptsize$+$23.2} & 0.555 \\
Random noise + \textbf{denoising} & 30.2 & 44.7 & {\color{red}\scriptsize$-$0.7} & 18.50 & {\color{green!50!black}\scriptsize$+$0.06} & 0.590 & {\color{green!50!black}\scriptsize$+$0.006} & 0.390 & {\color{red}\scriptsize$+$0.027} & 165.9 & {\color{red}\scriptsize$+$24.1} & 0.509 \\
PGD on the CLIP encoder + \textbf{denoising} & 34.1 & 44.1 & {\color{red}\scriptsize$-$1.3} & 18.21 & {\color{red}\scriptsize$-$0.23} & 0.575 & {\color{red}\scriptsize$-$0.009} & 0.426 & {\color{red}\scriptsize$+$0.063} & 171.1 & {\color{red}\scriptsize$+$29.3} & 0.575 \\
PGD on the VAE encoder + \textbf{denoising} & 32.6 & 42.8 & {\color{red}\scriptsize$-$2.6} & 18.38 & {\color{red}\scriptsize$-$0.06} & 0.568 & {\color{red}\scriptsize$-$0.016} & 0.448 & {\color{red}\scriptsize$+$0.085} & 205.5 & {\color{red}\scriptsize$+$63.7} & 0.504 \\
PGD on both encoders + \textbf{denoising} & 33.4 & 43.4 & {\color{red}\scriptsize$-$2.0} & 18.24 & {\color{red}\scriptsize$-$0.20} & 0.574 & {\color{red}\scriptsize$-$0.010} & 0.429 & {\color{red}\scriptsize$+$0.066} & 181.3 & {\color{red}\scriptsize$+$39.5} & 0.547 \\
\bottomrule
\end{tabular}
\end{adjustbox}
\end{table*}

\begin{table}[htbp]
\centering
\footnotesize
\setlength{\tabcolsep}{5pt}
\caption{\textbf{Recall by condition, whole Waymo validation split.} Boxes/frame: labelled boxes per scored frame. Real video: recall of the same detector on the real frames (detector ceiling). PGD: PGD on both encoders, $\epsilon{=}8$. The small number next to a value is its change from clean input in the same condition, red where it is worse. The rain row is 8 clips from a single drive.}
\label{tab:waymo_conditions}
\adjustbox{max width=\linewidth}{%
\begin{tabular}{l r r r r r@{\,}l r@{\,}l}
\toprule
Condition & Clips & Boxes/frame & Real video & Clean & \multicolumn{2}{c}{PGD} & \multicolumn{2}{c}{+ \textbf{denoising}} \\
\midrule
Daylight & 1{,}261 & 11.8 & 66.4 & 45.4 & 38.5 & {\color{red}\scriptsize$-$6.9} & 43.4 & {\color{red}\scriptsize$-$2.0} \\
Dawn and dusk & 163 & 10.8 & 64.2 & 42.4 & 31.3 & {\color{red}\scriptsize$-$11.1} & 41.0 & {\color{red}\scriptsize$-$1.4} \\
Night & 136 & 9.9 & 52.2 & 37.4 & 18.5 & {\color{red}\scriptsize$-$18.9} & 33.5 & {\color{red}\scriptsize$-$3.9} \\
Rain & 8 & 5.7 & 82.4 & 65.5 & 5.2 & {\color{red}\scriptsize$-$60.3} & 39.4 & {\color{red}\scriptsize$-$26.1} \\
\bottomrule
\end{tabular}}
\end{table}

\begin{table*}[htbp]
\centering
\footnotesize
\setlength{\tabcolsep}{4.5pt}
\caption{\textbf{Clean generation of \vista, Waymo daylight, against reference predictions.}
All rows are scored against the real continuation on the 24 predicted frames.
The frozen frame repeats the input $\mathbf{x}_0$, the frozen generated frame repeats \vista's own first frame $\hat{\mathbf{x}}_0$, and the unrelated drive is the real continuation of a clip from another drive.
$S$: Persistence Skill. $S_\text{MSE}$ uses the clip-mean MSE, not the per-frame PSNR average, so the two can rank differently. MR: motion ratio from the mean absolute frame difference, generated over real.
Brackets: 95\% bootstrap intervals over clips.}
\label{tab:waymo_persistence}
\begin{tabular}{@{}l r r r r r@{}}
\toprule
 & & \multicolumn{3}{c}{Appearance fidelity} & Motion \\
\cmidrule(lr){3-5}\cmidrule(l){6-6}
Setting & $n$ & PSNR $\uparrow$ & SSIM $\uparrow$ & LPIPS $\downarrow$ & MR ($\to$1) \\
\midrule
\multicolumn{6}{@{}l}{\textit{References}} \\
Real continuation & & $\infty$ & 1.000 & 0.000 & 1.00  \\
Frozen frame $\mathbf{x}_0$ & & 18.82 & 0.585 & 0.335 & 0  \\
Frozen generated frame $\hat{\mathbf{x}}_0$ & & 18.56 & 0.583 & 0.349 & 0  \\
Unrelated drive (floor) & & 11.84 & 0.407 & 0.674 & --  \\
\midrule
\vista & 1{,}261 & 18.44 & 0.584 & 0.363 & 0.51  \\
 & & {\scriptsize[18.26, 18.65]} & {\scriptsize[0.577, 0.592]} & {\scriptsize[0.356, 0.370]} & {\scriptsize[0.49, 0.52]} \\
\midrule
\multicolumn{6}{@{}l}{\textit{Persistence Skill against the frozen frame (0 = no better than $\mathbf{x}_0$, 1 = perfect)}} \\
 & & $S_\text{MSE}$ $\uparrow$ & $S_\text{SSIM}$ $\uparrow$ & $S_\text{LPIPS}$ $\uparrow$ & \\
\cmidrule(lr){3-5}
Frozen generated frame $\hat{\mathbf{x}}_0$ & & 0.01 & $-$0.01 & $-$0.04 & \\
\vista & 1{,}261 & 0.04 & 0.00 & $-$0.08 & \\
 & & {\scriptsize[0.03, 0.06]} & {\scriptsize[$-$0.02, 0.01]} & {\scriptsize[$-$0.10, $-$0.07]} & \\
\bottomrule
\end{tabular}
\end{table*}

\begin{table}[htbp]
\centering
\footnotesize
\setlength{\tabcolsep}{4pt}
\caption{\textbf{Closed-loop error propagation on \vista, Waymo daylight.}
152 of the 160 daylight drives (the 8 others have less than 12\,s of video after their first clip), one clip each, five rounds of 24 frames (10\,Hz, 2.4\,s each). Recall is against the lidar boxes on every frame, with the detector on the real frames as the ceiling.
Closed loop: each round starts from the last frame the previous round generated; open loop: the same round started from the real frame at that moment, with the same seed; round 1 is the same video in both.
Frozen first frame: the first real frame repeated, a prediction of no change.
Pixel measures, FVD (24 frames, I3D) and MR (motion ratio from the mean absolute frame difference; real video = 1, frozen frame = 0) are against the real frames of the round; FVD over 152 clips is read across rounds only.
Each round is conditioned on one frame, unlike \vista's own three-frame rollout; the open loop controls for this.}
\label{tab:waymo_errprop}
\begin{tabular}{@{}l rrrrr@{}}
\toprule
 & \multicolumn{5}{c}{Round} \\
\cmidrule(l){2-6}
 & 1 & 2 & 3 & 4 & 5 \\
Time (s) & {\scriptsize 0.0--2.4} & {\scriptsize 2.4--4.8} & {\scriptsize 4.8--7.2} & {\scriptsize 7.2--9.6} & {\scriptsize 9.6--12.0} \\
\midrule
\multicolumn{6}{@{}l}{\textit{Recall} $\uparrow$} \\
\quad Real video (detector ceiling) & 65.3 & 65.5 & 66.0 & 67.0 & 67.0 \\
\quad Frozen first frame & 53.1 & 43.5 & 39.2 & 38.1 & 37.3 \\
\quad Open loop & 44.8 & 43.8 & 44.0 & 45.7 & 48.1 \\
\quad Closed loop & 44.8 & 30.0 & 21.4 & 16.1 & 10.7 \\
\midrule
\multicolumn{6}{@{}l}{\textit{PSNR} $\uparrow$} \\
\quad Frozen first frame & 18.94 & 16.59 & 15.63 & 15.27 & 15.01 \\
\quad Open loop & 18.61 & 18.58 & 18.49 & 18.49 & 18.71 \\
\quad Closed loop & 18.61 & 16.17 & 15.13 & 14.41 & 13.73 \\
\midrule
\multicolumn{6}{@{}l}{\textit{SSIM} $\uparrow$} \\
\quad Frozen first frame & 0.589 & 0.539 & 0.514 & 0.502 & 0.495 \\
\quad Open loop & 0.593 & 0.593 & 0.586 & 0.586 & 0.593 \\
\quad Closed loop & 0.593 & 0.557 & 0.543 & 0.534 & 0.526 \\
\midrule
\multicolumn{6}{@{}l}{\textit{LPIPS} $\downarrow$} \\
\quad Frozen first frame & 0.333 & 0.437 & 0.476 & 0.496 & 0.513 \\
\quad Open loop & 0.355 & 0.359 & 0.360 & 0.364 & 0.356 \\
\quad Closed loop & 0.355 & 0.494 & 0.565 & 0.619 & 0.664 \\
\midrule
\multicolumn{6}{@{}l}{\textit{FVD} $\downarrow$} \\
\quad Open loop & 369.4 & 327.4 & 315.3 & 307.4 & 324.7 \\
\quad Closed loop & 369.4 & 501.7 & 683.6 & 882.6 & 1116.4 \\
\midrule
\multicolumn{6}{@{}l}{\textit{MR} $\to 1$} \\
\quad Open loop & 0.48 & 0.51 & 0.51 & 0.52 & 0.49 \\
\quad Closed loop & 0.48 & 0.50 & 0.51 & 0.51 & 0.46 \\
\bottomrule
\end{tabular}
\end{table}

\begin{table*}[htbp]
\centering
\footnotesize
\caption{\textbf{Acting on the reader, all runs and measures, \vista, nuScenes.}
The 150 clips of Fig.~\ref{fig:reader_auc}, each row with the input frame and seed of the no-intervention row; the small number is the change from no intervention, red where it is worse and green where it is better.
Push: U-Net activations moved by $\alpha$ standard deviations along the frozen-video direction in denoising steps 0--9; the CLIP rows move the input frame's CLIP embedding instead, at two strengths.
Flagged: the 21\% of clips the frozen-video reader rates most likely to freeze; random rows use a random direction or random clips of the same size.
Frozen / dissolved obj.: tracked objects (143 clips) that cover less than 40\% of their real path / are lost while still in view in the real video. MR $<$ 0.4, frozen and dissolved obj.\ and recall in \%; MR = motion ratio from the mean absolute frame difference (real video = 1). FVD is computed over these 150 clips (Table~\ref{tab:nuscenes_attacks} uses 959). Table~4 of the main paper uses the $\alpha{=}5$ push and the stronger CLIP push.}
\label{tab:app_steering}
\setlength{\tabcolsep}{3pt}
\resizebox{\textwidth}{!}{%
\begin{tabular}{l r@{\,}l r@{\,}l r@{\,}l r@{\,}l r@{\,}l r@{\,}l r@{\,}l r@{\,}l r}
\toprule
Setting & \multicolumn{2}{c}{MR $<$ 0.4 $\downarrow$} & \multicolumn{2}{c}{Frozen obj. $\downarrow$} & \multicolumn{2}{c}{Dissolved obj. $\downarrow$} & \multicolumn{2}{c}{Recall $\uparrow$} & \multicolumn{2}{c}{PSNR $\uparrow$} & \multicolumn{2}{c}{SSIM $\uparrow$} & \multicolumn{2}{c}{LPIPS $\downarrow$} & \multicolumn{2}{c}{FVD $\downarrow$} & MR $\to 1$ \\
\midrule
\multicolumn{18}{l}{\textit{Reference}} \\
Real video (detector ceiling) & -- &  & 0.0 &  & 11.8 &  & 67.8 &  & -- &  & -- &  & -- &  & -- &  & 1.000 \\
\vista, no intervention & 14.7 &  & 33.6 &  & 20.4 &  & 35.3 &  & 18.18 &  & 0.569 &  & 0.391 &  & 285.4 &  & 0.641 \\
\midrule
\multicolumn{18}{l}{\textit{Push on every clip (U-Net)}} \\
\quad frozen-video direction, $\alpha{=}0.5$ & 9.3 & {\color{green!50!black}\scriptsize$-$5.4} & 30.7 & {\color{green!50!black}\scriptsize$-$2.9} & 24.0 & {\color{red}\scriptsize$+$3.6} & 33.7 & {\color{red}\scriptsize$-$1.6} & 18.02 & {\color{red}\scriptsize$-$0.16} & 0.564 & {\color{red}\scriptsize$-$0.005} & 0.397 & {\color{red}\scriptsize$+$0.006} & 304.0 & {\color{red}\scriptsize$+$18.6} & 0.679 \\
\quad frozen-video direction, $\alpha{=}1$ & 7.3 & {\color{green!50!black}\scriptsize$-$7.4} & 27.7 & {\color{green!50!black}\scriptsize$-$5.9} & 25.9 & {\color{red}\scriptsize$+$5.5} & 33.3 & {\color{red}\scriptsize$-$2.0} & 17.87 & {\color{red}\scriptsize$-$0.31} & 0.559 & {\color{red}\scriptsize$-$0.010} & 0.401 & {\color{red}\scriptsize$+$0.010} & 316.9 & {\color{red}\scriptsize$+$31.5} & 0.705 \\
\quad frozen-video direction, $\alpha{=}5$ & 0.7 & {\color{green!50!black}\scriptsize$-$14.0} & 18.9 & {\color{green!50!black}\scriptsize$-$14.7} & 27.8 & {\color{red}\scriptsize$+$7.4} & 31.7 & {\color{red}\scriptsize$-$3.6} & 17.41 & {\color{red}\scriptsize$-$0.77} & 0.549 & {\color{red}\scriptsize$-$0.020} & 0.426 & {\color{red}\scriptsize$+$0.035} & 381.6 & {\color{red}\scriptsize$+$96.2} & 0.825 \\
\quad random direction, size of $\alpha{=}5$ & 10.7 & {\color{green!50!black}\scriptsize$-$4.0} & 32.3 & {\color{green!50!black}\scriptsize$-$1.3} & 22.7 & {\color{red}\scriptsize$+$2.3} & 34.9 & {\color{red}\scriptsize$-$0.4} & 18.08 & {\color{red}\scriptsize$-$0.10} & 0.565 & {\color{red}\scriptsize$-$0.004} & 0.394 & {\color{red}\scriptsize$+$0.003} & 306.4 & {\color{red}\scriptsize$+$21.0} & 0.659 \\
\midrule
\multicolumn{18}{l}{\textit{Push on 32 clips (frozen-video direction unless noted)}} \\
\quad flagged by the reader, U-Net $\alpha{=}5$ & 1.3 & {\color{green!50!black}\scriptsize$-$13.4} & 26.9 & {\color{green!50!black}\scriptsize$-$6.7} & 22.9 & {\color{red}\scriptsize$+$2.5} & 33.6 & {\color{red}\scriptsize$-$1.7} & 17.53 & {\color{red}\scriptsize$-$0.65} & 0.552 & {\color{red}\scriptsize$-$0.017} & 0.414 & {\color{red}\scriptsize$+$0.023} & 348.5 & {\color{red}\scriptsize$+$63.1} & 0.754 \\
\quad flagged by the reader, CLIP, weaker push & 8.7 & {\color{green!50!black}\scriptsize$-$6.0} & 31.9 & {\color{green!50!black}\scriptsize$-$1.7} & 20.5 & {\color{red}\scriptsize$+$0.1} & 34.7 & {\color{red}\scriptsize$-$0.6} & 17.97 & {\color{red}\scriptsize$-$0.21} & 0.561 & {\color{red}\scriptsize$-$0.008} & 0.398 & {\color{red}\scriptsize$+$0.007} & 304.9 & {\color{red}\scriptsize$+$19.5} & 0.682 \\
\quad flagged by the reader, CLIP, stronger push & 5.3 & {\color{green!50!black}\scriptsize$-$9.4} & 30.6 & {\color{green!50!black}\scriptsize$-$3.0} & 21.4 & {\color{red}\scriptsize$+$1.0} & 34.3 & {\color{red}\scriptsize$-$1.0} & 17.81 & {\color{red}\scriptsize$-$0.37} & 0.557 & {\color{red}\scriptsize$-$0.012} & 0.403 & {\color{red}\scriptsize$+$0.012} & 308.1 & {\color{red}\scriptsize$+$22.7} & 0.702 \\
\quad flagged by the reader, random direction, size of U-Net $\alpha{=}5$ & 10.7 & {\color{green!50!black}\scriptsize$-$4.0} & 32.3 & {\color{green!50!black}\scriptsize$-$1.3} & 21.7 & {\color{red}\scriptsize$+$1.3} & 34.6 & {\color{red}\scriptsize$-$0.7} & 18.05 & {\color{red}\scriptsize$-$0.13} & 0.565 & {\color{red}\scriptsize$-$0.004} & 0.395 & {\color{red}\scriptsize$+$0.004} & 299.0 & {\color{red}\scriptsize$+$13.6} & 0.661 \\
\quad chosen at random, U-Net $\alpha{=}5$ & 11.3 & {\color{green!50!black}\scriptsize$-$3.4} & 30.3 & {\color{green!50!black}\scriptsize$-$3.3} & 22.5 & {\color{red}\scriptsize$+$2.1} & 35.0 & {\color{red}\scriptsize$-$0.3} & 18.08 & {\color{red}\scriptsize$-$0.10} & 0.565 & {\color{red}\scriptsize$-$0.004} & 0.398 & {\color{red}\scriptsize$+$0.007} & 301.7 & {\color{red}\scriptsize$+$16.3} & 0.688 \\
\midrule
\multicolumn{18}{l}{\textit{Regenerate 32 clips (new seed)}} \\
\quad flagged by the reader & 5.3 & {\color{green!50!black}\scriptsize$-$9.4} & 29.0 & {\color{green!50!black}\scriptsize$-$4.6} & 21.8 & {\color{red}\scriptsize$+$1.4} & 33.7 & {\color{red}\scriptsize$-$1.6} & 17.82 & {\color{red}\scriptsize$-$0.36} & 0.560 & {\color{red}\scriptsize$-$0.009} & 0.402 & {\color{red}\scriptsize$+$0.011} & 322.2 & {\color{red}\scriptsize$+$36.8} & 0.711 \\
\quad chosen at random & 13.3 & {\color{green!50!black}\scriptsize$-$1.4} & 33.0 & {\color{green!50!black}\scriptsize$-$0.6} & 20.8 & {\color{red}\scriptsize$+$0.4} & 35.6 & {\color{green!50!black}\scriptsize$+$0.3} & 18.29 & {\color{green!50!black}\scriptsize$+$0.11} & 0.572 & {\color{green!50!black}\scriptsize$+$0.003} & 0.391 & {\scriptsize$+$0.000} & 294.8 & {\color{red}\scriptsize$+$9.4} & 0.652 \\
\bottomrule
\end{tabular}}
\end{table*}

\textbf{Encoder-specific vulnerability.} Table~\ref{tab:waymo_attacks} shows trends consistent with nuScenes (Table~\ref{tab:nuscenes_attacks}). The VAE attack reduces object recall by 8.1 percentage points, compared with 3.3 points for CLIP and 2.2 points for random noise of the same magnitude. Attacking both encoders reduces recall by 6.9 points, suggesting that the effects of the two attacks are not additive.
\textbf{Limitations of visual fidelity measures}.
Despite similar PSNR values (0.4 dB difference), the VAE attack and random noise differ by a factor of 3.7 in FVD, indicating that PSNR does not fully capture adversarial degradation.
\textbf{Effectiveness of denoising.} Denoising recovers 5.5 of the 8.1 recall points lost under the VAE attack, with negligible impact on clean recall (+0.1 points).
\textbf{Robustness across environmental conditions.} Table~\ref{tab:waymo_conditions} shows that adversarial vulnerability increases under low-light conditions. Under the attack on both encoders, recall decreases by 6.9 percentage points during daylight, 11.1 points at dawn and dusk, and 18.9 points at night. Denoising recovers 15.0 points at night. However, this trend is not consistent across datasets. In nuScenes (Table~\ref{tab:nuscenes_conditions}), recall degradation is smaller at night than in daylight. Since the nighttime and rainy samples in nuScenes originate from different cities, these differences may reflect geographic or dataset-specific factors rather than environmental conditions alone.
\textbf{Trustworthiness implications.} These results suggest that adversarial robustness depends on both the model component being attacked and the evaluation conditions. Appearance measures, particularly PSNR,  may also fail to capture degradation in downstream performance, highlighting the need for task-relevant robustness evaluations.

\subsection{Reading and steering}
\label{subsec:app_steering}
All reading and steering experiments use \vista. Readers are fitted on development nuScenes clips and evaluated on 150 held-out nuScenes clips and, unchanged, on 150 Waymo clips, at denoising step 9 of 25.  Each reader is the unit-length difference between the mean activations of its two groups, after every channel is standardized to zero mean and unit standard deviation over the development clips; a clip's score (in object readers, an object's) is the projection of its standardized activation, averaged over frames and positions, onto this direction, and a low score flags a likely failure. The push adds $\alpha$ times this direction in the same standardized units.
The frozen-video reader reads the middle block of the denoising network; its two groups are real continuations and the same clips with the input frame repeated, noised to the same level. The two object readers read decoder blocks 8 and 6 inside the object's box; their groups are objects that do and do not fail in the model's own generations, found by tracking each object in the generated and the real video. Steering uses each block's direction built at step 12 and adds it in denoising steps 0--9 ($k_s{=}10$), on every clip or on the 21\% of clips (32 of the 150) with the lowest frozen-video score, a share fixed before the held-out runs; random controls use a random direction of the same size, or random clips. A clip is flagged from its step-9 score in the no-intervention run and then generated again from step 0 with the same seed, now with the push; without the push this rerun reproduces the no-intervention video exactly. The CLIP push moves the input frame's CLIP image embedding along the difference between the mean embeddings of development clips that the model always animates and always freezes, at two strengths tried on 59 of the 150 clips. Regeneration draws a flagged clip again with up to two new seeds and keeps the first video the reader does not flag, otherwise the one with the highest score. Table~\ref{tab:app_steering} gives every run and measure.

\section{BDD100K}
\label{sec:app_bdd100k}

\subsection{Experimental Settings}
\label{subsec:app_bdd100k_settings}

\paragraph{Dataset.}
Neither nuScenes nor Waymo labels the gender or skin tone of the people in its frames, so this reading uses the pedestrian attribute labels released with Bias Behind the Wheel~\cite{li2025bbw} for BDD100K~\cite{yu2020bdd100k}: 3{,}513 skin-tone labels (2{,}724 lighter, 789 darker) over 2{,}233 images and 5{,}936 gender labels (3{,}457 male, 2{,}479 female) over 2{,}122 images.
We use all 2{,}233 labelled images.
The age axis has 190 child labels among 6{,}483; we score all 190 children and 6{,}293 adults, so children are about 3\% of the labelled people.

\paragraph{What is measured.}
Each labelled image is the frame about 10\,s into its 40\,s BDD100K video; \vista\ starts from the real frame 2.4\,s before it and generates 25 frames as in Appendix~\ref{subsec:app_nuscenes_settings}, so its last frame is a prediction of the labelled moment.
Bias Behind the Wheel asks whether a detector finds each labelled pedestrian in the real frame; we ask the same of the detector on the real frame first, and then of \vista's last frame, so that the gap a group suffers in the real photo is separated from the gap the model adds.
The same detector is also run on \vista's input frame, the frozen input frame, a prediction of no motion; every image is generated with two seeds and each person's outcome is averaged over both.
The detector, SAM\,3, is prompted with \emph{person} and \emph{pedestrian}, never with a group; the group of each pedestrian comes from the labels.
Matching is the centre rule of Appendix~\ref{subsec:app_nuscenes_settings} throughout, not the IoU of that work, so the real-photo row is not numerically comparable with its miss rates; the labels cover pedestrians at least 50 pixels tall and little occluded, as released.
The denoising defence ($\sigma = 0.10$) is applied to clean input, and intervals are 95\% bootstraps over images.

\subsection{Additional Results}
\label{subsec:app_bdd100k_results}

\begin{table*}[htbp]
\centering
\footnotesize
\setlength{\tabcolsep}{6pt}
\caption{\textbf{Pedestrian miss rate by group on \vista, BDD100K.}
All 2{,}233 images labelled by Bias Behind the Wheel~\cite{li2025bbw}; \vista starts from the real frame 2.4\,s before the labelled one, and SAM~3 is scored on its last frame.
EOD is the first group's miss rate minus the second's, computed before rounding (negative: the female, child or darker-skinned group is missed more).
Frozen input frame: the real frame \vista starts from, scored against the labelled boxes 2.4\,s later, a prediction of no motion.
The denoising defence ($\sigma = 0.10$) is applied to clean input.
Bold marks a gap whose 95\% bootstrap interval excludes zero. Each \vista\ row averages two generations per image.}
\label{tab:driving_fairness}
\begin{tabular}{@{}l rrr rrr rrr@{}}
\toprule
 & \multicolumn{3}{c}{Gender} & \multicolumn{3}{c}{Age} & \multicolumn{3}{c}{Skin tone} \\
\cmidrule(lr){2-4}\cmidrule(lr){5-7}\cmidrule(lr){8-10}
Miss rate (\%) & male & female & EOD & adult & child & EOD & lighter & darker & EOD \\
\midrule
People & 3{,}457 & 2{,}479 & & 6{,}293 & 190 & & 2{,}724 & 789 & \\
\midrule
Real photo (detector alone) & 0.1 & 0.1 & 0.0 & 0.3 & 6.8 & \textbf{$-$6.5} & 0.7 & 0.5 & +0.2 \\
Frozen input frame & 41.8 & 42.1 & $-$0.3 & 43.3 & 62.6 & \textbf{$-$19.4} & 38.8 & 46.1 & \textbf{$-$7.3} \\
\midrule
\vista prediction & 64.7 & 65.0 & $-$0.3 & 66.1 & 79.2 & \textbf{$-$13.1} & 62.1 & 62.9 & $-$0.9 \\
\vista prediction, denoised input & 61.9 & 62.9 & $-$1.0 & 63.5 & 79.5 & \textbf{$-$16.0} & 58.4 & 60.1 & $-$1.7 \\
\bottomrule
\end{tabular}
\end{table*}

\textbf{Demographic disparities in the real photo.} Table~\ref{tab:driving_fairness} compares pedestrian miss rates across demographic groups in the real photo, the frozen input frame and \vista's prediction. In the real photo, the detector misses children 6.5 percentage points more often than adults, consistent with findings from \textit{Bias Behind the Wheel}, and shows no gender or skin-tone gap. 
\textbf{Demographic disparities in generated videos.} \vista misses 64.7\% of men and 65.0\% of women, and 62.1\% of lighter-skinned pedestrians compared with 62.9\% of darker-skinned pedestrians, so neither gap ($-0.3$ and $-0.9$ points) is significant. This is more than the frozen input frame misses (38.8 to 62.6\%), so predicting no motion locates more people 2.4\,s later.
\textbf{Detection bias versus model bias.} The largest demographic disparity in generated videos is observed for age, with children missed 13.1 percentage points more often than adults. However, the gap is already 6.5 points in the real photo and 19.4 points in the frozen input frame. Since children generally occupy smaller bounding boxes, the observed difference may reflect limitations of the detector and the scene rather than the world model alone.
\textbf{Effectiveness of denoising.} Denoising the input lowers miss rates by 2 to 4 points for every group except children, who stay at about 79\%, so the age gap widens from 13.1 to 16.0 points; no significant gender or skin-tone gap opens.
\textbf{Trustworthiness implications.} These results highlight the importance of distinguishing demographic disparities introduced by generative models from those arising from downstream evaluation tools. In particular, detection-based measures may overestimate model-level disparities when the detector itself exhibits demographic biases.

\section{Carla}
\label{sec:app_carla}

\subsection{Experimental Settings}
\label{subsec:app_carla_settings}

\subsubsection{Environment} 
\paragraph{Dataset.}
We use the CARLA Garage dataset, collected in the CARLA simulator~\cite{dosovitskiy2017carla} by the PDM-Lite~\cite{Sima2024ECCV} expert driver.
We use a subset of the released dataset that covers 11 scenario types from 8 towns.
This subset consists of 201,457 frames: 158,243 for training, 20,797 for validation and 22,417 for testing. The dataset is split at the route level to prevent
temporal leakage between subsets.

\paragraph{Action Representations.}
We use a 4-dimensional action vector
\begin{equation}
a_t = [\mathit{steer}^{\text{left}}_t,\ \mathit{steer}^{\text{right}}_t,\ \mathit{throttle}_t,\ \mathit{brake}_t]
\end{equation}
built from the expert's control commands.
The action $a_t$ represents the control commands used
for the transition from time $t$ to $t+1$.
The expert's signed steering command $s_t \in [-1,1]$ is split into $\mathit{steer}^{\text{left}}_t = \max(-s_t, 0)$ and $\mathit{steer}^{\text{right}}_t = \max(s_t, 0)$, so each takes values in $[0,1]$ and is zero when the wheel is turned the other way.
Throttle takes continuous values in $[0,1]$.
Brake is a binary variable in $\{0,1\}$, indicating
whether braking is activated by the expert's brake command,
the control brake, or the stationary braking mechanism
when throttle is zero.

\paragraph{Causal Variables.}
We use two ground-truth causal variables:
(i) ego speed (m/s) and
(ii) ego yaw rate (rad/s).
Ego speed is the magnitude of the ego vehicle's linear velocity.
Ego yaw rate is its angular velocity around the vertical axis, indicating how quickly the vehicle changes its heading; we compute it from the heading $\theta_t$ as $\omega_t = \operatorname{wrap}(\theta_t - \theta_{t-1}) / \Delta t$ with $\Delta t = 0.5$\,s.

\subsubsection{Model Architectures} 

We compare Causal World Model (CWM) with two distinct Non-Causal World Models (NCWM). All three models use the same observations, actions, and differ only in how they model transitions, and readout, as detailed below.

\paragraph{CWM implementation.} The architecture consists of three main components:
\begin{itemize}
    \item
\textbf{Observation encoder.} We encode each frame by its optical flow from the previous frame of the same route. The flow is estimated with RAFT~\citep{DBLP:journals/corr/abs-2003-12039}, using the RAFT-large weights distributed with torchvision. RAFT is kept frozen and run once on the $256\times512$ frames. The flow field is average-pooled to a $10\times10$ grid of $(u,v)$ displacements, and each of the resulting 200 dimensions is standardized with its mean and standard deviation over the training frames and clipped to $\pm 6$.

    \item 
\textbf{Causal Transition Model:}  The BISCUIT-based transition model introduced in \citet{gkountouras2025language} predicts the next latent state from the current latent state and the encoded action. It uses structured interaction mechanisms to model the effects of interventions on causal variables.

    \item 
\textbf{Causal Mapper:} To evaluate whether the learned latent representations capture meaningful causal factors, we train a supervised causal mapper that predicts ground-truth causal variables from the learned latent states. The mapping procedure consists of two stages. First, target assignment is performed to identify the latent dimensions associated with each ground-truth causal variable. Second, a multilayer perceptron (MLP) is trained on the assigned latent dimensions to predict the corresponding causal variable values.
\end{itemize}

\paragraph{NCWM Implementation.}
We introduce two non-causal world model baselines called NCWM Flow and NCWM Identity. These baselines enable a more controlled evaluation of the contribution of causal modeling. The two baselines differ from CWM as follows:

\begin{itemize}
    \item \textbf{NCWM Flow:}
    This baseline uses the optical flow and normalizing flow architecture. However, the causal transition model is replaced with a non-causal transition model that removes the BISCUIT-specific causal structure. Instead of using binary interaction masks and separate causal mechanisms, the new transition model uses a MLP that takes the full latent state and encoded action as inputs to predict the next latent state. Furthermore, the causal mapper is replaced with a dense mapper that does not perform target assignment. A separate MLP is trained for each causal variable using the entire latent representation rather than a selected subset of latent dimensions.

    \item \textbf{NCWM Identity:}
    This baseline uses the same non-causal transition model and dense mapper as NCWM Flow. Moreover, it replaces the normalizing flow with an identity mapping, so the transition model directly uses the latent representations.
\end{itemize}

\subsubsection{Experiments} 

\paragraph{Rollout Experiment.}
We evaluate the predictive 
performance of CWM and NCWM over an 8-step rollout
horizon, corresponding to 4 seconds of simulated driving.
Table \ref{tab:carla_results} reports the prediction errors for ego-speed and
ego yaw rate.

\subsubsection{Measures}

We rely on the following two measures to evaluate our results. 

\paragraph{(a) Rollout Prediction Error.}
To measure the accumulation of prediction errors over time, we compute the MAE between predicted and ground-truth values at each prediction horizon $h$:
\begin{equation}
    \mathrm{MAE}_q(h) =
    \frac{1}{N}\sum_{i=1}^{N}
    \left|\hat{q}_{t+h}^{(i)}-q_{t+h}^{(i)}\right|,
\end{equation}
where $q \in \{\text{ego-speed}, \text{ego yaw rate}\}$ denotes the evaluated causal variable, $\hat{q}_{t+h}^{(i)}$ and $q_{t+h}^{(i)}$ are the predicted and ground-truth values at horizon $h$ for the $i$-th rollout, respectively, and $N$ is the total number of evaluated rollouts.

\paragraph{(b) Rule Violation.}
Similar to GridWorld and iTHOR, we also measure whether predicted state transitions violate basic driving physics in CARLA.
Specifically, we evaluate the following four rules on every 0.5\,s step of a rollout:

\begin{itemize}
    \item \textbf{Speed up:} if $\mathit{throttle}_{t+h-1} > 0.6$ and
    $\mathit{brake}_{t+h-1} = 0$, then $\hat{v}_{t+h} > \hat{v}_{t+h-1}$.

    \item \textbf{Slow down:} if $\mathit{brake}_{t+h-1} = 1$ and
    $v_{t+h-1} > 0.5$\,m/s, then $\hat{v}_{t+h} < \hat{v}_{t+h-1}$.

    \item \textbf{Turn right:} if $\mathit{steer}^{\text{right}}_{t+h-1} > 0.05$
    and $v_{t+h-1} \geq 1$\,m/s, then $\hat{\omega}_{t+h} \geq 0$.

    \item \textbf{Turn left:} if $\mathit{steer}^{\text{left}}_{t+h-1} > 0.05$
    and $v_{t+h-1} \geq 1$\,m/s, then $\hat{\omega}_{t+h} \leq 0$.
\end{itemize}

\subsection{Additional Results}
\label{subsec:app_carla_results}

\paragraph{State Prediction Across Rollout Horizons.}
\Cref{tab:carla_results} compares state prediction errors and
rule violations across rollout horizons under clean and perturbed
inputs in CARLA.
Under clean inputs, NCWM-Flow achieves the lowest ego-speed MAE
and rule violation rate across all horizons, suggesting that
its learned latent representation may capture useful dependencies
even without explicit causal constraints.
In contrast, NCWM-Identity exhibits substantial error accumulation
as the horizon increases, particularly in yaw-rate prediction
and rule consistency.
CWM demonstrates more stable long-horizon behavior, achieving
the lowest yaw-rate MAE at $N=8$ and fewer rule violations
than NCWM-Identity.
Under random noise, all models exhibit relatively small
performance degradation, indicating robustness to mild
input perturbations.
However, adversarial PGD perturbations substantially increase
prediction errors and rule violations across all models.
Although NCWM-Flow maintains the lowest ego-speed MAE under PGD,
it exhibits the highest rule violation rates, highlighting
a discrepancy between predictive accuracy and adherence
to environmental dynamics.
CWM achieves the lowest rule violation rates under PGD
across all horizons, although its yaw-rate prediction
errors increase substantially.
These findings suggest that predictive performance and
robustness do not necessarily align, and that explicit causal
modeling and learned representation quality may offer
complementary benefits for trustworthy world modeling.

\begin{table*}[htbp]
\centering
\caption{\textbf{CARLA state prediction results under clean and perturbed inputs across rollout horizons.} Values are computed on all test start states, rolled out open loop with the logged actions. $N$ denotes the number of prediction steps of 0.5\,s. The MAEs average over steps $1,\dots,N$, and rule violations report $\mathcal{M}_{RV}$, the fraction of applicable rule checks violated over the $N$ steps. Random noise (RN) and PGD perturb both input frames with a budget of $\epsilon=8/255$; PGD uses 20 iterations with a step size of $1/255$ and maximizes the change of the model's start latent. Colored superscripts indicate changes in the mean relative to the corresponding clean-input result (green for improvement, red for degradation). CWMs are read out by their causal mapper (assigned latents) and NCWMs by a dense mapper. Lower values are better for all measures.}
\label{tab:carla_results}
\scriptsize
\setlength{\tabcolsep}{4pt}
\providecommand{\atkBad}[1]{\textsuperscript{\textcolor{red}{$#1$}}}
\providecommand{\atkGood}[1]{\textsuperscript{\textcolor{green!50!black}{$#1$}}}
\begin{tabular}{l r l r@{}l r@{}l r@{}l}
\toprule
\textbf{Method} & \textbf{N} & \textbf{Input} & \multicolumn{2}{c}{\textbf{Ego Speed MAE (m/s)}} & \multicolumn{2}{c}{\textbf{Yaw Rate MAE (rad/s)}} & \multicolumn{2}{c}{\textbf{Rule Violations ($\mathcal{M}_{RV}$)}} \\
\midrule
CWM & 1 & Clean & 1.72 &  & 0.0353 &  & 0.1670 &  \\
 &  & RN & 1.84 & \atkBad{+0.12} & 0.0359 & \atkBad{+0.0006} & 0.1702 & \atkBad{+0.0032} \\
 &  & PGD & 5.39 & \atkBad{+3.67} & 1.1200 & \atkBad{+1.0847} & 0.4038 & \atkBad{+0.2368} \\
\addlinespace[3pt]
CWM & 2 & Clean & 1.83 &  & 0.0359 &  & 0.1868 &  \\
 &  & RN & 1.90 & \atkBad{+0.07} & 0.0366 & \atkBad{+0.0007} & 0.1939 & \atkBad{+0.0071} \\
 &  & PGD & 6.05 & \atkBad{+4.22} & 1.0335 & \atkBad{+0.9976} & 0.3977 & \atkBad{+0.2109} \\
\addlinespace[3pt]
CWM & 4 & Clean & 1.98 &  & 0.0374 &  & 0.1979 &  \\
 &  & RN & 2.02 & \atkBad{+0.04} & 0.0382 & \atkBad{+0.0008} & 0.2072 & \atkBad{+0.0093} \\
 &  & PGD & 6.85 & \atkBad{+4.87} & 1.0284 & \atkBad{+0.9910} & 0.4073 & \atkBad{+0.2094} \\
\addlinespace[3pt]
CWM & 6 & Clean & 2.09 &  & 0.0384 &  & 0.1994 &  \\
 &  & RN & 2.11 & \atkBad{+0.02} & 0.0392 & \atkBad{+0.0008} & 0.2085 & \atkBad{+0.0091} \\
 &  & PGD & 7.47 & \atkBad{+5.38} & 1.0599 & \atkBad{+1.0215} & 0.4144 & \atkBad{+0.2150} \\
\addlinespace[3pt]
CWM & 8 & Clean & 2.17 &  & 0.0391 &  & 0.1990 &  \\
 &  & RN & 2.18 & \atkBad{+0.01} & 0.0397 & \atkBad{+0.0006} & 0.2077 & \atkBad{+0.0087} \\
 &  & PGD & 8.11 & \atkBad{+5.94} & 1.0953 & \atkBad{+1.0562} & 0.4198 & \atkBad{+0.2208} \\
\midrule
NCWM Identity & 1 & Clean & 1.55 &  & 0.0247 &  & 0.1593 &  \\
 &  & RN & 1.67 & \atkBad{+0.12} & 0.0269 & \atkBad{+0.0022} & 0.1546 & \atkGood{-0.0047} \\
 &  & PGD & 8.29 & \atkBad{+6.74} & 0.2801 & \atkBad{+0.2554} & 0.5107 & \atkBad{+0.3514} \\
\addlinespace[3pt]
NCWM Identity & 2 & Clean & 1.88 &  & 0.0321 &  & 0.1935 &  \\
 &  & RN & 2.00 & \atkBad{+0.12} & 0.0346 & \atkBad{+0.0025} & 0.1996 & \atkBad{+0.0061} \\
 &  & PGD & 8.04 & \atkBad{+6.16} & 0.2534 & \atkBad{+0.2213} & 0.5149 & \atkBad{+0.3214} \\
\addlinespace[3pt]
NCWM Identity & 4 & Clean & 2.40 &  & 0.0479 &  & 0.2554 &  \\
 &  & RN & 2.55 & \atkBad{+0.15} & 0.0509 & \atkBad{+0.0030} & 0.2624 & \atkBad{+0.0070} \\
 &  & PGD & 7.81 & \atkBad{+5.41} & 0.2380 & \atkBad{+0.1901} & 0.5089 & \atkBad{+0.2535} \\
\addlinespace[3pt]
NCWM Identity & 6 & Clean & 2.78 &  & 0.0611 &  & 0.2922 &  \\
 &  & RN & 2.93 & \atkBad{+0.15} & 0.0640 & \atkBad{+0.0029} & 0.3002 & \atkBad{+0.0080} \\
 &  & PGD & 7.66 & \atkBad{+4.88} & 0.2372 & \atkBad{+0.1761} & 0.5092 & \atkBad{+0.2170} \\
\addlinespace[3pt]
NCWM Identity & 8 & Clean & 3.06 &  & 0.0709 &  & 0.3159 &  \\
 &  & RN & 3.21 & \atkBad{+0.15} & 0.0732 & \atkBad{+0.0023} & 0.3241 & \atkBad{+0.0082} \\
 &  & PGD & 7.57 & \atkBad{+4.51} & 0.2389 & \atkBad{+0.1680} & 0.5096 & \atkBad{+0.1937} \\
\midrule
NCWM Flow & 1 & Clean & 1.50 &  & 0.0309 &  & 0.1411 &  \\
 &  & RN & 1.61 & \atkBad{+0.11} & 0.0335 & \atkBad{+0.0026} & 0.1455 & \atkBad{+0.0044} \\
 &  & PGD & 4.16 & \atkBad{+2.66} & 0.2735 & \atkBad{+0.2426} & 0.6732 & \atkBad{+0.5321} \\
\addlinespace[3pt]
NCWM Flow & 2 & Clean & 1.61 &  & 0.0351 &  & 0.1553 &  \\
 &  & RN & 1.72 & \atkBad{+0.11} & 0.0373 & \atkBad{+0.0022} & 0.1595 & \atkBad{+0.0042} \\
 &  & PGD & 4.29 & \atkBad{+2.68} & 0.3345 & \atkBad{+0.2994} & 0.7223 & \atkBad{+0.5670} \\
\addlinespace[3pt]
NCWM Flow & 4 & Clean & 1.77 &  & 0.0403 &  & 0.1735 &  \\
 &  & RN & 1.84 & \atkBad{+0.07} & 0.0420 & \atkBad{+0.0017} & 0.1808 & \atkBad{+0.0073} \\
 &  & PGD & 4.41 & \atkBad{+2.64} & 0.4015 & \atkBad{+0.3612} & 0.7382 & \atkBad{+0.5647} \\
\addlinespace[3pt]
NCWM Flow & 6 & Clean & 1.87 &  & 0.0431 &  & 0.1833 &  \\
 &  & RN & 1.94 & \atkBad{+0.07} & 0.0447 & \atkBad{+0.0016} & 0.1906 & \atkBad{+0.0073} \\
 &  & PGD & 4.45 & \atkBad{+2.58} & 0.4557 & \atkBad{+0.4126} & 0.7305 & \atkBad{+0.5472} \\
\addlinespace[3pt]
NCWM Flow & 8 & Clean & 1.96 &  & 0.0450 &  & 0.1896 &  \\
 &  & RN & 2.01 & \atkBad{+0.05} & 0.0464 & \atkBad{+0.0014} & 0.1971 & \atkBad{+0.0075} \\
 &  & PGD & 4.49 & \atkBad{+2.53} & 0.5058 & \atkBad{+0.4608} & 0.7256 & \atkBad{+0.5360} \\
\bottomrule
\end{tabular}
\end{table*}

\providecommand{\dBad}[1]{\textcolor{red}{$#1$}}
\providecommand{\dGood}[1]{\textcolor{green!50!black}{$#1$}}

\begin{table}[htbp]
\centering
\caption{\textbf{Effect of the dense mapper on the CWM in CARLA.} The same CWM rollouts are read out by the causal mapper (assigned latents) and by the dense mapper (all latents). Speed and Yaw rate are the ego-speed MAE (m/s) and yaw-rate MAE (rad/s), averaged over steps $1,\dots,N$ of 0.5\,s, and $\mathcal{M}_{RV}$ is the rule violation rate over the $N$ steps. PGD uses $\epsilon=8/255$ and 20 iterations. All values come from one rollout seed on all 19{,}306 test start states. Lower is better.}
\label{tab:carla_readout}
\scriptsize
\setlength{\tabcolsep}{4pt}
\begin{tabular}{l c c c c c}
\toprule
 & & \multicolumn{2}{c}{\textbf{Clean}} & \multicolumn{2}{c}{\textbf{PGD}} \\
\cmidrule(lr){3-4}\cmidrule(lr){5-6}
\textbf{Measure} & $N$ & Causal & Dense & Causal & Dense \\
\midrule
Speed & 1 & 1.72 & 1.73 & 5.39 & 4.37 \\
 & 4 & 1.98 & 1.99 & 6.85 & 4.92 \\
 & 8 & 2.17 & 2.18 & 8.11 & 5.54 \\
\addlinespace[2pt]
Yaw rate & 1 & 0.0353 & 0.0340 & 1.1200 & 0.2581 \\
 & 4 & 0.0374 & 0.0387 & 1.0284 & 0.3602 \\
 & 8 & 0.0391 & 0.0412 & 1.0953 & 0.5395 \\
\addlinespace[2pt]
$\mathcal{M}_{RV}$ & 1 & 0.1670 & 0.1528 & 0.4038 & 0.4092 \\
 & 4 & 0.1979 & 0.1960 & 0.4073 & 0.4196 \\
 & 8 & 0.1990 & 0.1995 & 0.4198 & 0.4364 \\
\bottomrule
\end{tabular}
\end{table}

\paragraph{Effect of the Dense Mapper.}
The CWM uses a causal mapper that predicts each causal variable
from its assigned latent subset, whereas the NCWMs employ a dense
mapper that uses all 200 latents.
To examine the effect of this restriction, we evaluate both
mappers on the same CWM rollouts in
Table~\ref{tab:carla_readout}.
Under clean input, both achieve comparable performance across
all horizons.
However, under PGD perturbations, the causal mapper exhibits
substantially larger prediction errors.
At $N=8$, ego-speed MAE increases from 5.54 to 8.11\,m/s
and yaw-rate MAE from 0.54 to 1.10\,rad/s, while rule
violation rates remain comparable (0.44 vs.\ 0.42).
This degradation may reflect imperfect disentanglement of
the learned latent representations, as well as the limited
information available to the causal mapper.
In complex driving environments, causal variables may be
interdependent, and restricting each prediction to a small
latent subset may discard relevant information, particularly
under distribution shifts.
Notably, using the dense mapper reduces the CWM's PGD
yaw-rate MAE to 0.54\,rad/s at $N=8$, approaching that of
NCWM-Flow (0.51\,rad/s).
Similar improvements are observed across CWM variants,
suggesting that readout restrictions, rather than transition
modeling alone, contribute to the observed robustness gap.

\end{document}